\pdfoutput=1

\documentclass{article}

\usepackage[T1]{fontenc}
\PassOptionsToPackage{numbers,compress}{natbib}
\usepackage[main,final]{neurips_2026}

\usepackage[nosumlimits,nonamelimits]{mathtools}
\usepackage{amssymb,amsthm}
\usepackage{eucal}
\usepackage{pifont}
\usepackage{graphicx}
\usepackage{booktabs}
\usepackage[breaklinks=true,hidelinks]{hyperref}
\usepackage{xcolor}
\usepackage[shortlabels]{enumitem}
\usepackage{tikz}
\usetikzlibrary{arrows.meta,calc,positioning}
\usepgflibrary{svg.path}

\theoremstyle{plain}
\newtheorem{theorem}{Theorem}
\newtheorem{proposition}[theorem]{Proposition}
\newtheorem{lemma}[theorem]{Lemma}
\newtheorem{corollary}[theorem]{Corollary}

\theoremstyle{definition}
\newtheorem{definition}[theorem]{Definition}

\newtheorem{remark}[theorem]{Remark}

\newcommand{\m}{{\scriptscriptstyle-}}
\newcommand{\p}{{\scriptscriptstyle+}}
\newcommand{\pp}{{\scriptscriptstyle++}}
\newcommand{\tp}{{\scriptscriptstyle\mathsf{T}}}

\DeclareMathOperator{\Gr}{Gr}
\DeclareMathOperator{\SE}{SE}
\DeclareMathOperator{\GL}{\mathsf{GL}}
\DeclareMathOperator{\PGr}{PGr}
\let\O\undefined
\DeclareMathOperator{\O}{\mathsf{O}}
\DeclareMathOperator{\SO}{\mathsf{SO}}
\DeclareMathOperator{\U}{\mathsf{U}}
\DeclareMathOperator{\V}{V}
\DeclareMathOperator{\SOGr}{SOGr}
\DeclareMathOperator{\ReLU}{ReLU}
\DeclareMathOperator{\Lip}{Lip}
\DeclareMathOperator{\St}{St}
\DeclareMathOperator{\vol}{vol}
\DeclareMathOperator{\Sp}{\mathsf{Sp}}
\DeclareMathOperator{\Spin}{\mathsf{Spin}}
\DeclareMathOperator{\GrSp}{Gr_{\mathsf{Sp}}}
\DeclareMathOperator{\LGr}{LGr}
\DeclareMathOperator{\Fl}{Fl}
\DeclareMathOperator{\Ca}{Ca}
\DeclareMathOperator{\rank}{rank}
\DeclareMathOperator{\BV}{BV}
\DeclareMathOperator{\tr}{tr}
\DeclareMathOperator{\diag}{diag}
\DeclareMathOperator{\softmax}{softmax}
\newcommand{\R}{\mathbb{R}}

\newcommand{\cP}{\mathcal{P}}
\newcommand{\cM}{\mathcal{M}}
\newcommand{\cprim}{m_0}
\newcommand{\DLJ}{D_{\mathrm{LJ}}}
\newcommand{\BOR}{\mathrm{BOR}}

\let\latexcirc=\circ
\newcommand{\ccirc}{\mathbin{\mathchoice
  {\xcirc\scriptstyle}
  {\xcirc\scriptstyle}
  {\xcirc\scriptscriptstyle}
  {\xcirc\scriptscriptstyle}
}}
\newcommand{\xcirc}[1]{\vcenter{\hbox{$#1\latexcirc$}}}
\let\circ\ccirc

\newcommand{\red}[1]{{\color{red}#1}}
\newcommand{\blue}[1]{{\color{blue}#1}}

\title{Manifold-Weighted Neural Networks}

\author{Junyu Ren \qquad Lek-Heng Lim \\
Computational and Applied Mathematics Initiative \\
University of Chicago \\
\texttt{\{junyuren,lekheng\}@uchicago.edu}}
\hypersetup{
  pdftitle={Manifold-Weighted Neural Networks},
  pdfauthor={Junyu Ren and Lek-Heng Lim}
}

\begin{document}

\maketitle

\begin{abstract}
We establish universal approximation for neural networks whose weight matrices take values in matrix manifolds.  The nonlinear matrix manifolds considered here arise as orbits of classical Lie group actions and are embedded in an ambient space of matrices. We present a catalog of such manifolds, one that includes many well-known manifolds in geometry and physics, and that is complete in a qualified sense, namely, if one desires closed-form expressions for Riemannian optimization. Our manifolds are embedded as smooth submanifolds of  $\mathbb{R}^{d \times k}$, and equipped with a Lie group action that leads to closed-form expressions in terms of standard matrix functions and matrix decompositions. We emphasize that only such matrix \emph{submanifolds}, but not matrix \emph{quotient manifolds}, may serve as weight space for a neural network. Our centerpiece is a universal approximation theorem: For any manifold $\cM$ in our catalog, real-valued $\cM$-weighted ReLU networks with residual connections are $L^p(K)$-universal for every compact $K$ and every $ p\in [1,\infty)$. To prove this, we introduce two sufficient conditions corresponding to distinct approximation constructions; universality follows from verifying one or the other for each $\cM$ in our catalog. We also show that residual connections are generally indispensable for universality, i.e., manifold-weighted ResNets are generally universal, but manifold-weighted MLPs are generally not.
\end{abstract}

\section{Introduction}\label{sec:intro}

The default weight space in a neural network is the whole space of matrices $\mathbb{R}^{d\times k}$. In modern deep neural networks where the number of layers $\ell$ can easily run into the hundreds or even thousands, we face the conundrum that we may not have sufficient data to fit so many weight parameters, let alone the computing resource to find them. Given that depth (i.e., $\ell$) and width (i.e., $d$, $k$) both have important roles to play, we do not want to compromise on these values. Our proposal is to instead limit our choice of weights to a smooth submanifold $\cM\subseteq\mathbb{R}^{d\times k}$ of intrinsic dimension $\dim(\cM)$ far smaller than $\dim(\mathbb{R}^{d\times k}) = dk$. One motivation for this is that unlike the vector input in the residual stream, weight matrices are neither added nor scaled during training or inference, and thus the full $\mathbb{R}^{d\times k}$ is not intrinsic to the weights and may well be redundant. Herein also lies a simple but important observation: Since weight matrices are never added or scaled, the weight space is not required to be linear, i.e., a vector space, any nonlinear manifold $\cM$ could equally well serve the purpose. We just need to \ding{192} be able to efficiently optimize over $\cM$, and \ding{193} ensure that the class of functions represented by $\cM$-weighted neural networks is sufficiently rich.

For \ding{192}, we are essentially limited to manifolds that are orbits under actions of classical groups, as optimization algorithms on such manifolds may rely on explicit closed-form expressions for points, tangent vectors, Riemannian metrics, geodesics, parallel transports, Riemannian gradients/Hessians, and more. This beautiful idea, initiated in \cite{EdelmanAriasSmith1998}, has grown into the field of manifold optimization \cite{AMS2008}. In order for points on these manifolds to serve as weight matrices, they have to be embeddable as a \emph{submanifold} of $\mathbb{R}^{d\times k}$ in a way that preserves the group action. This also allows the closed-form expressions to be entirely in terms of standard matrix functions and matrix decompositions, and thus computable via standard numerical linear algebra. We stress that they cannot be \emph{quotient manifolds} since a weight matrix has to be an actual matrix and not a whole equivalence class of matrices. For example, the Stiefel manifold taking the form of a submanifold $\{X \in \mathbb{R}^{d \times k} : X^\tp X = I \}$ could serve as a weight manifold, but not when it takes the form of a quotient manifold $\O(d)/\O(d-k)$, despite both forms being diffeomorphic. Fortuitously, all matrix submanifolds that are orbits under actions of classical groups have recently been classified \cite{manrep}, i.e., we now have a complete catalog of the manifolds that are eligible to serve as weight space for a neural network. The catalog includes Stiefel, Grassmann, flag manifolds of all stripes: real, complex, quaternionic, Lagrangian, symplectic, isotropic, etc (see first column of Table~\ref{tab:architecture-comparison} for a partial list).

For \ding{193}, we prove a universal approximation theorem (Theorem~\ref{thm:catalog-universal}) for neural networks weighted by manifolds in the aforementioned catalog. We show that, given sufficient depth, residual neural networks (ResNet) with manifolds as weight space can approximate target functions arbitrarily well. Residual or skip connections are generally indispensable for this universality: a multilayer perceptron (MLP), i.e., a fully connected feedforward neural network without skip connections, even with the same manifold as weight space, need not be universal.  While MLPs are popular in theoretical work owing to their simplicity, ResNets are by far more common in real-life implementations of neural networks to meet complex engineering requirements. Our universality result may be regarded as further corroboration for the robustness of ResNets over MLPs --- ResNets allow for a far richer class of weight space than MLPs (see Table~\ref{tab:architecture-comparison} for some sample results, details in \S\ref{sec:defs-arch}).

The main technical effort of this article is in establishing two complementary techniques for proving universality with unconventional weight spaces: (i) the Register-Isolated Hinge (RIH) framework, based on Register-Isolated Primitive Realizability (RIPR), and (ii) Cross-Axis Fold-and-Cut (CAFC). Indeed, these techniques apply more generally to weight spaces $\cM$ that may not even be smooth manifolds. We could use them to extend \ding{193} to manifolds with boundary, manifolds with corners, algebraic varieties, convex bodies, etc. The only reason we limited ourselves to Riemannian manifolds is \ding{192}, i.e., we want a principled way to optimize over $\cM$. Figure~\ref{fig:proof-dependencies} in Appendix~\ref{app:proofs} summarizes the two constructions and their dependencies. By applying the appropriate technique to each manifold $\cM$ in turn (see Appendix~\ref{app:per-manifold}), we obtain the $L^p$-universality of $\cM$-weighted neural networks over any compact set $K$, for any $1 \le p < \infty$  (see Theorem~\ref{thm:catalog-universal}).

\paragraph{Why use manifolds as weight space?} As previously mentioned, having a low-dimensional weight space provides instant computational savings; allowing this weight space to be nonlinear (i.e., a manifold) significantly increases our choices beyond linear ones (i.e., an affine subspace). But apart from these obvious reasons, using a manifold as weight space is a form of \emph{geometric regularization}. This is best seen for a compact manifold $\cM$. In this case any weights $A \in \cM$ will be uniformly bounded in any norm, which improves training stability and reduces reliance on weight decay. The manifolds in our catalog enjoy an additional advantage in gradient-based algorithms as they all take the form of an orbit
\[
\cM= \mathsf{G} \cdot A_0=\{\mathsf{g}\cdot A_0:\mathsf{g}\in  \mathsf{G}\}
\]
of a fixed matrix $A_0$ acted on by a classical group $\mathsf{G}$. For illustration, suppose we use the Grassmann manifold $\cM = \Gr(k,d)$ as our weight space in a neural network with constant width $d$. Pick  $A_0=\mathrm{diag}(I_k,0)$ and let $\mathsf{G}=\O(d)$ act via conjugation. Then $\Gr(k,d) = \{ QA_0Q^\tp \in \mathbb{R}^{d \times d} : Q \in \O(d) \}$. So any $A \in \Gr(k,d)$ depends only on the first $k$ columns $Q_k$ of $Q\in\O(d)$ as
\[
A=QA_0Q^\tp=Q_kQ_k^\tp,\quad Ax=Q_k(Q_k^\tp x).
\]
Aside from the fact that $A$ requires only  $dk$ storage as $Q_k$ (as opposed to $d^2$ storage as a $d \times d$ matrix), the horizontal projection of the Euclidean gradient of $\mathcal{L}(Q_kQ_k^\tp)$ with respect to $Q_k$ is $\nabla_{Q_k}\mathcal{L}-Q_k(Q_k^\tp\nabla_{Q_k}\mathcal{L})$, which requires only two products with the thin factor $Q_k$.

\paragraph{Empirical evidence for manifold weights.} Universal approximation theorem notwithstanding, one might wonder about the actual efficacy of manifold-weighted neural networks in practice. We provide encouraging initial experiments in \S\ref{sec:experiments}, with more details in Appendix~\ref{app:expt}, showing that trained networks do indeed exhibit the predicted expressivity. We present a control experiment on synthetic data testing the Lipschitz separation between the MLP and residual architectures defined in \S\ref{sec:defs-arch}.  We then present evidence from real data CIFAR-10~\cite{Krizhevsky2009CIFAR} and nanoGPT~\cite{Karpathy2022NanoGPT}, demonstrating the advantage of manifold-weighted networks.

\begin{table}[!ht]
\caption{`Yes' or `No' universal approximation property in $L^p([0,1]^d)$, $1\le p<\infty$, for various manifolds $\cM$. Networks have input dimension $d$ and arbitrary finite depth. For square weights, the three architectures have layers $y=\sigma(Ax+b)$, $y=\sigma(tAx+b)$, and $y=x+sA\sigma(tBx+b)$, respectively, with weights $A,B\in\cM$, bias $b\in\mathbb R^d$, coefficients $s,t\in\mathbb R$, and activation $\sigma=\ReLU$. Rectangular MLPs alternate widths $d$ and $k$; rectangular residual blocks preserve state dimension $d$. These layers and the terminal maps are specified in \S\ref{sec:defs-arch}.}
\label{tab:architecture-comparison}
\centering
\footnotesize\setlength{\tabcolsep}{4pt}\renewcommand{\arraystretch}{1.15}
\begin{tabular}{@{}llccc@{}}
\toprule
$\cM$ & Condition
 & MLP
 & MLP with scalar gates
 & ResNet with scalar gates \\
\midrule
$\V(k,d)$ & $1\le k<d$ & No & No & Yes \\
$\V(d,d)$ & $d\ge2$ & No & No & Yes \\
$\St(k,d)$ & $1\le k<d$ & No & No & Yes \\
$\St(d,d)$ & $d\ge2$ & Yes & Yes & Yes \\
$\Gr(k,d)$ & $1\le k<d$ & No & No & Yes \\
$\Ca(k,d)$ & $1\le k<d$ & No & No & Yes \\
$\Fl(\Lambda, d)$ & $\rank\Lambda<d$ & No & No & Yes \\
$\Fl(\Lambda, d)$ & $\rank\Lambda=d,\ \Lambda^2\notin\mathbb RI,\ \|\Lambda\|\le1$ & No & Yes & Yes \\
$\Fl(\Lambda, d)$ & $\rank\Lambda=d,\ \Lambda^2\notin\mathbb RI,\ \|\Lambda\|>1$ & Yes & Yes & Yes \\
$\Fl(\Lambda, d)$ & $\Lambda^2=a^2I,\ 0<a\le1$ & No & No & Yes \\
$\Fl(\Lambda, d)$ & $\Lambda^2=a^2I,\ a>1$ & No & No & Yes \\
$\SOGr(d)$ & $n\ge2$ & No & No & Yes \\
$\LGr(2n)$ & $n\ge1$ & No & No & Yes \\
$\PGr(k,d)$ & $1\le k<d$ & No & No & Yes \\
$\GrSp(2k,2n)$ & $1\le k<n$ & Yes & Yes & Yes \\
\bottomrule
\end{tabular}
\end{table}

\section{Comparisons with related works}\label{sec:related}

\paragraph{Orthogonality in neural networks.}  Matrices with orthonormal columns are ubiquitous in numerical computations. For this reason, it is not uncommon to see them in conjunction with neural networks, a consequence of imposing orthogonality for computational reasons:  regularization \cite{BansalChenWang2018,HuangEtAl2018OWN}, initialization \cite{SaxeMcClellandGanguli2014}, convolution \cite{TrockmanKolter2021}, or normalization \cite{LezcanoCasadoMartinezRubio2019}. In Muon-style matrix-sign optimizers~\cite{Bernstein2024Muon,Polar2026}, they appear simply because the sign of a matrix is a matrix with orthonormal columns. 

We take this opportunity to highlight a common fallacy: The Stiefel manifold $\V(k,d)$ is not just a set of matrices with orthonormal columns; it comes with additional structures --- a Riemannian metric that turns it into a Riemannian manifold, and a group action that turns it into a $\mathsf{G}$-manifold --- both important in our choice of manifolds as weight space for neural networks.

Matrices with orthonormal columns have been used as weight matrices in \cite{ArjovskyShahBengio2016, WisdomEtAl2016, Vorontsov2017} but \cite{ArjovskyShahBengio2016} made no mention of the Stiefel manifold and simply treats these matrices as a set.  The works \cite{WisdomEtAl2016, Vorontsov2017} did make use of the Riemannian metric on Stiefel manifolds in recurrent networks. While the name `Stiefel' appears in \cite{StelLA2025}, their weight matrices do not take values in a Stiefel manifold. In \cite{Bernstein2024Muon}, the optimization updates come from polar factors of gradients, but the weight matrices take values in the whole of $\mathbb{R}^{d \times k}$.

The manifold-weighted neural networks proposed in this article have a more complex architecture (ResNet with scalar gates) than MLP, which guarantees their universal approximation property (see Theorem~\ref{thm:catalog-universal}). Besides, $\V(k,d)$ is just one possibility for our weight manifold, which will include many more alternatives (see Table~\ref{tab:defs}).

\paragraph{Universality and constrained weight matrices.} The celebrated universal approximation theorems of Cybenko, Hornik, et al~\cite{Cybenko1989,Hornik1989,Leshno1993} apply only to MLPs with the full weight space $\mathbb{R}^{d \times k}$. As we already mentioned, this universality does not extend to MLPs with arbitrary manifold weight space $\cM \subseteq \mathbb{R}^{d \times k}$ --- a ResNet structure is essential. Indeed our RIH framework may be viewed as an extension of \cite{LinJegelka2018}, which demonstrated $L^1(\mathbb{R}^d)$-universality for one-neuron residual networks, to manifold-weighted residual networks. The result in \cite{MurariFuruyaSchonlieb2025} establishing universality for $1$-Lipschitz ResNets for the spectral-norm ball $\cM = \{X \in \mathbb{R}^{d \times k} : \lVert X \rVert \le 1\} $ is complementary to ours: the key difference is that they relied on convex techniques that work for balls but our techniques would have to cover nonconvex cases; none of the manifolds  in Table~\ref{tab:defs} are convex subsets of $\mathbb{R}^{d \times k}$.

\paragraph{Linear manifolds as weights.} Any linear or affine subspace of $\mathbb{R}^{d\times k}$ is a linear manifold and thus trivially a manifold.
For unit-stride convolutions with zero padding, CNN weight matrices are assembled from Toeplitz matrices in one dimension or block Toeplitz matrices with Toeplitz blocks (BTTB) in two dimensions \cite{LeCunEtAl1998}; Toeplitz or BTTB matrices constitute linear subspaces. $\mathsf{G}$-equivariant neural networks \cite{Welling,Risi1} use weight matrices from linear subspaces of intertwining operators. In contrast, we use \emph{nonlinear} manifolds as weight space. Nevertheless, even for these linear manifolds, our Theorem~\ref{thm:ripr}  would apply to give universality as long as RIPR is satisfied.

\paragraph{Obstructions to universality.} Our Proposition~\ref{thm:nonexpansive} provides an explanation as to why $\ReLU$-neural networks with weights in the operator norm unit ball are necessarily $1$-Lipschitz, showing that the work in \cite{Anil2019}, establishing universality within the $1$-Lipschitz class, cannot be improved. This same proposition is also consistent with the negative result in  \cite{Vorontsov2017} for orthogonal RNN weights.

\section{Preliminary discussions}\label{sec:prelim}

We will set notation and convention, discuss our choice of matrix manifolds to use as weights, define the MLP and ResNet architectures, and show that manifold-weighted MLPs may lack universality.

We write $\mathbb{R}^{d\times k}$ for the space of real $d$-by-$k$ matrices, $\|x\|$ for the Euclidean norm, $\|A\|$ for the spectral norm, and $\|A\|_F$ for the Frobenius norm. For neural networks including MLP and ResNets, we write $d$ for the residual stream dimension, $A \in \mathbb{R}^{d\times k}$ for weight matrices, $\sigma$ for activation, applied coordinatewise to vectors.
For functions spaces, we write $L^p(\mathbb{R}^d)$ or $L^p(K)$, $1\le p<\infty$, for $L^p$-spaces with respect to the Lebesgue measure, where $K\subseteq \mathbb{R}^d$ will always denote a compact set and $|K|$ its Lebesgue measure. We write  $\Lip_c(\mathbb{R}^d)$ or $\Lip_c(K)$ for the set of $c$-Lipschitz functions on $\mathbb{R}^d$ or $K$, with $c > 0$ the Lipschitz constant. When we say $f \in L^p(K)$ is Lipschitz, we mean $f$ has a Lipschitz representative that equals it almost everywhere. This convention allows us to regard $\Lip_c(K) \subseteq L^p(K)$.

\subsection{Weights and architectures}\label{sec:defs-arch}

\paragraph{Weight manifolds.} Evidently, to serve as weight matrices in a neural network, one needs actual matrices, not equivalence classes of matrices or non-matricial objects. This consideration prohibits us from using manifolds like the oriented Grassmannian $\SO(d)/(\SO(k) \times \SO(n-k))$, a quotient manifold, or the spin group $\Spin(n)$, a non-matricial Lie group, as these cannot (in the sense of mathematically impossible) be realized as submanifolds of matrices.

The manifolds of weight matrices considered in this article are special in that they are (i) nonlinear, (ii) embedded submanifolds $\cM \subseteq \mathbb{R}^{d\times k}$,  and (iii) orbits $\cM = \mathsf{G}\cdot A_0$ of classical Lie groups $\mathsf{G}$ with $A_0 \in \mathbb{R}^{d\times k}$. These sound restrictive but actually give a rich catalog of weight manifolds that cover many well-known manifolds ubiquitous in geometry and physics. Nevertheless, the catalog is still fairly exclusive: One might think that any arbitrary manifold $\cM$ may be realized as a submanifold of $\mathbb{R}^{d\times k}$ via Whitney or Nash embeddings but these ignore any group action on $\cM$ that needs to be preserved in order to facilitate manifold optimization. Or one might think that a homogeneous space $\mathsf{G}/\mathsf{H}$ arising from a transitive $\mathsf{G}$-action on $\mathbb{R}^{d\times k}$ with stabilizer $\mathsf{H} = \{\mathsf{g}\in \mathsf{G}: \mathsf{g}\cdot A_0 = A_0\}$ may be embeded in $\mathbb{R}^{d\times k}$ as  described in \cite{AMS2008} but finding this embedding requires solving the lifting problem, which is often hopeless \cite[Section~7.2]{LaiLimYe2026Curvatures}. All things considered, the manifolds that can conceivably serve as weight manifolds are, with few exceptions, one from \cite[Theorem~9.1]{manrep} or products of these.

The most obvious advantage of an orbit parametrization $\cM = \mathsf{G}\cdot A_0$  is that it gives an efficient way to perform computations on $\cM$. Take the Grassmannian for example, when embedded as a group orbit $\Gr(k,d)\subseteq \mathbb{R}^{d\times d}$, the algorithms in \cite{LaiLimYe2020Simpler} work at the intrinsic dimension $k(d-k) = \dim \Gr(k,d)$, i.e., all actual computations only involve $k \times (d-k)$ matrices. In addition, any conceivable objects and operations arising in an optimization algorithm have closed-form expressions \cite[Table~1]{LaiLimYe2020Simpler} that can be stably computed with standard numerical linear algebra.

We select eight different classes from \cite[Theorem~9.1]{manrep} to study as weight manifolds. One departure from \cite{manrep} is that we formulate everything over $\mathbb{R}$, which is not an issue as complex and quaternionic manifolds are always real manifolds of doubled or quadrupled dimensions over $\mathbb{R}$. Our list in Table~\ref{tab:defs} include Stiefel, Grassmann, and flag manifolds. We feature  two kinds of Stiefel manifolds: compact $\V(k,d)$ and noncompact $\St(k,d)$; and three kinds of Grassmannians: standard $\Gr(k,d)$, Lagrangian $\LGr(2n)$, and symplectic $\GrSp(2k,2n)$. We label our flag manifold by its embedding into $\mathbb{R}^{d \times d}$, determined by a diagonal matrix $\Lambda = \diag(\lambda_1,\dots,\lambda_d)$. In the notation of \cite{LimYe2024Models}, $\Fl(\Lambda,d) = \Fl_{a_1,\dots,a_{p+1}}(k_1,\dots,k_p,n)$, where the (not necessarily distinct) values $\lambda_1,\dots,\lambda_d \in \mathbb{R}$ are the distinct values $a_1,\dots,a_{p+1} \in \mathbb{R}$ listed with multiplicities. We included two esoteric manifolds in \cite{LimYe2024Models} the special orthogonal Grassmannian $\SOGr(2n) = \{A \in \mathbb{R}^{2n \times 2n} : A^\tp A = I, \, A^2 = - I\}$  and the para-Grassmannian $\PGr(k,d) = \{A \in \mathbb{R}^{d \times d} : A^2=A,\,\tr(A)=k \}$, which are isomorphic to the homogeneous spaces $\O(2n)/\U(n)$ and $\GL(d)/(\GL(k) \times \GL(d-k))$ respectively. For good measure, we throw in a manifold  $\Ca(k,d) = \{A \in \mathbb{R}^{d \times d} : A^\tp = A \succeq 0, \, \rank(A) = k\}$ that, for technical reason (it involves reductive instead of semisimple Lie groups), is not covered by \cite[Theorem~9.1]{manrep}, but is common in manifold optimization \cite{VandereyckenAbsilVandewalle2013}.  We provide more details for these manifolds in Appendix~\ref{app:arch}. Since $\cM$ is always embedded in a space of matrices, we define
\begin{equation}\label{eq:mannorm}
\|\cM\| \coloneqq \sup_{A\in\cM}\|A\|,
\end{equation}
the radius of the smallest ball enclosing $\cM$, which can be infinite for noncompact $\cM$.

\begin{table}[h]
\caption{Weight manifolds $\cM$ of intrinsic dimension $\dim(\cM)$ in $\mathbb{R}^{d \times k}$. Those requiring $d$ to be even are denoted $2n$. We write $A$ for a point in $\cM$; $I$ for identity matrix of appropriate dimension; $J$ for the standard symplectic form $\begin{bsmallmatrix}0 & I_n \\ -I_n & 0\end{bsmallmatrix}$; $\Lambda = \diag(\lambda_1,\dots,\lambda_d)$ with $|\lambda_1| \ge \dots \ge |\lambda_d|$ taking $p+1$ distinct values each with multiplicity $k_i$, $i =1,\dots,p+1$.}
\label{tab:defs}
\centering
\footnotesize\setlength{\tabcolsep}{3pt}\renewcommand{\arraystretch}{1.2}
\begin{tabular}{@{}lllccl@{}}
\toprule
$\cM$ & Shape & Range & $\dim(\cM)$ & $\|\cM\|$
  & Definitions \\
\midrule
$\V(k,d)$ & $\mathbb{R}^{d\times k}$ & $1\!\le\!k\!\le\!d$, $d\!\ge\!2$
  & $dk{-}k(k{+}1)/2$ & $1$ & $A^\tp A=I$ \\
$\St(k,d)$ & $\mathbb{R}^{d\times k}$ & $1\!\le\!k\!\le\!d$
  & $dk$ & $\infty$ & $\rank(A)=k$ \\
$\Gr(k,d)$ & $\mathbb{R}^{d\times d}$ & $0\!<\!k\!<\!d$ & $k(d{-}k)$ & $1$
  & $A^\tp\!=A^2\!=A$, $\tr(A)=k$ \\
$\Ca(k,d)$ & $\mathbb{R}^{d\times d}$ & $0\!<\!k\!<\!d$
  & $k(2d{-}k{+}1)/2$ & $\infty$
  & $A^\tp\!=A \!\succeq\!0$, $\rank(A)\!=\!k$ \\
$\Fl(\Lambda, d)$ & $\mathbb{R}^{d\times d}$
  & $p\!\ge\!1$
  & $\sum_{i<j}k_ik_j$ & $|\lambda_1|$
  & $A^\tp\!=A$, $\operatorname{spec}(A){=}\Lambda$ \\
$\SOGr(2n)$ & $\mathbb{R}^{2n\times 2n}$ & $n\!\ge\!2$
  & $n(n{-}1)$ & $1$ & $A^\tp\! A=I$, $A^2=-I$ \\
$\LGr(2n)$ & $\mathbb{R}^{2n\times 2n}$ & $n\!\ge\!1$
  & $n(n{+}1)/2$ & $1$
  & $A{=}\bigl(\begin{smallmatrix}P&-Q\\Q&P\end{smallmatrix}\bigr), P,Q\text{ sym.}, P^2{+}Q^2{=}I, PQ{=}QP$ \\
$\PGr(k,d)$ & $\mathbb{R}^{d\times d}$ & $0\!<\!k\!<\!d$ & $2k(d{-}k)$ & $\infty$
  & $A^2=A$, $\tr(A)=k$ \\
$\GrSp(2k,2n)$ & $\mathbb{R}^{2n\times 2n}$
  & $1\!\le\!k\!\le\!n{-}1$ & $4k(n{-}k)$ & $\infty$
  & $A^\tp\! JA=J$, $A^2=I$, $\tr(A)=4k{-}2n$ \\
\bottomrule
\end{tabular}
\end{table}

\paragraph{Manifold-weighted neural networks.} We consider two architectures: multilayer perceptron (MLP) and residual network (ResNet). In the following, $\cM \subseteq \mathbb{R}^{d \times k}$ is a matrix manifold. An $\cM$-\emph{weighted perceptron with scalar gate} is
\begin{equation}\label{eq:per}
h(x) =\ReLU(t \cdot A x +b ), \quad A \in \cM, \; b \in \mathbb{R}^d, \; t \in \mathbb{R}.
\end{equation}
An $\cM$-\emph{weighted MLP} is defined to be a composition $H = h_\ell\circ\dots\circ h_1$, with $h_1,\dots,h_{\ell-1}$ taking the form above, and $h_\ell$ taking the special form $h_\ell(x) = t \cdot e_1^\tp x +b$, ensuring that $H$ is real-valued. Here $e_1$ is the first standard basis vector; there is nothing special about $e_1$, any nonzero vector could take its place. The \emph{scalar gate} feature \cite{ReZero2021} requires a word. These are learnable, input-independent real coefficients, a special case of the input-dependent gates in highway networks \cite{Highway2015}.  While scalar gates are unnecessary when $\cM$ is invariant under nonzero scaling, as is the case for linear manifolds, we require this extra parameter in our manifold-weighted MLPs to control magnitude or sign.

An $\cM$-\emph{weighted residual block with scalar gates} is
\begin{equation}\label{eq:resblock}
g(x) = x + s\cdot A\cdot\ReLU(t\cdot B x + b),
  \quad A,B\in\cM,\; b\in\mathbb{R}^d, \; s,t\in\mathbb{R}.
\end{equation}
An $\cM$-\emph{weighted ResNet} is defined to be a composition of residual blocks followed by a terminal linear map, $G(x) = t \cdot e_1^\tp(g_{\ell-1}\circ\dots\circ g_1)(x)$, with $g_1,\dots,g_{\ell-1}$ taking the form above. Here the \emph{inner} and \emph{outer scalar gates} provide parameters $t$ and $s$ to rescale the linearly transformed input and residual branch output, i.e., \eqref{eq:resblock} sans the ``$x+$'' term; the standard basis vector $e_1$ may be replaced by any nonzero vector. We write
\begin{equation}\label{eq:BM}
\mathcal{B}_{\cM}  \coloneqq  \{ g : g \text{ as in \eqref{eq:resblock}}\}, \quad \mathcal{B}'_{\cM}  \coloneqq  \{ g \in \mathcal{B}_{\cM}:  t = 1\},
\end{equation}
for the sets of $\cM$-weighted residual blocks, noting $\mathcal{B}'_{\cM}$ is just \eqref{eq:resblock} without the scalar gate $t$.

These definitions are fine when $d = k$, i.e., the weight matrices are square. When $d \ne k$, we use the weight matrices alternately in transposed and untransposed form, beginning with the transposed form. For example, the layers of an MLP alternate between $\ReLU(t A^\tp x+b)$ and $\ReLU(t A x+b)$.

Although the definitions above allow $s$ and $t$ to take any value in $\mathbb{R}$, they are bounded in our universal approximation results. For the manifolds $\cM$ in our list, given any compact $K \subseteq \mathbb{R}^d$, target function $f \in L^p(K)$, $p \in [1,\infty)$, and approximation error $\varepsilon>0$, we will construct a neural network that approximates $f$ to $\varepsilon$-accuracy using only finitely many scalar values (see Remark~\ref{app:rem:multiplier-bound}). Indeed for certain manifolds, we may choose $s$ and $t$ from $[-1,1]$, irrespective of $f$ and $\varepsilon$ (see \S\ref{sec:per-manifold}).

\subsection{Manifold-weighted MLPs are generally not universal}\label{sec:obstruction}

We begin by showing that for a standard MLP without scalar gates, restricting weights from $\mathbb{R}^{d \times k}$ to a submanifold $\cM$ would result in a loss of its well-known universality. In the following, let $h_1,\dots,h_{\ell-1}$ be of the form in  \eqref{eq:per} but with $t$ omitted, recalling that when $k \ne d$, we set $h_i(x) =\ReLU(A_i x +b_i)$ if $i$ is even and $h_i(x) =\ReLU(A_i^\tp x +b_i)$ if $i$ is odd. Let $h_\ell(x) = e_1^\tp x +b_\ell$.
\begin{proposition}[Manifold-weighted MLP without scalar gate not universal]\label{thm:nonexpansive}
Let $\|\cM\|\le 1$. Then an $\cM$-weighted MLP without scalar gates $H = h_\ell\circ\dots\circ h_1 :\mathbb{R}^d\to\mathbb{R}$ is $1$-Lipschitz.  Let $K\subseteq \mathbb{R}^d$ be compact. If $K$ has at least two points, the uniform closure of the set of all such MLPs in $C(K)$ is contained in $\Lip_1(K)$; for any $K$ with positive Lebesgue measure, its $L^p$-closure, $p\in[1,\infty)$, is also contained in $\Lip_1(K)$.
\end{proposition}

Thus any function not in $\Lip_1(K)$ cannot be approximated to arbitrary accuracy by such an MLP (see Appendix~\ref{app:obstruction}). Allowing for scalar gates with $s, t\in [-1,1]$ will not alleviate this problem.
\begin{corollary}\label{cor:manifolds}
Any $\cM$-weighted MLP without scalar gates where $\cM = \V(k,d)$, $\Gr(k,d)$, $\SOGr(d)$, $\LGr$, or $\Fl(\Lambda, d)$ with $|\lambda_1| \le 1$, is not universal in $C(K)$ or $L^p$-closure, $p\in[1,\infty)$.
\end{corollary}
This notably excludes cases with $\|\cM\| > 1$, i.e., $\cM = \St(k,d)$, $\Ca(k,d)$, $\PGr(k,d)$, $\GrSp(2k,2n)$, or $\Fl(\Lambda, d)$ with $|\lambda_1|>1$. Indeed, as shown in the first column of Table~\ref{tab:architecture-comparison}, some of these can still give universal MLPs even in the absence of scalar gates.

\section{Two techniques to prove universality}\label{sec:main}

We will show that introducing scalar gates restores $L^p(K)$-universality to some MLPs (second column of Table~\ref{tab:architecture-comparison}), and that introducing residual connections on top of that restores it to all (third column of Table~\ref{tab:architecture-comparison}). We do this through two complementary  sufficient conditions, applying one or the other to each manifold in our catalog.

\subsection{Register-Isolated Primitive Realizability (RIPR) framework}\label{sec:ripr}

\begin{figure}[!htb]
\centering
\resizebox{\linewidth}{!}{%
\begin{tikzpicture}[>={Stealth[length=1.6mm]},font=\footnotesize,yscale=0.66]
\begin{scope}
  \draw[->,gray!60!black] (-1.6,0)--(1.7,0) node[right,font=\scriptsize] {$R$};
  \draw[->,gray!60!black] (0,-0.5)--(0,1.7) node[above,font=\scriptsize] {$R'$};
  \draw[gray!50,dashed] (-0.5,-0.5)--(1.5,1.5);
  \draw[blue!75!black,very thick] (-1.2,-0.4)--(1.5,2.3);
  \draw[<->,gray!50!black] (1.0,1.0)--(1.0,1.8);
  \node[gray!40!black,anchor=west,font=\scriptsize] at (1.05,1.4) {$+c$};
  \node[anchor=north,align=center] at (0,-0.7) {\textbf{P1 (shift):}\\$R\mapsto R+c$, $c\ge 0$};
\end{scope}
\begin{scope}[xshift=3.8cm]
  \draw[->,gray!60!black] (-1.6,0)--(1.7,0) node[right,font=\scriptsize] {$R$};
  \draw[->,gray!60!black] (0,-0.5)--(0,1.7) node[above,font=\scriptsize] {$R'$};
  \draw[gray!50,dashed] (-0.5,-0.5)--(1.5,1.5);
  \draw[blue!75!black,very thick] (-1.5,0.4)--(0.4,0.4)--(1.5,1.5);
  \node[blue!75!black,anchor=west,font=\scriptsize] at (-1.55,0.6) {$=c$};
  \node[anchor=north,align=center] at (0,-0.7) {\textbf{P2 (max):}\\$R\mapsto\max\{R,c\}$};
\end{scope}
\begin{scope}[xshift=7.6cm]
  \draw[->,gray!60!black] (-1.6,0)--(1.7,0) node[right,font=\scriptsize] {$R$};
  \draw[->,gray!60!black] (0,-0.7)--(0,1.7) node[above,font=\scriptsize] {$R'$};
  \draw[gray!50,dashed] (-0.6,-0.6)--(1.5,1.5);
  \draw[blue!75!black,very thick] (-0.6,-0.6)--(0.0,0.0)--(1.5,2.5);
  \node[blue!75!black,anchor=south,font=\scriptsize] at (1.4,2.4) {$\gamma{>}0$};
  \draw[red!70!black,very thick,dashed] (-0.6,-0.6)--(0.0,0.0)--(1.5,0.6);
  \node[red!70!black,anchor=north,font=\scriptsize] at (1.4,0.55) {$\gamma{<}0$};
  \node[anchor=north,align=center] at (0,-0.85) {\textbf{P3 (hinge):}\\$R\mapsto R+\gamma\,\ReLU(aR+\beta)$};
\end{scope}
\begin{scope}[xshift=11.4cm]
  \draw[->,gray!60!black] (-1.6,0)--(1.7,0) node[right,font=\scriptsize] {$R_j$};
  \draw[->,gray!60!black] (0,-0.5)--(0,1.7) node[above,font=\scriptsize] {$R_i'$};
  \draw[gray!50,dashed] (-1.5,1.0)--(1.7,1.0);
  \node[gray!40!black,anchor=south west,font=\scriptsize] at (-1.55,1.0) {$R_i^{(0)}$};
  \draw[blue!75!black,very thick] (-1.5,1.0)--(0.0,1.0)--(1.5,2.5);
  \node[anchor=north,align=center] at (0,-0.7) {\textbf{P4 (add from $j$):}\\$R_i\mapsto R_i+\ReLU(R_j)$};
\end{scope}
\end{tikzpicture}}

\par\smallskip
\resizebox{\linewidth}{!}{%
\begin{tikzpicture}[>={Stealth[length=2mm]},font=\footnotesize,yscale=0.66]
\begin{scope}
  \draw[->,gray!60!black] (-0.2,0)--(4.2,0) node[right,font=\scriptsize] {$x$};
  \draw[->,gray!60!black] (0,-0.2)--(0,3.0) node[above,font=\scriptsize] {$R$};
  \draw[blue!75!black,very thick]
    (-0.1,0.6)--(0.7,0.6)--(1.2,2.1)--(1.8,2.1)--(2.3,1.3)--(2.9,1.3)--(3.4,2.6)--(3.9,2.6)--(3.95,0.6)--(4.15,0.6);
  \node[gray!55!black,font=\scriptsize,anchor=east] at (-0.05,0.6) {$T$};
  \node[anchor=south,font=\scriptsize] at (1.5,2.15) {$S_1$};
  \node[anchor=south,font=\scriptsize] at (2.6,1.35) {$S_2$};
  \node[anchor=south,font=\scriptsize] at (3.65,2.65) {$S_3$};
  \node[anchor=north,align=center] at (2,-1.05) {\textbf{Stage~1: distinct levels} (P3)\\
    a different level $S_\nu>T$ for each cell};
\end{scope}
\begin{scope}[xshift=5.25cm]
  \draw[->,gray!60!black] (-0.2,0)--(4.2,0) node[right,font=\scriptsize] {$x$};
  \draw[->,gray!60!black] (0,-0.2)--(0,3.0) node[above,font=\scriptsize] {$R$};
  \draw[gray!55,thin,dashed]
    (0.2,0.6)--(0.7,0.6)--(1.2,2.1)--(1.8,2.1)--(2.3,1.3)--(2.9,1.3)--(3.4,2.6)--(3.9,2.6)--(3.95,0.6);
  \draw[gray!55,thin,dashed] (-0.1,0.6)--(0.2,0.6);
  \draw[gray!55,thin,dashed] (3.95,0.6)--(4.15,0.6);
  \node[gray!55!black,font=\scriptsize,anchor=east] at (-0.05,0.6) {$T$};
  \draw[blue!75!black,very thick]
    (-0.1,0.0)--(0.7,0.0)--(1.2,1.5)--(1.8,1.5)--(2.3,0.7)--(2.9,0.7)--(3.4,2.0)--(3.9,2.0)--(3.95,0.0)--(4.15,0.0);
  \node[anchor=north,align=center] at (2,-1.05) {\textbf{Stage~2: threshold and subtract}\\
    $R\mapsto\max\{R,T\}-T$};
\end{scope}
\begin{scope}[xshift=10.5cm]
  \draw[->,gray!60!black] (-0.2,0)--(4.2,0) node[right,font=\scriptsize] {$x$};
  \draw[->,gray!60!black] (0,-1.0)--(0,2.5) node[above,font=\scriptsize] {$R$};
  \draw[blue!75!black,very thick] (0.2,0.0)--(0.7,0.0)--(1.2,1.0)--(1.8,1.0)--(2.3,-0.5)--(2.9,-0.5)--(3.4,1.8)--(3.9,1.8)--(3.95,0.0);
  \node[anchor=south,font=\scriptsize] at (1.5,1.05) {$y_1$};
  \node[anchor=north,font=\scriptsize] at (2.6,-0.5) {$y_2$};
  \node[anchor=south,font=\scriptsize] at (3.65,1.85) {$y_3$};
  \node[gray!50!black,font=\scriptsize,anchor=west] at (-0.1,1.95) {$\gamma_m<-1$};
  \node[anchor=north,align=center] at (2,-1.05) {\textbf{Stage~3: target values} (P3$_{\gamma<-1}$)\\
    cell levels $\to$ target values $y_m$};
\end{scope}
\end{tikzpicture}}
\caption{\textbf{Top:} The four primitive operations P1--P4, with $R$ denoting a register value.
\textbf{Bottom:} A one-dimensional illustration of how these operations approximate a piecewise-constant target. Successive P3 operations first assign each grid interval, away from its boundaries, a distinct value $S_\nu>T$. Next, $R\mapsto\max\{R,T\}-T$ sets values at or below the threshold $T$ to zero and changes each interval value to $S_\nu-T$. Further P3 operations replace these distinct levels by the prescribed target values $y_\nu$, starting with the largest level. In $d$ dimensions, the coordinatewise interval values are chosen so that their sum distinguishes the grid cells. P4 forms this sum in register~1 before the same thresholding and target-value assignment.}
\label{fig:p1p4-primitives}\label{fig:p1p4-program}
\end{figure}
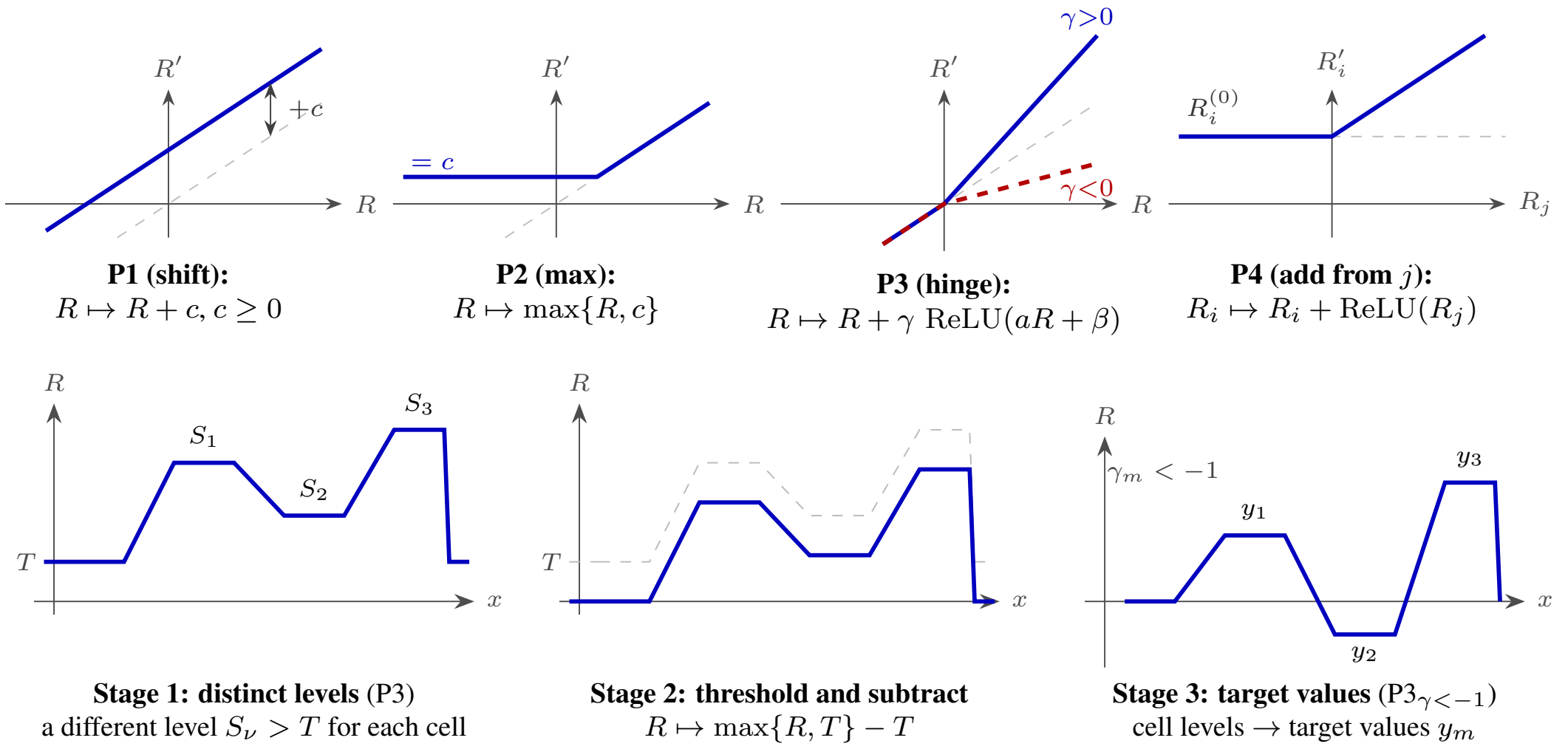

We introduce some inevitable jargon. We will reduce $L^p$-universality to composing four types of operations, called \emph{primitives}.  
Our framework here uses the P1--P4 primitives:  We call a coordinate of the residual stream a \emph{register}. For an $\cM$-weighted residual block $g(x)=x+s\cdot A\cdot\ReLU(t\cdot Bx+b)$, fix a coordinate $i$. We say that $g$ \emph{isolates} register $i$ on $K$ if $g(x)=x+c_i(x)\,e_i$ with $g(x)_j=x_j$ for $j\ne i$. Each primitive updates one coordinate $x_i$ and keeps all other coordinates fixed: P1 adds $c\ge0$; P2 replaces $x_i$ by $\max\{x_i,c\}$, $c\in\mathbb R$; P3 replaces it by $x_i+\gamma\ReLU(a x_i+\beta)$, $\gamma,a,\beta\in\mathbb R$; and P4 replaces it by $x_i+\ReLU(x_j)$, $j\ne i$. A finite composition of these functions is called a P1--P4 \emph{program} (only used in the appendix).  Think of these primitives as ResNet analogs of elementary row operations in Gaussian elimination. We illustrate them in Figure~\ref{fig:p1p4-primitives}.

\begin{definition}[RIPR]\label{def:ripr}
We say that $\mathcal{B}_{\cM}$ as in \eqref{eq:BM} satisfies \emph{Register-Isolated Primitive Realizability} or RIPR with bound
$\cprim\in \mathbb{N}$ on the number of residual blocks per primitive if, for every compact set $K_0\subseteq \mathbb{R}^d$, the following conditions are satisfied by the primitives P1--P4:
\begin{enumerate}[(a)]
  \item For \textbf{P3}, given any $i\in\{1,\ldots,d\}$ and any
    $\gamma,a,\beta\in\mathbb{R}$, there is a composition
    $\Gamma_{i,\gamma,a,\beta}$ of at most $\cprim$ blocks from
    $\mathcal{B}_{\cM}$ such that, for every $x\in K_0$,
    \[
      \Gamma_{i,\gamma,a,\beta}(x)_i
      =
      x_i+\gamma\,\ReLU(a x_i+\beta),
      \qquad
      \Gamma_{i,\gamma,a,\beta}(x)_j=x_j, \; j\ne i.
    \]
The conditions on \textbf{P1} and \textbf{P2} are special cases of that on P3: $\gamma=1$, $a=0$, $\beta=c\ge 0$ gives P1, and $\gamma=1$, $a=-1$, $\beta=c$ gives P2.
  \item\label{RIPRb} For \textbf{P4}, whenever $i\ne j$, there is a composition
    $\Gamma_{i\leftarrow j}$ of at most $\cprim$ blocks from
    $\mathcal{B}_{\cM}$ such that, for every
    $x\in K_0$ with $x_j\ge 0$,
    \[
      \Gamma_{i\leftarrow j}(x)_i=x_i+x_j,
      \qquad
      \Gamma_{i\leftarrow j}(x)_k=x_k, \; k \notin\{i,j\}.
    \]

\end{enumerate}
\end{definition}
The condition in \ref{RIPRb} permits changes to the coordinate $x_j$. In our construction, $x_j$ is nonnegative when added to $x_i$. Its value after the addition is not needed to compute the accumulated coordinate.

\bigskip

\begin{theorem}[RIPR implies $L^p$-universality]\label{thm:ripr}
If $\mathcal{B}_{\cM}$ in \eqref{eq:BM} satisfies RIPR with at most $\cprim$ residual blocks per primitive,  then the $\cM$-weighted ResNet class $G(x)=a^\tp (g_{\ell-1}\circ\cdots\circ g_1)(x)$ is dense in $L^p(K)$ for every $p\in[1,\infty)$, every compact $K\subseteq \mathbb{R}^d$, and any fixed nonzero $a\in\mathbb{R}^d$.  For any approximation tolerance $\varepsilon>0$, the depth $\ell = \ell(\varepsilon)$ may be chosen so that $\ell(\varepsilon)\le N(\varepsilon)\cdot\cprim + 1$, with $N(\varepsilon)$ the number of primitives used in Theorem~\ref{app:thm:p1p4-l1-density} for the chosen target function and $\varepsilon$.
\end{theorem}

\begin{proof}
The proof may be found in Appendix~\ref{app:ripr}.
\end{proof}

\paragraph{Depth for targets of bounded variation.} For a fixed box $Q\subseteq \mathbb{R}^d$ and a bounded $f\in\BV(Q)$, a family with exact RIPR using at most $\cprim$ residual blocks per primitive admits approximants in $L^1(Q)$ with $\ell(\varepsilon)=O(\cprim\varepsilon^{-d})$, where the constant
depends on $Q$, $d$, $f$, and $\cM$; no bound on the scalar gates as $\varepsilon\to0$ is asserted.  The argument, given in  Remark~\ref{app:rem:depth-comparison}, uses cell averages on a uniform grid and the primitive count of Theorem~\ref{app:thm:p1p4-l1-density}.
The same rate holds for a bounded $f$ on an arbitrary compact $K\subseteq Q$ if the averages of $f$ over the intersections of $K$ with dyadic grid cells of mesh size $h$ have $L^1$-error on the order of $O(h)$.

\paragraph{P3 from one residual block.} For a realization of P3 by one residual block, fix register $i$ and suppose that there are matrices $A, B \in \cM \subseteq \mathbb{R}^{d \times k}$ with $A e_{j}=\mu e_i$ with $\mu\ne0$ and $\mathrm{row}_{j}(B) = \nu e_i^\tp$ when $d = k$ and $\mathrm{row}_{j}(B^\tp) = \nu e_i^\tp$ when $d \ne k$, with  $\nu \ne 0$. So the $j$th coordinate of $Bx$ or $B^\tp x$ depends only on $x_i$, and the $j$th column of $A$ is parallel to $e_i$. Choose the bias vector $b$ so that, apart from the $j$th coordinate, all other  coordinates of $tBx+b$ or $tB^\tp x+b$ are strictly negative on the compact set (see Lemma~\ref{app:lem:bias-kill} for details).  The block becomes
\begin{equation}\label{eq:rih-atom}
  g(x)= x + s\mu\ReLU(\nu t\, x_i + b_{j}) e_i,
\end{equation}
which realizes $\mathrm{P3}(i, \gamma, a, \beta)$ at $\nu t = a$, $b_{j} = \beta$, $s = \gamma/\mu$. P4 may be similarly realized using a separate pair of matrices. Where such matrices exist, one residual block suffices for each primitive. Each manifold supplies its own pair $(A, B)$. Table~\ref{tab:witnesses} in Appendix~\ref{app:per-manifold} summarizes the matrix choices, and Appendix~\ref{app:proofs} contains the proofs for each manifold.

\begin{figure}[!htb]
\centering
\setlength{\abovecaptionskip}{4pt}
\resizebox{\linewidth}{!}{%
\begin{tikzpicture}[>={Stealth[length=2mm]},font=\footnotesize,yscale=0.6,
  boxline/.style={draw=gray!50!black},
  block/.style={boxline,rounded corners=2pt,minimum height=7mm,minimum width=10mm,fill=blue!8},
  reg/.style={boxline,inner sep=1pt,minimum height=3.5mm,minimum width=4mm,fill=gray!10},
  emph/.style={fill=blue!22}]
\node[reg,emph] (xi) at (0,0) {$x_i$};
\node[reg,above=0pt of xi] (x2) {\raisebox{1.8pt}[\height][\depth]{\scalebox{0.6}{$\vdots$}}};
\node[reg,above=0pt of x2] (x1) {$x_1$};
\node[reg,below=0pt of xi] (xj) {\raisebox{1.8pt}[\height][\depth]{\scalebox{0.6}{$\vdots$}}};
\node[reg,below=0pt of xj] (xd) {$x_d$};
\node[above=1pt of x1,xshift=3mm,font=\scriptsize] (inputlabel) {input $x$};
\node[block] (B) at (1.35,0) {$B\in\cM$};
\node[above=0.5mm of B,font=\scriptsize,align=center] {$j$th row\\[1pt] $\nu e_i^\tp$};
\node[block,minimum width=8mm] (t) at (2.7,0) {$\,\cdot t$};
\begin{scope}[xshift=3.95cm,yshift=0]
  \draw[gray!50,thin] (-0.6,0) -- (0.6,0);
  \node[gray!50!black,font=\scriptsize,anchor=north east,inner sep=1pt] at (-0.6,-0.24) {$0$};
  \fill[red!55!black] (-0.5,-0.7) rectangle (-0.36,0);
  \fill[red!55!black] (-0.28,-0.55) rectangle (-0.14,0);
  \fill[blue!70!black] (-0.06,0) rectangle (0.08,0.55);
  \fill[red!55!black] (0.16,-0.65) rectangle (0.30,0);
  \fill[red!55!black] (0.38,-0.50) rectangle (0.52,0);
  \node[blue!70!black,font=\scriptsize,anchor=west,inner sep=1pt] at (0.13,0.6) {$j$};
  \draw[thin,boxline] (-0.6,-0.85) rectangle (0.6,0.85);
  \node[font=\scriptsize,anchor=south] at (0,0.85) {$tBx +b$};
\end{scope}
\begin{scope}[xshift=5.4cm,yshift=0]
  \draw[gray!50,thin] (-0.6,0) -- (0.6,0);
  \fill[red!30!gray] (-0.5,-0.02) rectangle (-0.36,0.02);
  \fill[red!30!gray] (-0.28,-0.02) rectangle (-0.14,0.02);
  \fill[blue!70!black] (-0.06,0) rectangle (0.08,0.55);
  \fill[red!30!gray] (0.16,-0.02) rectangle (0.30,0.02);
  \fill[red!30!gray] (0.38,-0.02) rectangle (0.52,0.02);
  \draw[thin,boxline] (-0.6,-0.85) rectangle (0.6,0.85);
  \node[font=\scriptsize,anchor=south] at (0,0.85) {$\ReLU$};
\end{scope}
\node[block,minimum width=8mm] (s) at (6.65,0) {$\,\cdot s$};
\node[block] (A) at (7.9,0) {$A\in\cM$};
\node[above=0.5mm of A,font=\scriptsize,align=center] {$j$th column\\[1pt]$e_i$};
\node[boxline,circle,minimum size=5mm,inner sep=0pt] (plus) at (9.1,0) {$+$};
\node[reg,emph] (yi) at (10.15,0) {$g(x)_i$};
\node[reg,above=0pt of yi] (y2) {\raisebox{1.8pt}[\height][\depth]{\scalebox{0.6}{$\vdots$}}};
\node[reg,above=0pt of y2] (y1) {$x_1$};
\node[reg,below=0pt of yi] (yj) {\raisebox{1.8pt}[\height][\depth]{\scalebox{0.6}{$\vdots$}}};
\node[reg,below=0pt of yj] (yd) {$x_d$};
\node[above=1pt of y1,font=\scriptsize] (outputlabel) {output $g(x)$};
\draw[->] (xi.east) -- (B.west);
\draw[->] (B.east) -- (t.west);
\draw[->] (t.east) -- (3.35,0);
\draw[->] (4.55,0) -- (4.8,0);
\draw[->] (6.0,0) -- (s.west);
\draw[->] (s.east) -- (A.west);
\draw[->] (A.east) -- (plus.west);
\draw[->] (plus.east) -- (yi.west);
\coordinate (skiptop) at ($(inputlabel.north)+(0,2pt)$);
\draw[->,gray] (xi.west) -- (-0.4,0) |- (skiptop) -| (plus.north);
\end{tikzpicture}}%
\caption{A P3 update from one residual block $x+s\,A\,\mathrm{ReLU}(t\,Bx+b)$, illustrated with $Ae_j=e_i$. The biases make every ReLU entry except the $j$th coordinate zero. Multiplication by $A$ then changes only the $i$th coordinate in the output.}
\label{fig:rih-atom}
\end{figure}
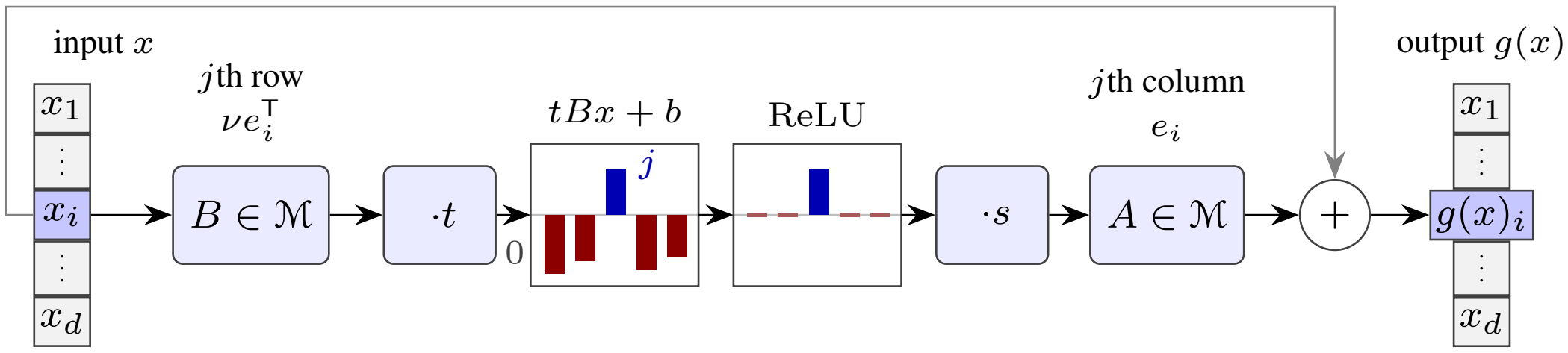

\paragraph{Worked example: Grassmannian.} For $\cM = \Gr(k,d)$, $1 \le k< d$, P3 is realized by
\[
A = B = e_i e_i^\tp +  q_2 q_2^\tp + \dots + q_k q_k^\tp \in \Gr(k,d),
\]
a rank-$k$ projector, with orthonormal $q_2,\dots,q_k \in e_i^\perp$. Since $(B x)_i = x_i$, we have $\nu = 1$. We set the bias vector $b$ so that  $b_j < - |t| \sqrt{d} \sup_{x \in K} \|x\|_\infty -|\beta|$ whenever $j \ne i$, suppressing inactive ReLU contributions. Since $A e_i = e_i$, the residual update changes only the  $i$th coordinate. Setting $s = \gamma$, $t = a$, $b_i = \beta$ gives $g(x)_i = x_i + \gamma\,\mathrm{ReLU}(a x_i + \beta)$, realizing P3 exactly in one residual block with $A,B\in\Gr(k,d)$ (see Appendix~\ref{app:grassmann}, Lemma~\ref{app:lem:gadget} for details). P4 uses a similar pair of matrices $A, B$ but with $A$ rotated through the $(e_i + e_j)$-direction (see Appendix~\ref{app:grassmann}, Lemma~\ref{app:lem:coupling}).

\paragraph{Approximate RIPR.} RIPR above requires each primitive operation to be realized exactly. For $\PGr(k,d)$ and $\GrSp(2k,2n)$, our constructions approximate the P3 primitive by a residual block
\[
  g(x)=x+\gamma\ReLU(a x_i+\delta x_j+\beta)e_i,
  \quad j\ne i,
\]
where $\delta > 0$ can be arbitrarily small. On each compact set reached by the residual stream, this additional term produces a uniformly vanishing error. We call the ability to approximate each RIPR primitive operation uniformly the \emph{approximate RIPR condition}. Since the primitives are Lipschitz and only finitely many are composed, sufficiently small errors in the individual updates keep the final output arbitrarily close to that of the exact composition. Thus approximate RIPR still gives us $L^p(K)$-universality (see Corollary~\ref{cor:approx-ripr}).

\subsection{Cross-Axis Fold-and-Cut (CAFC) framework}\label{sec:op}

Exact or approximate RIPR is enough to establish universality for every $\cM$ in Table~\ref{tab:architecture-comparison}. However, for some $\cM$, the RIPR route requires both inner and outer scalar gates. We introduce a more efficient fold-and-cut construction that replaces the inner scalar gate $t$ by a rotated frame: each fold depends on the component along one direction and changes the component along a perpendicular direction. We give the formal definition below:

\begin{definition}[CAFC]\label{def:op-fold}
We say that $\mathcal{B}'_{\cM}$ as in \eqref{eq:BM} satisfies the \emph{cross-axis fold-and-cut} condition or CAFC if (i) there exists a orthonormal basis $w_1,\dots,w_d$ of $\mathbb{R}^d$ that is \emph{totally-nonzero}, i.e., every coordinate in every $w_1,\dots,w_d$ is nonzero, and, in addition, $w_d$ has all  coordinates positive; and (ii) there exists a dense set $\mathcal D\subseteq\{v\in w_d^\perp:\|v\|=1\}$ such that the following hold for every compact $K\subseteq \mathbb{R}^d$, every nonzero $c\in\mathbb{R}$, and every $\beta\in\mathbb{R}$:
\begin{enumerate}[(a)]
  \item\label{CAFCa} For each $i=1,\dots,d-1$, there exist $A,B\in\cM$, $b\in\mathbb{R}^d$, and $s\in\mathbb{R}$ such that
    \[
      x+s\cdot A\cdot\ReLU(Bx+b)
      = x + c\cdot \ReLU(w_d^\tp x+\beta) \cdot w_i \qquad \text{for all } x\in K.
    \]
  \item\label{CAFCb} For each $v\in\mathcal D$, there exist $A,B\in\cM$, $b\in\mathbb{R}^d$, and $s\in\mathbb{R}$ such that
    \[
      x+s\cdot A\cdot\ReLU(Bx+b)
      = x + c\cdot  \ReLU(v^\tp x+\beta) \cdot w_d \qquad \text{for all } x\in K.
    \]
\end{enumerate}
\end{definition}
For manifolds $\cM\subseteq\mathbb{R}^{d\times k}$ with $k<d$, the same condition is imposed on the blocks $x\mapsto x+s A\ReLU(B^\tp x+b)$ with $b\in\mathbb{R}^k$ (see Definition~\ref{app:def:op-fold}).

\paragraph{Folds and cuts.}
A piecewise-affine \emph{fold} along two basis directions has the form (see Figure~\ref{fig:cafc-atom})
\begin{equation}\label{eq:op-atom}
  \mathcal F(x) = x + c \ReLU(w_j^\tp x + \beta) w_i,
  \qquad i\ne j.
\end{equation}
So in \ref{CAFCa}, $j=d$; and in \ref{CAFCb}, $i=d$ and $v\in\mathcal D$ takes the place of $w_j$. In each case, the fold operation leaves the component along its ReLU argument's direction unchanged. Like the primitive P4 in RIPR, a fold may be viewed as a nonlinear analog of row addition in Gaussian elimination: it adds a ReLU function of one component to another. To approximate a target function, we first choose a continuous approximation of it in $L^p(K)$ and \emph{cut} $K$ into strips by dividing the range of $w_d^\tp x$ into short intervals. Folds of the form in \ref{CAFCa} then translate the strips apart, except on narrow transition bands at their boundaries (see Figure~\ref{fig:cafc-program}). Folds of the form in \ref{CAFCb} then add a finite sum of ReLU terms, depending on these translated coordinates, to $w_d^\tp x$. The sum accounts for the other contributions to the first coordinate, i.e., in the direction $e_1$, so that this coordinate approximates the continuous target away from the boundary bands. The error on the bands stays bounded independently of their widths; making the bands sufficiently narrow gives the desired $L^p$ approximation (see Theorem~\ref{app:thm:op}).

\paragraph{Worked example: Stiefel manifold.}
For $\cM = \V(k,d)$, $1\le k< d$, a CAFC fold can be realized by Stiefel frames whose first columns encode the directions $w_i$ and $v$ in Definition~\ref{def:op-fold}. Given $w_i$ and $v\in w_i^\perp$, set $\hat v = v/\|v\|$, extend $\{w_i\}$ to a Stiefel frame $A=[w_i,q_2,\dots,q_k]\in\V(k,d)$ and $\{\hat v\}$ to $B=[\hat v,r_2,\dots,r_k]\in\V(k,d)$.  Then $A e_1 = w_i$ and $\mathrm{row}_1(B^\tp) = \hat v^\tp$, so the first component of $B^\tp x$ is $\hat v^\tp x = \|v\|^{-1} v^\tp x$.  The $j$th coordinate of the bias vector, $b_j$, is chosen so that $b_j < -\sup_{x\in K}\|x\|_2$ for all $j\ge2$; this suppresses the remaining ReLU contributions.  Setting the first coordinate $b_1$ so that $\beta = \|v\|b_1$ and $s$ so that $c = s\|v\|^{-1}$ gives us $g(x) = x + c\ReLU(v^\tp x + \beta)w_i$, which is exactly the CAFC fold. The map $(s, b_1) \mapsto (c, \beta)$ is a bijection $\mathbb{R}^2 \to \mathbb{R}^2$, so all CAFC fold parameters are realizable (see Appendix~\ref{app:stiefel}, Proposition~\ref{prop:stiefel-op-port}).  The folds in \ref{CAFCb} are realized by the same construction, with $w_d$ in place of $w_i$ and with $v\in\mathcal D$.

\bigskip

\begin{theorem}[CAFC implies $L^p$-universality]\label{thm:op}
Let $d\ge 2$.  If $\mathcal{B}'_{\cM}$ in \eqref{eq:BM} satisfies CAFC, then the $\cM$-weighted ResNet class with the fixed linear output $x\mapsto e_1^\tp x$ is dense in $L^p(K)$ for every $p\in[1,\infty)$ and every compact $K\subseteq \mathbb{R}^d$.
\end{theorem}

\begin{proof}
The proof may be found in Appendix~\ref{app:op}.
\end{proof}

\paragraph{Macro-CAFC.} The CAFC condition above requires each fold to be realized by one residual block. Allowing a composition of residual blocks to realize each fold gives what we call the \emph{macro-CAFC} variant. For $\SOGr(d)$ and $\GrSp$, the CAFC condition fails, but the macro-CAFC variant (see Theorem~\ref{app:thm:macro-op}) realizes each fold exactly on the compact set reached at that step by a composition of $O(d^2)$ residual blocks, delivering the same scalar-output approximant at an $O(d^2)$ block overhead per fold.

\subsection{Verifying RIPR and CAFC}\label{sec:per-manifold}

To obtain the universality claimed in the rightmost column of Table~\ref{tab:architecture-comparison}, we check that each of these manifolds satisfy either the RIPR or CAFC conditions. Table~\ref{tab:main} provides a summary of which condition applies, and whether inner and outer gates are required for each manifold in Table~\ref{tab:architecture-comparison}.

\begin{theorem}[Universal approximation of manifold-weighted ResNets]\label{thm:catalog-universal}
For every manifold $\cM$ listed in Table~\ref{tab:architecture-comparison}, and every compact $K\subseteq \mathbb{R}^d$, the class of $\cM$-weighted ResNets  with scalar gates and a terminal linear map $x\mapsto a^\tp x$, for any fixed nonzero $a\in\mathbb{R}^d$, is dense in $L^p(K)$ for every $p\in[1,\infty)$.
\end{theorem}
\begin{proof}
In Appendix~\ref{app:per-manifold}, we verify either exact or approximate RIPR for every row of Table~\ref{tab:main}, as shown in Corollaries~\ref{cor:stiefel-ripr-port}, \ref{cor:full-rank-stiefel-ripr} and~\ref{cor:psd-grassmann-inclusion}, Theorem~\ref{app:thm:grassmann}, and Propositions~\ref{prop:fixed-spec-port}, \ref{prop:diii-rih}, \ref{app:prop:lgr}, \ref{prop:oblique-port} and~\ref{app:prop:grsp}. So Theorem~\ref{thm:ripr} or Corollary~\ref{cor:approx-ripr} gives
density in $L^p(K)$.  The gate choices in the last column of Table~\ref{tab:main} follow from verifying CAFC combined with Theorem~\ref{app:thm:op}. Proposition~\ref{prop:stiefel-op-port} and Remark~\ref{rem:od-op-port} address $\V(k,d)$ with $d\ge2$; Theorem~\ref{thm:d2-gatefree} and
Corollary~\ref{cor:psd-grassmann-inclusion} address $\Gr(k,d)$ and $\Ca(k,d)$; Proposition~\ref{prop:oblique-op-port} addresses $\PGr(k,d)$; and
Corollary~\ref{app:cor:lgr-op-route} addresses $\LGr$. For the manifolds requiring the macro-CAFC argument, Corollary~\ref{cor:macro-op-diii-grsp} addresses $\SOGr(d)$ and $\GrSp$; the case of $\St(k,d)$ in every dimension follows from Corollary~\ref{cor:full-rank-stiefel-ripr}, which uses no scalar gates.
\end{proof}
As shown in Table~\ref{tab:main}, when we use CAFC (as opposed to RIPR), with the exception of $\Fl(\Lambda, d)$, the conclusion of Theorem~\ref{thm:catalog-universal} remains true even when the inner scalar gate $t$ is dropped; and in the case of $\St(k,d)$, no scalar gate is required for universality.

\paragraph{Unit-bounded gates.}
\phantomsection\label{cor:unit-bounded-multiplier-residual}
For $\Gr(k,d)$ with $d\ge2$, $1\le k<d$, and $\V(k,d)$ with $d\ge2$, $1\le k\le d$, as well as $\SOGr(d)$ and $\LGr$, which all satisfy $\|\cM\|=1$, the residual networks achieve $L^p(K)$-universality even when the scalar gates are restricted to $s_\ell,t_\ell\in[-1,1]$. We present the detailed gate regularity analysis in Appendix~\ref{app:unit-bounded-multiplier}, where Theorem~\ref{thm:bg-ca} addresses the manifolds satisfying the CAFC condition, and Theorem~\ref{thm:bg-macro} the macro-CAFC cases such as $\SOGr(d)$. This is in contrast with the MLP obstruction in Section~\ref{sec:obstruction}. We do not know if $\Fl(\Lambda, d)$-weighted ResNets with unit-bounded gate are universal.

\section{Experiments}\label{sec:experiments}

We present empirical evidence to support our theoretical results. The first is a controlled experiment that  illustrates the effect of the Lipschitz condition in Proposition~\ref{thm:nonexpansive} and that of the residual connections in \S\ref{sec:main}. Our second and third train manifold-weighted MLP classifiers on CIFAR-10 and manifold-weighted nanoGPT on OpenWebText repectively. We report favorable findings, suggesting that manifold-weighted neural networks are a serious contender for simultaneously reducing the number of parameters, regularizing the network, and improving generalization behavior, at nearly negligible cost in fitting errors. In particular, the last part supports our expressivity theory, i.e., such manifold-weighted networks are as expressive as standard MLPs and ResNets.

\subsection{Synthetic experiments}\label{ssec:synth}\label{ssec:op-construction}

We demonstrate, via separate training experiments on a $2$-Lipschitz linear target function, that a Grassmann MLP can at best reach a three-seed mean final MSE of about $0.135$, whereas  a Grassmann ResNet with scalar gates can achieve $3\times10^{-4}$. This illustrates the nonexpansive obstruction in Proposition~\ref{thm:nonexpansive}. Nevertheless, expressivity does not ensure successful optimization: a Grassmann ResNet can still train poorly on an $8$-Lipschitz sawtooth function (Appendix~\ref{appsub:synth}, Table~\ref{tab:synth-detail}).

\subsection{Larger-scale studies on real data}\label{ssec:finite-scale-pointer}

In Appendix~\ref{appsub:cifar-cseries}, we train an eight-layer MLP of width $512$ for $400$ epochs using AdamW on CIFAR-10. Mean final test accuracy over five runs ($\pm$ sample SD) are: (a) $58.23\pm0.45\%$ with unconstrained and dense weight matrices; (b) $66.79\pm0.14\%$ with hidden weight matrices in $\Gr(160,512)$ computed by updating the weight matrix as if it is unconstrained and then projecting it back onto $\Gr(160,512)$; and (c) $66.68\pm0.15\%$ with the same $\Gr(160,512)$-weight matrices but computed by representing weight matrices as $QQ^\tp$ with orthonormal $Q\in\mathbb{R}^{512\times160}$. Note that version (c) uses $512\times160$ parameters per hidden matrix compared to $512\times512$ in versions (a) and (b). The results for (a), (b), and (c) are respectively given in the rows labeled C0, C6, and C9 in Table~\ref{tab:cifar-cseries}, Appendix~\ref{appsub:cifar-cseries}, which features many other variations.

In Appendix~\ref{appsub:nanogpt-setup}, we experiment with LLMs. We take the standard implementation of nanoGPT with six layers trained end-to-end on OpenWebText, with model width $d_0=384$ and about $30$ million parameters, for 20{,}001 updates, or about $2.62$ billion tokens. We choose our query and key weights from $\Gr(k,384)$, parameterized in the form $QQ^\tp$ with $Q\in\V(k,384)$. We also did it for query and key weights that are simply rank-$k$, i.e., of the form $XY^\tp$, $X,Y\in\mathbb{R}^{384\times k}$. We vary $k$ and found that optimal query matrices and key matrices are attained when $k = 64$. Final validation cross-entropy (nats/token, mean $\pm$ sample SD) is $3.7074 \pm 0.0108$ for $\Gr(64,384)$-weights and $3.7053 \pm 0.0142$ for rank-$k$ weights, although the latter requires twice as many query/key factor entries. For unconstrained weights, the numbers are $3.6831 \pm 0.0079$. Evidently, there is hardly any loss in efficacy  when we restrict to $\Gr(64,384)$, a much lower-dimensional submanifold  of $\mathbb{R}^{384 \times 384}$. See Tables~\ref{tab:provenance} and~\ref{tab:nanogpt-lowrank}, Appendix~\ref{appsub:nanogpt-setup}.

\section{Discussion}\label{sec:discussion}

We established the $L^p(K)$-universality of manifold-weighted residual networks with scalar gates for all matrix manifolds listed in Table~\ref{tab:main}. The conclusion is that by limiting our weight matrices to these manifolds, we gain favorable geometric properties but suffer no loss in expressivity. This provides the impetus for looking into this more efficient, better-conditioned class of neural networks. We discuss some limitations of our work and potential remedies in Appendices~\ref{app:extensions} and \ref{app:future}.

\paragraph{Reproducibility.}
Architectural specifications, hyperparameters, seeds, and per-experiment provenance are given in Appendix~\ref{app:expt}; code is available at \url{https://github.com/7pocheR/manifold_weighted_neural_networks}.

\begin{ack}
JR and LH are partially supported by a Vannevar Bush Faculty Fellowship ONR N000142312863. We thank  Rongbiao Thomas Wang for very helpful discussions.
\end{ack}

\newpage
\appendix

\section{Architecture and manifold definitions}\label{app:arch}

In this appendix, we give the defining equations and operator-norm
facts for the matrix manifolds used in the main body and specify the
network architectures \eqref{app:eq:mlp},
\eqref{app:eq:resblock}, and \eqref{app:eq:resnet}.  For each manifold, we give the
constructions that realize the RIPR primitives (matrix choices,
bias conditions, and scalar gates) in
Appendix~\ref{app:per-manifold}.

\subsection{Matrix manifolds}\label{appsub:manifolds}

Each entry below gives a concrete parametrization or factorization
and the corresponding embedded constraint form.

\paragraph{Orthonormal Stiefel manifold.}
\begin{align*}
  \V(k, d)
  &= \bigl\{Q\begin{psmallmatrix}I_k\\0\end{psmallmatrix}
      : Q\in\O(d)\bigr\} \\
  &= \{ A \in \mathbb{R}^{d \times k} : A^\tp A = I_k \},
  \qquad 1 \le k \le d.
\end{align*}
For $k = d$: $\V(d, d) = \O(d)$ (orthogonal group).  Every
$A \in \V(k, d)$ satisfies $\|A\| = 1$.

\paragraph{Noncompact Stiefel manifold.}
\begin{align*}
  \St(k,d)
  &= \bigl\{S\begin{psmallmatrix}I_k\\0\end{psmallmatrix}
      : S\in\GL(d)\bigr\} \\
  &= \{A\in\mathbb{R}^{d\times k}:\rank(A)=k\},
  \qquad 1\le k\le d.
\end{align*}
This full column rank manifold is a noncompact open subset of
\(\mathbb{R}^{d\times k}\) and contains \(\V(k,d)\).  Since multiplying
a full column rank matrix by a nonzero scalar preserves full column
rank, the nonzero scalar gates in the rectangular residual
blocks can be absorbed into the weight matrices:
\[
  sA\,\ReLU(tB^\tp x+b)
  =
  \widetilde A\,\ReLU(\widetilde B^\tp x+b),
  \qquad
  \widetilde A=sA,\quad \widetilde B=tB .
\]
If a requested primitive has zero gain, its residual update is the
identity map, so the corresponding block can be omitted.  The constructions without scalar gates use full column rank inner
matrices: on a fixed compact set, sufficiently negative biases suppress
inactive coordinates, and RIPR constant shifts use two blocks.

\paragraph{Grassmann manifold.}
\begin{align*}
  \Gr(k, d)
  &= \{QQ^\tp : Q\in\V(k,d)\} \\
  &= \bigl\{\Pi\in\mathbb{R}^{d\times d}:
      \Pi^\tp=\Pi,\;\Pi^2=\Pi,\;\tr(\Pi)=k\bigr\},
  \qquad 0 < k < d.
\end{align*}
The factorization has the gauge $Q\mapsto QR$ for
$R\in\O(k)$.  Every $\Pi \in \Gr(k, d)$ satisfies
$\|\Pi\| = 1$.

\emph{Convention.} Throughout we write the rank or subspace
dimension first: $\V(k, d) \subseteq \mathbb{R}^{d \times k}$ and
$\Gr(k, d) \subseteq \mathbb{R}^{d \times d}$, following Absil,
Mahony, and Sepulchre~\cite{AMS2008}.

\paragraph{Fixed-rank symmetric positive semidefinite manifold.}
\begin{align*}
  \Ca(k, d)
  &= \{UU^\tp : U\in\St(k,d)\} \\
  &= \{ A \in \mathbb{R}^{d \times d}
       : A = A^\tp, \; A \succeq 0, \; \mathrm{rank}(A) = k \},
  \qquad 0 < k \le d.
\end{align*}
This is the smooth rank-exactly-$k$ stratum of the rank-bounded PSD
variety, a smooth manifold of dimension $k(2d - k + 1) / 2$.  The
Burer--Monteiro factorization $A = Q Q^\tp$, restricted to the
open full column rank domain $Q \in \mathbb{R}^{d \times k}_*
\coloneqq  \{Q : \mathrm{rank}(Q) = k\}$, provides a smooth submersion onto
$\Ca(k, d)$ modulo the $\O(k)$ gauge $Q \mapsto Q R$; fixed-rank
PSD optimization is
a standard tool in semidefinite programming and matrix-completion
literatures~\cite{BurerMonteiro2003,JourneeBachAbsilSepulchre2010,VandereyckenAbsilVandewalle2009,MassartAbsil2020}.
The unconstrained-$Q$ parametrization only guarantees $\mathrm{rank}(A)
\le k$ mathematically (the closure includes lower-rank strata), but
with random initialization and training on real data $Q$ is almost
surely full column rank, so $A = Q Q^\tp$ stays in the smooth top
stratum throughout training.  $\|A\|$ equals the largest
eigenvalue and is unbounded above on $\Ca(k, d)$, so the
nonexpansive obstruction (Proposition~\ref{thm:nonexpansive}) does
not apply.  The Grassmann manifold is the binary-spectrum substratum
$\Gr(k, d) = \{ A \in \Ca(k, d) : A^2 = A \}$.  The general
geometric definition above admits $0<k\le d$; the entry of
Table~\ref{tab:main} that obtains universality for $\Ca(k,d)$ from the inclusion
$\Gr(k,d)\subseteq \Ca(k,d)$ is restricted to $0<k<d$ throughout the
main results, since $\Gr(d,d)=\{I_d\}$ supplies no
register-isolation primitives.

To our knowledge, $\Ca(k, d)$ has not previously been studied as
a forward-pass weight manifold in ResNet blocks; the
existing ML practice with ``$Q Q^\tp$ factorization'' (e.g., the
kernel literature, LoRA variants with symmetric updates) typically
does not place the rank constraint on the same matrix used as a
forward weight.

\paragraph{Oblique projector manifold.}
\begin{align*}
  \PGr(k, d)
  &= \{S\,\mathrm{diag}(I_k,0)\,S^{-1}:S\in\GL(d)\} \\
  &= \{ P \in \mathbb{R}^{d \times d} : P^2 = P,\;\tr(P)=k \}.
\end{align*}
Each such idempotent $P$ can also be parametrized as $P=XY^\tp$ with
$X,Y\in\St(k,d)$ and $Y^\tp X=I_k$.
Elements need not be symmetric and in general
$\|P\| \ge 1$ (the manifold is non-compact with
unbounded operator norm).

\paragraph{Fixed-spectrum symmetric orbit.}
\begin{align*}
  \Fl(\Lambda, d)
  &= \{ Q \Lambda Q^\tp : Q \in \O(d) \} \\
  &= \{A\in\mathbb{R}^{d\times d}:A^\tp=A,\;
      \mathrm{spec}(A)=\Lambda\},
\end{align*}
for fixed diagonal $\Lambda = \mathrm{diag}(\lambda_1, \dots, \lambda_d)$
with $|\lambda_1| \ge \dots \ge |\lambda_d|$.  Two-eigenvalue
fixed-spectrum orbits are obtained by taking
$\Lambda = a I_k \oplus b I_{d-k}$ with $a\ne b$; the standard
Grassmann projector case is $\Lambda=I_k\oplus0_{d-k}$.
More generally, $\Fl(\Lambda, d)$ allows $\Lambda$ to have
$m\ge 3$ distinct eigenvalues with multiplicities
$k_1,\dots,k_m$ ($\sum_i k_i = d$).  The block-constant choices
of $\Lambda$ give the standard embedded real flag-manifold models.
The universality catalog uses non-scalar $\Lambda$, with $m\ge2$
distinct eigenvalues.
$\|M\| = \max_i |\lambda_i|$ for any
$M \in \Fl(\Lambda, d)$, so $\|M\| \le 1$
exactly when $|\lambda_i| \le 1$ for all $i$.

\paragraph{Complex-structure manifold $\SOGr(d)$.}
For even $d = 2n$:
\begin{align*}
  \SOGr(d)
  &= \{QJ_0Q^\tp:Q\in\O(2n)\} \\
  &= \{ J \in \mathbb{R}^{2n\times 2n}:J^\tp J=I_{2n},\;
      J^2=-I_{2n}\},
      \qquad
      J_0=\begin{psmallmatrix}0&I_n\\-I_n&0\end{psmallmatrix}.
\end{align*}
$J$ is simultaneously skew-symmetric and orthogonal
($J^\tp = -J$, $J^\tp J = I$).  Every
$J \in \SOGr(d)$ satisfies $\|J\| = 1$.
The set is empty for odd $d$ ($\det(J)^2 = \det(-I_d) = (-1)^d$
forces $d$ even).  Geometrically, $\SOGr(d)$ is the manifold of
orthogonal complex structures on $\mathbb{R}^{2n}$, equivalently
the homogeneous space $\O(2n)/\U(n)$, whose two connected components
are each isomorphic to $\SO(2n)/\U(n)$, the type-\textbf{DIII} compact
Riemannian symmetric space in Cartan's classification.

\paragraph{Symplectic Grassmannian (involution embedding).}
Let $J_{2n} = \bigl[ \begin{smallmatrix} 0 & I_n \\ -I_n & 0 \end{smallmatrix} \bigr]$
and $\Sp(2n, \mathbb{R}) = \{ X \in \mathbb{R}^{2n \times 2n} : X^\tp J_{2n} X = J_{2n} \}$.
For even $d = 2n$ and $1 \le k \le n - 1$, let
$D_k=\mathrm{diag}(I_k,-I_{n-k},I_k,-I_{n-k})$.  Then
\begin{align*}
  \GrSp(2k, \mathbb{R}^{2n})
  &= \{\mathsf{g}D_k\mathsf{g}^{-1}:\mathsf{g}\in\Sp(2n,\mathbb{R})\} \\
  &= \bigl\{ X \in \Sp(2n, \mathbb{R}) :
      X^2 = I_{2n},\; \tr(X) = 4k - 2n \bigr\}.
\end{align*}
Elements are \emph{symplectic involutions} of prescribed trace; the
$+1$-eigenspace $\ker(X - I)$ is a $2k$-dimensional symplectic
subspace, giving a bijection with the abstract symplectic
Grassmannian.  $\|X\|$ is \emph{unbounded} on $\GrSp$: $\Sp(2n, \mathbb{R})$ is non-compact,
and conjugation by ill-conditioned symplectic matrices produces
elements of arbitrarily large operator norm.

\paragraph{Lagrangian Grassmannian (realified).}
For even $d = 2n$, the real Lagrangian Grassmannian
$\LGr(2n) \cong \U(n) / \O(n)$ parametrizes
$n$-dimensional Lagrangian subspaces of $\mathbb{R}^{2n}$.  The
factorization $A+iB=ZZ^\tp$ with $Z\in\U(n)$ and the realification
$A + i B \mapsto \bigl[\begin{smallmatrix} A & -B \\ B & A \end{smallmatrix}\bigr]$ give
\begin{align*}
  \LGr(2n)
  &\cong \Bigl\{
    \begin{psmallmatrix} A & -B \\ B & A \end{psmallmatrix}
    : A+iB=ZZ^\tp,\; Z\in\U(n)
  \Bigr\} \\
  &= \Bigl\{
    \begin{pmatrix} A & -B \\ B & A \end{pmatrix}
    \in \mathbb{R}^{2n \times 2n}
    : A, B \text{ symmetric}, \; A^2 + B^2 = I_n, \; AB = BA
  \Bigr\}.
\end{align*}
Every $M \in \LGr(2n)$ is orthogonal, so
$\|M\| = 1$.  Notably,
$I_{2n} \in \LGr(2n)$ (take $A = I_n$, $B = 0$).

\paragraph{Relation to equivariant networks.}
In a $\mathsf{G}$-equivariant neural network, the weight matrices are chosen
from the intertwining algebra
\[
  \{ A \in \mathbb{R}^{n \times n} : A \rho(\mathsf{g}) = \rho(\mathsf{g}) A
     \text{ for every } \mathsf{g} \in \mathsf{G} \},
\]
a \emph{linear} subspace of $\mathbb{R}^{n \times n}$.  The
manifolds in this paper arise differently: they are \emph{orbits} of
classical groups ($\V(k, d) \cong \O(d) / \O(d - k)$,
$\Gr(k, d) \cong \O(d) / (\O(k) \times \O(d - k))$), not commutants.
The RIPR and CAFC conditions are stated for arbitrary sets of
matrices, so the universality conclusions apply to any constraint set
for which one of these conditions is verified, whether it arises from
a group orbit, from algebraic conditions, or otherwise.

\subsection{Architecture (full specification)}\label{appsub:arch-spec}

\paragraph{MLP} ($L$ hidden layers).
\begin{equation}\label{app:eq:mlp}
  \begin{aligned}
    x_0&=x,\qquad x_\ell=h_\ell(x_{\ell-1})=\ReLU(t_\ell A_\ell x_{\ell-1}+b_\ell),\quad 1\le\ell\le L,\\
    H(x)&=h_{L+1}(x_L)=t_{L+1}e_1^\tp x_L+b_{L+1}.
  \end{aligned}
\end{equation}
For square weights, $A_1,\ldots,A_L\in\cM$.
The hidden biases $b_1,\ldots,b_L\in\mathbb R^d$ and the terminal bias
$b_{L+1}\in\mathbb R$ are unrestricted.
The scalar gates $t_1,\ldots,t_{L+1}$ are arbitrary real numbers
in the class with scalar gates and all equal to one in the class without scalar gates.
For $\cM\subseteq \mathbb R^{d\times k}$, the hidden layers use weight matrices
alternately in transposed and untransposed form, starting with $A^\tp$,
with compatible biases. In the terminal map, $e_1$ has the dimension of $x_L$.

A constrained affine output followed by coordinate extraction can also be
represented by this terminal convention on compact sets. Consider
$\widetilde H(x)=e_1^\tp(a C x_L(x)+b)$, where $C$ is the next permitted
matrix in transposed or untransposed form. For a compact input set $K$,
continuity of $x_L$ allows a vector $v$ such that
$a C x_L(x)+b+v\ge0$ coordinatewise for every $x\in K$. Thus
\[
  x_{L+1}(x)=\ReLU(a C x_L(x)+b+v),\qquad
  \widetilde H(x)=e_1^\tp x_{L+1}(x)-v_1\quad(x\in K).
\]
This adds one hidden layer, using the original terminal matrix and scalar,
and preserves the allowed widths and rectangular alternation.
The new terminal scalar is one, so the construction also preserves the
class without scalar gates and the class with unit-bounded scalar gates.
Consequently, positive approximation results with a constrained affine
output transfer to the terminal convention above.

\paragraph{$\cM$-weighted residual block with scalar gates} (one block).
\begin{equation}\label{app:eq:resblock}
  g_m(x)
  = x + s_m \cdot A_m \cdot \ReLU\bigl( t_m \cdot B_m x + b_m \bigr),
\end{equation}
where $A_m, B_m \in \cM$, $s_m, t_m \in \mathbb{R}$ are
\emph{scalar gates}, and $b_m \in \mathbb{R}^d$ is a bias.  When
$\cM \subseteq \mathbb{R}^{d \times k}$ with $k < d$ (e.g.,
$\cM = \V(k, d)$), the inner matrix acts as
$B_m^\tp x \in \mathbb{R}^k$ and the outer matrix is
$A_m \in \mathbb{R}^{d \times k}$, with $b_m \in \mathbb{R}^k$.

\paragraph{Full $\cM$-weighted ResNet.}
\begin{equation}\label{app:eq:resnet}
  G(x) = A(g_{\ell-1}\circ\cdots\circ g_1)(x),
\end{equation}
where $A\in\mathbb{R}^{d_2\times d}$ is an
\emph{unconstrained} output matrix.  Each block $g_m$ already
contains the identity skip connection $x$ (Eq.~\ref{app:eq:resblock}), matching
the $\mathrm{Id} + \mathcal{T}_m$ form of Lin and
Jegelka~\cite{LinJegelka2018}.  For scalar output, write $A=a^\tp$ with $a\in\mathbb R^d$.
The architecture in \S\ref{sec:defs-arch} uses $a=t e_1$, $t\in\mathbb R$.
Theorem~\ref{thm:ripr} permits any fixed nonzero $a$, and the CAFC construction
uses $a=e_1$.  For input dimension $d_1$, the augmented-width
approach outlined in \S\ref{app:state-map} would read the output from
the first $d_1$ coordinates of a forward pass at width $d=d_1+2$; it is not
proved here.

\subsection*{nanoGPT-scale model}

For the nanoGPT-scale study
(\S\ref{appsub:nanogpt-setup}), we use a
GPT-2~\cite{Radford2019GPT2,Karpathy2022NanoGPT}
architecture with $d_{\mathrm{model}} = 384$,
$n_{\mathrm{layer}} = 6$, $n_{\mathrm{head}} = 2$, and sequence length
$512$.  The data come from OpenWebText~\cite{GokaslanCohen2019OpenWebText}.

\paragraph{Q/K constraint families.}
\begin{itemize}
\item \textbf{Q/K Stiefel $QQ^\tp$ (ID: G1q).} Per head, the query and key weight
  matrices are $P_Q^j=Q_Q^j(Q_Q^j)^\tp$ and
  $P_K^j=Q_K^j(Q_K^j)^\tp$, with
  $Q_Q^j,Q_K^j\in\V(k,d)$ and $d=384$.
  Both factors are polar-projected onto $\V(k,d)$ after each AdamW step.
\item \textbf{Shared-head Q/K Stiefel projector (ID: G1qs).} We share a single $P_Q\in\Gr(k,d)$ across
  heads and split its output into $n_{\mathrm{head}}$ chunks of $d/n_{\mathrm{head}}$ using an interleaved index
  pattern (head $j$ takes positions $[j, j{+}n_{\mathrm{head}}, j{+}2n_{\mathrm{head}}, \ldots]$).
\item \textbf{Q/K free $QQ^\tp$ control (ID: G1u).} This control has the same shape as
  the Q/K Stiefel condition, without polar projection (free $Q$).  It isolates the rank-$k$
  bilinear-form effect from the Stiefel constraint.
\end{itemize}

\paragraph{MLP sublayer variants.}
\begin{itemize}
\item \textbf{Square Grassmann residual blocks (ID: G4q).}  $N$ residual
  blocks, each $y = x + s_n\,A_n\,\ReLU(t_n\,B_n x + b_n)$ with
  $A_n = Q_n^A(Q_n^A)^\tp$, $B_n = Q_n^B(Q_n^B)^\tp$.
\item \textbf{Free $UU^\tp$ residual-block control (ID: G4u).}
  This control has the same shape as the composition of square Grassmann residual blocks, with $Q_n^A, Q_n^B$ trained without polar
  projection (free $UU^\tp$).  It isolates the symmetric-projector
  effect from the Stiefel constraint.
\item \textbf{Combined Q/K + residual-block variants (IDs: G5q, G5u).}  These
  variants pair the Q/K constraint with the MLP sublayer constraint:
  G5q combines G1q with G4q, and G5u combines G1u with G4u.
\item \textbf{Block-Grassmann GELU MLP (ID: G6A).}  MLP with an outer residual connection
  $y = x + \sum_{i=0}^{3} s_i\,B_i\,\mathrm{GELU}(t_i\,P_i x + b_i)$
  with $P_i = Q_i Q_i^\tp$, $Q_i\in\V(k,d)$, $B_i$ dense.
\item \textbf{Free $UU^\tp$ block-MLP control (ID: G6Au).}
  This control has the same shape as the block-Grassmann GELU MLP, with $Q_i$ trained without polar projection.
  It isolates the symmetric-projector constraint from the rank-$k$
  bottleneck and from the residual-MLP architecture.
\item \textbf{MLP $UV^\tp$ control (ID: G6Alr).}  This control uses the same
  residual architecture as the block-Grassmann GELU MLP, but replaces each $P_i$ with an
  unconstrained low-rank factor $U_i V_i^\tp$ with rank $k$.
  It uses the same $k$ as the block-Grassmann condition and isolates the symmetric/projector
  restriction from generic rank-$k$ factorization.  The
  ``$\,^{\mathrm{lr}}$-half'' variant uses rank $k/2$ to match
  parameter count under doubled-factor counting.
\item \textbf{Q/K $UV^\tp$ control (ID: G1lr).}  Q/K
  analogue of the MLP $UV^\tp$ control: replaces each $QQ^\tp$ query/key
  weight matrix with $UV^\tp$ at the same $k$.
\end{itemize}

\paragraph{Provenance IDs.}
Result-table IDs match experiment logs and result directories.  In
particular, $B_0$ is the unconstrained dense baseline (standard GPT-2
attention and MLP, no manifold constraint, no rank bottleneck), and
$B_0^R$ is the same baseline architecture run at augmented
residual width $d = d_{\mathrm{model}} + 2$, used for the
augmented-width residual-block panel.  ID S1q denotes the synthetic
augmented-width test for the $\Gr(k,d)$ residual block (no nanoGPT runtime;
see \S\ref{appsub:s1q}).  Within the nanoGPT IDs, the suffix
\emph{q} denotes a projected Stiefel $QQ^\tp$ factor, \emph{u}
denotes the same $QQ^\tp$ factor with the Stiefel projection removed,
\emph{lr} denotes an unconstrained $UV^\tp$ low-rank control, and
\emph{s} denotes a shared-head Q/K projector.  The family numbers identify the architectures: G1 is
Q/K-only, G4 is a composition of residual blocks replacing the MLP sublayer, G5 is the joint Q/K and MLP sublayer variant,
and G6 is the block-MLP/GELU family used in the final $20{,}000$-step
panel.

\paragraph{Polar projection.}
Constrained Stiefel factors $Q$ are polar-projected back to
$\V(k,d)$ after each AdamW optimizer step:
$Q \leftarrow U V^\tp$ where $Q = U \Sigma V^\tp$ is the thin SVD.
We compute this projection in fp$32$ with TF$32$ disabled.  The
fp$32$-polar floor for the $d = 384, 386$ matrices used here
(at $k \in \{96, 128, 192\}$) keeps the Stiefel violation
$\|Q^\tp Q - I\|_\infty$ in $6$--$10\!\cdot\!10^{-5}$
during the reported nanoGPT runs (full per-row values in
Table~\ref{tab:provenance}).

\paragraph{LM head.}
The LM head reads the first $d_{\mathrm{model}}$ coordinates of the
final residual stream, after a boundary LayerNorm.  Standard nanoGPT
weight tying is used (\texttt{lm\_head.weight = tok\_emb.weight}).

\section{Proofs}\label{app:proofs}

In this appendix, we prove the main-text results. We treat the
nonexpansive obstruction, the P1--P4 construction, RIPR theorem,
approximate-RIPR corollary, single-block separation, fold-and-cut theorem
and CAFC results, and give proofs for each manifold in the order
Stiefel, Grassmann, fixed-spectrum symmetric orbits, oblique projectors,
$\SOGr(d)$, $\GrSp$, Lagrangian Grassmannian.  The Stiefel and Grassmann manifolds are presented in
full detail as representative cases; the remaining manifolds are handled
by shorter checks that use the witness table at the start of
Appendix~\ref{app:per-manifold}.  Additional notes on the activation
regime, the augmented-width sketch, constrained-$Q/K$ attention,
realization of a Grassmann residual block, and a covering-number
generalization heuristic are collected in
Appendix~\ref{app:extensions}.

\begin{figure}[p]
\centering
\begin{tikzpicture}[
  font=\footnotesize,
  box/.style={draw=black!55,rounded corners=2pt,fill=black!2,
    align=center,inner sep=5pt,text width=3.5cm},
  result/.style={box,draw=blue!55!black,fill=blue!5},
  arrow/.style={-{Stealth[length=2mm]},semithick,draw=black!65}]
\path (-2.1,0) rectangle (11.5,0);
\node[anchor=west,font=\bfseries\footnotesize] at (-2.0,1.0)
  {(a) Nonexpansive obstruction (\S~\ref{app:obstruction})};
\node[box] (lip) at (0,0)
  {Lipschitz and closure lemmas\\
   Lemmas~\ref{app:lem:relu-lip}, \ref{app:lem:compose},
   \ref{app:lem:uniform-lip}};
\node[result] (obstruction) at (4.7,0)
  {Nonexpansive obstruction\\Proposition~\ref{thm:nonexpansive}};
\node[result,text width=2.8cm] (manifolds) at (9.1,0)
  {Manifolds in the unit ball\\Corollary~\ref{cor:manifolds}};
\draw[arrow] (lip) -- (obstruction);
\draw[arrow] (obstruction) -- (manifolds);
\end{tikzpicture}

\vspace{5mm}
\begin{tikzpicture}[
  font=\footnotesize,
  box/.style={draw=black!55,rounded corners=2pt,fill=black!2,
    align=center,inner sep=5pt,text width=5.3cm},
  result/.style={box,draw=blue!55!black,fill=blue!5},
  support/.style={box,draw=teal!60!black,fill=teal!5},
  arrow/.style={-{Stealth[length=2mm]},semithick,draw=black!65}]
\path (-3.25,0) rectangle (10.35,0);
\node[anchor=west,font=\bfseries\footnotesize] at (-3.15,1.1)
  {(b) Two sufficient routes to universal approximation};
\node[box] (programs) at (0,0)
  {P1--P4 programs\\
   Definition~\ref{app:def:p1p4-program}; \S~\ref{app:ripr}\\
   P4 adds a nonnegative coordinate\\
   whose value is not needed afterward};
\node[box] (density) at (0,-1.7)
  {$L^p$-density of P1--P4 programs\\
   Theorem~\ref{app:thm:p1p4-l1-density}};
\node[result] (ripr) at (0,-3.45)
  {Exact RIPR: Theorem~\ref{thm:ripr}\\
   or approximate RIPR: Corollary~\ref{cor:approx-ripr}};
\draw[arrow] (programs) -- (density);
\draw[arrow] (density) -- (ripr);

\node[box] (foldtools) at (6.75,0)
  {CAFC folds: Definition~\ref{app:def:op-fold}\\
   Density of ReLU sums: Lemma~\ref{app:lem:dense-ridge}};
\node[box] (foldargument) at (6.75,-1.7)
  {Ideal fold-and-cut construction\\
   Appendix~\ref{app:op}};
\node[result,text width=2.65cm] (literal) at (5.05,-3.45)
  {CAFC\\Theorems~\ref{thm:op}, \ref{app:thm:op}};
\node[result,text width=2.65cm] (macro) at (8.45,-3.45)
  {Macro-CAFC\\Theorem~\ref{app:thm:macro-op}; \S~\ref{app:macro-op}\\
   $O(d^2)$ blocks per fold};
\draw[arrow] (foldtools) -- (foldargument);
\draw[arrow] (foldargument.south) -- ++(0,-0.3) -| (literal.north);
\draw[arrow] (foldargument.south) -- ++(0,-0.3) -| (macro.north);

\node[support,text width=2.5cm] (bias) at (-1.2,-5.6)
  {Negative biases\\Lemma~\ref{app:lem:bias-kill}};
\node[support,text width=5.5cm] (witnesses) at (3.55,-5.6)
  {Witnesses for each manifold\\Table~\ref{tab:witnesses}; \S~\ref{app:per-manifold}\\
   \S\S~\ref{app:stiefel}--\ref{app:lgr}};
\node[result,text width=7.3cm] (catalogue) at (3.55,-7.25)
  {$L^p(K)$ universal approximation for Table~\ref{tab:main}\\
   Theorem~\ref{thm:catalog-universal}};
\draw[arrow] (bias) -- (witnesses);
\draw[arrow] (witnesses) -- (catalogue);
\draw[arrow] (ripr.west) -- (-3.15,-3.45)
  |- (catalogue.west);
\draw[arrow] (literal.south) -- (5.05,-4.6)
  -- (10.2,-4.6) |- (catalogue.east);
\draw[arrow] (macro.east) -- (10.2,-3.45) -- (10.2,-4.6);
\end{tikzpicture}

\vspace{5mm}
\begin{tikzpicture}[
  font=\footnotesize,
  box/.style={draw=black!55,rounded corners=2pt,fill=black!2,
    align=center,inner sep=5pt,text width=3.5cm},
  result/.style={box,draw=blue!55!black,fill=blue!5,text width=6.7cm},
  arrow/.style={-{Stealth[length=2mm]},semithick,draw=black!65}]
\path (-2.1,0) rectangle (11.5,0);
\node[anchor=west,font=\bfseries\footnotesize] at (-2.0,1.8)
  {(c) Grassmann single-block restriction and residual construction};
\node[box] (grassmann) at (0,0)
  {Grassmann calculations\\Appendix~\ref{app:separation}};
\node[result] (necessary) at (7.1,0.75)
  {Single-block P3: negative-slope hinges\\require an inner gate\\
   Proposition~\ref{prop:t-necessary}};
\node[result] (gatefree) at (7.1,-0.75)
  {Fold-and-cut without an inner gate\\
   Theorem~\ref{thm:d2-gatefree}};
\draw[arrow] (grassmann.east) -- ++(0.65,0) |- (necessary.west);
\draw[arrow] (grassmann.east) -- ++(0.65,0) |- (gatefree.west);
\end{tikzpicture}

\vspace{5mm}
\begin{tikzpicture}[
  font=\footnotesize,
  box/.style={draw=black!55,rounded corners=2pt,fill=black!2,
    align=center,inner sep=5pt,text width=3.5cm},
  result/.style={box,draw=blue!55!black,fill=blue!5},
  arrow/.style={-{Stealth[length=2mm]},semithick,draw=black!65}]
\path (-2.1,0) rectangle (11.5,0);
\node[anchor=west,font=\bfseries\footnotesize] at (-2.0,1.0)
  {(d) Unit-bounded gates for the families stated in \S~\ref{sec:per-manifold}};
\node[box] (idealfolds) at (0,0)
  {Ideal CAFC or macro-CAFC fold programs};
\node[box] (subdivision) at (4.7,0)
  {Exact subdivision into blocks\\with unit-bounded gates\\Appendix~\ref{app:unit-bounded-multiplier}};
\node[result,text width=2.8cm] (error) at (9.1,0)
  {Same state map on $K$\\Same $L^p$ error};
\draw[arrow] (idealfolds) -- (subdivision);
\draw[arrow] (subdivision) -- (error);
\end{tikzpicture}
\caption{Dependencies among the approximation results; density conclusions
are for scalar targets and $1\le p<\infty$. Arrows indicate
use of a lemma or construction. The RIPR and CAFC routes rely on alternative
sufficient conditions; applying either route also requires the corresponding
witnesses for each manifold. The negative biases enter through those witnesses.
The macro-CAFC construction handles $\SOGr(d)$ and $\GrSp$.}
\label{fig:proof-dependencies}
\end{figure}
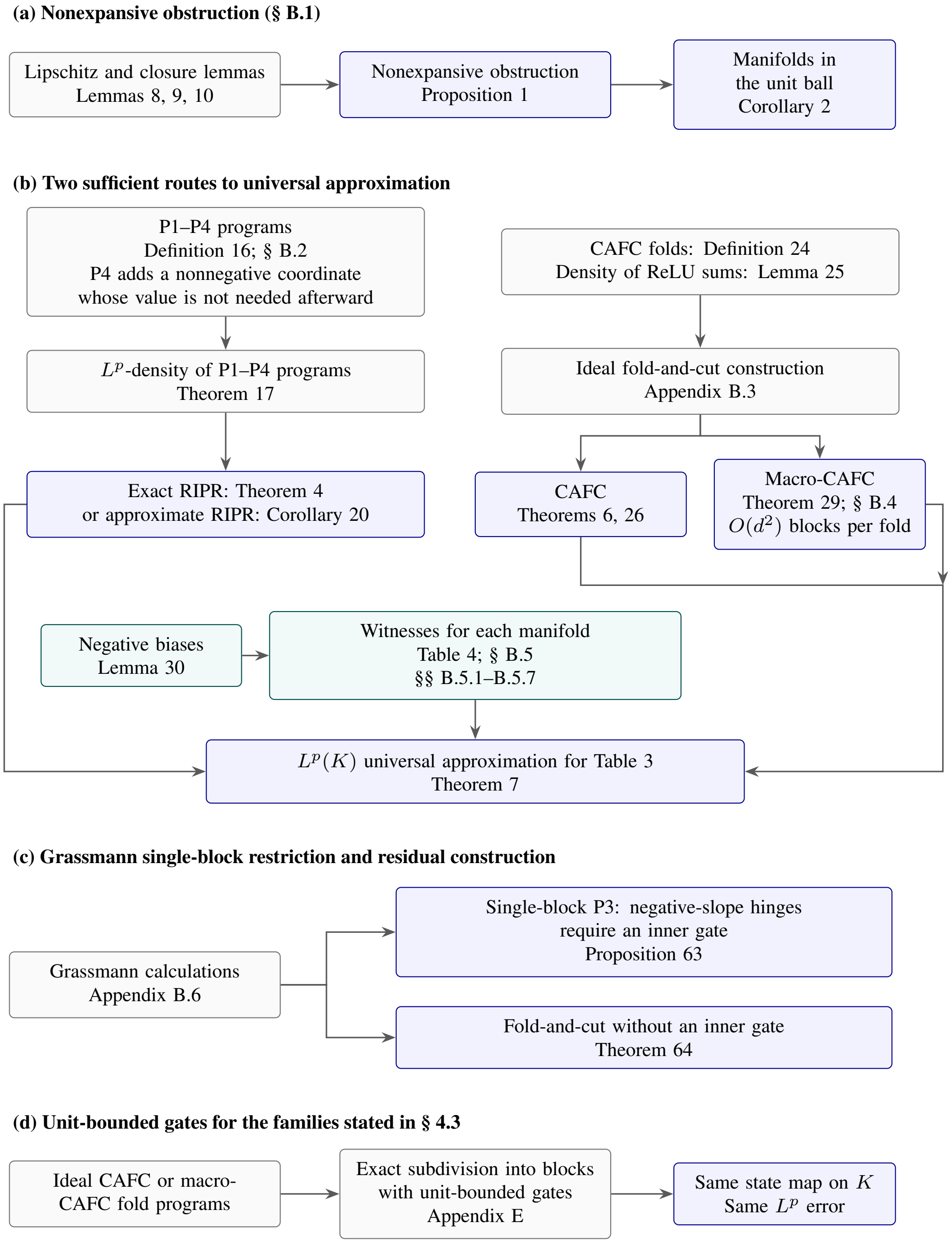

\paragraph{Proof dependencies.}
Figure~\ref{fig:proof-dependencies} summarizes the constructions used by the main-text results,
together with the verifications for each manifold.

\subsection{Nonexpansive obstruction}\label{app:obstruction}

We begin with three elementary Lipschitz lemmas.

\begin{lemma}[Coordinatewise $\sigma$ is $1$-Lipschitz]\label{app:lem:relu-lip}
If $\sigma:\mathbb{R}\to\mathbb{R}$ is $1$-Lipschitz, then
its coordinatewise extension to $\mathbb{R}^d$, also denoted $\sigma$,
is $1$-Lipschitz.
\end{lemma}

\begin{proof}
For each coordinate, $|\sigma(u_i) - \sigma(v_i)| \le |u_i - v_i|$.
Squaring and summing:
\[
  \|\sigma(u) - \sigma(v)\|^2
  = \sum_i |\sigma(u_i) - \sigma(v_i)|^2
  \le \sum_i |u_i - v_i|^2
  = \|u - v\|^2.
\]
Taking square roots gives $\|\sigma(u) - \sigma(v)\| \le \|u - v\|$.
\end{proof}

\begin{lemma}[Composition multiplies Lipschitz constants]\label{app:lem:compose}
If $\varphi$ is $L_{\varphi}$-Lipschitz and $\psi$ is $L_{\psi}$-Lipschitz, then $\psi \circ \varphi$
is $L_{\psi} L_{\varphi}$-Lipschitz.
\end{lemma}

\begin{proof}
$\|\psi(\varphi(x)) - \psi(\varphi(y))\| \le L_{\psi} \|\varphi(x) - \varphi(y)\| \le L_{\psi} L_{\varphi} \|x - y\|$.
\end{proof}

\begin{lemma}[Uniform limits preserve Lipschitz constants]\label{app:lem:uniform-lip}
Let $f_n : K \to \mathbb{R}^p$ be $1$-Lipschitz and suppose
$f_n \to f$ uniformly.  Then $f$ is $1$-Lipschitz.
\end{lemma}

\begin{proof}
Fix $x, y \in K$ and $\varepsilon > 0$.  Choose $n$ large enough that
$\|f - f_n\|_\infty < \varepsilon / 2$.  Then
\[
  \|f(x) - f(y)\|
  \le \|f(x) - f_n(x)\| + \|f_n(x) - f_n(y)\| + \|f_n(y) - f(y)\|
  \le \varepsilon + \|x - y\|.
\]
Since $\varepsilon$ was arbitrary,
$\|f(x) - f(y)\| \le \|x - y\|$.
\end{proof}

\begin{proof}[Proof of Proposition~\ref{thm:nonexpansive}]
Each hidden affine layer $x \mapsto A_i x + b_i$ is
$\|A_i\|$-Lipschitz ($\|A_i\|\le\|\cM\|\le 1$ by hypothesis), and each
coordinatewise $\sigma$ is $1$-Lipschitz by
Lemma~\ref{app:lem:relu-lip}. The same bound holds for transposed weights
since $\|A_i^\tp\|=\|A_i\|$. The terminal map $e_1^\tp x+b_{L+1}$ is
$1$-Lipschitz. By Lemma~\ref{app:lem:compose} the
scalar-output composition $H:\mathbb{R}^d\to\mathbb{R}$ is $c$-Lipschitz with
\[
  c = \prod_{i=1}^{L} \|A_i\| \le 1.
\]
\textit{Uniform closure.} If $f_n \to f$ uniformly with
$f_n\in\Lip_1(K)$, then by Lemma~\ref{app:lem:uniform-lip} $f$ is
itself $1$-Lipschitz.  If $K$ contains distinct points $x_0, y_0$,
then $f_*(x) = 2\|x - x_0\|$ is continuous on $K$ but not
$1$-Lipschitz, since $|f_*(y_0) - f_*(x_0)| = 2\|y_0 - x_0\| > \|y_0 -
x_0\|$.  Thus $\Lip_1(K)$ is a proper closed subset of $C(K)$
whenever $K$ has at least two points.

\textit{$L^p$-closure.} Let $\mu$ be Lebesgue measure restricted to $K$,
with $0<\mu(K)<\infty$. Fix $p\in[1,\infty)$ and suppose
$f_n\in\Lip_1(K)$ converge to $f$ in $L^p(K)$.  $L^p$-convergence implies
$L^p$-boundedness of $\{f_n\}$, so the means
$\bar f_n=\mu(K)^{-1}\int_K f_n\,d\mu$ are bounded by H\"older's inequality. For
any $x_0\in K$, $|f_n(x_0)-\bar f_n|\le\sup_{x\in
K}|f_n(x)-f_n(x_0)|\le\mathrm{diam}(K)$, hence $\{f_n(x_0)\}$ is
bounded; combined with $f_n\in\Lip_1(K)$ this gives a uniform bound
$\sup_n\sup_{x\in K}|f_n(x)|<\infty$.  By Arzel\`a--Ascoli the
equicontinuous, uniformly bounded family $\{f_n\}$ admits a uniformly
convergent subsequence $f_{n_k}\to\tilde f\in\Lip_1(K)$; uniform
convergence on the compact $K$ implies $L^p$-convergence, so
$f=\tilde f$ a.e., and $f\in\Lip_1(K)$.  For properness, let $S$ be the
support of Lebesgue measure restricted to $K$; since $|K|>0$, $S$
contains distinct points $x_0,y_0$.  The function $f_*(x)=2\|x-x_0\|$ lies
in $L^p(K)$.  If a $1$-Lipschitz function $\tilde f_*$ on $K$ agreed with
$f_*$ almost everywhere, then $\{x\in K:\tilde f_*(x)\ne f_*(x)\}$ would be a
relatively open subset of $K$ of measure zero, hence disjoint from $S$,
so $\tilde f_*=f_*$ at $x_0$ and $y_0$; but
$|f_*(y_0)-f_*(x_0)|=2\|y_0-x_0\|>\|y_0-x_0\|$.  Thus no representative of
$f_*$ is $1$-Lipschitz, and the inclusion is proper.

\textit{Vector output (remark).} For a vector-valued MLP,
each output coordinate is itself a scalar-output MLP,
so the same scalar $1$-Lipschitz / closure argument applies
coordinatewise.
\end{proof}

\subsubsection*{Proof of Corollary~\ref{cor:manifolds}}

The Stiefel manifold $\V(k, d)$, the Grassmann manifold $\Gr(k, d)$,
$\Fl(\Lambda, d)$ when $\max_i |\lambda_i| \le 1$, $\SOGr(d)$, and
$\LGr(2n)$ all satisfy $\|\cM\| \le 1$ (Appendix~\ref{appsub:manifolds}).
Proposition~\ref{thm:nonexpansive} therefore applies, giving
a Lipschitz constant $c\le 1$ for any MLP without scalar gates whose weight matrices
lie in any of these families and whose activation is $1$-Lipschitz.
The conclusion follows since, as shown in the proof of
Proposition~\ref{thm:nonexpansive}, $\Lip_1(K)$ is a proper closed
subset of $C(K)$ on any compact $K$ with at least two points, and of
$L^p(K)$ when $|K|>0$.

\subsubsection*{Extension of Proposition~\ref{thm:nonexpansive} to unit-bounded scalar gates}

For a layer
\[
  h_\ell(x)=s_\ell\,\sigma(t_\ell A_\ell x+b_\ell)
\]
with $s_\ell,t_\ell\in[-1,1]$, $A_\ell\in\cM$, $\|\cM\|\le1$, and
$\sigma$ $1$-Lipschitz, Lemmas~\ref{app:lem:relu-lip}--\ref{app:lem:compose}
show that $h_\ell$ is $c_\ell$-Lipschitz with
\[
  c_\ell = |s_\ell|\,|t_\ell|\,\|A_\ell\|
  \le 1.
\]
Thus every finite composition of such layers is $1$-Lipschitz on $K$.
The terminal map $t_{L+1}e_1^\tp x+b_{L+1}$ is also $1$-Lipschitz
since $t_{L+1}\in[-1,1]$. The uniform-closure and $L^p$-closure
arguments in the proof of Proposition~\ref{thm:nonexpansive} therefore
apply verbatim: the class lies in the proper closed subset
$\Lip_1(K)$ and cannot be dense in $C(K)$ when $K$ has at least two
points, nor in $L^p(K)$ when $K$ has positive Lebesgue measure.

\subsection{The RIPR framework}\label{app:ripr}

\subsubsection*{P1--P4 primitives and register isolation}

\begin{definition}[P1--P4 primitives]\label{app:def:lj-primitives}
The \emph{P1--P4 primitives} are functions on $\mathbb R^d$.
Each updates one coordinate, denoted $R$ in P1--P3, and keeps the others fixed:
\begin{itemize}\itemsep0pt
  \item \textbf{(P1) Nonnegative shift:} $R \mapsto R + c$ for
    $c \ge 0$ (special case of P3 with $\gamma=1$, $a=0$, $\beta=c$).
  \item \textbf{(P2) Max with constant:}
    $R \mapsto \max\{R, c\} = R + \ReLU(c - R)$ (special case of
    P3 with $\gamma=1$, $a=-1$, $\beta=c$).
  \item \textbf{(P3) Hinge:}
    $R \mapsto R + \gamma\,\ReLU(a R + \beta)$ for any
    $\gamma, a, \beta \in \mathbb{R}$.  For example,
    $\min\{R,c\} = R - \ReLU(R-c)$ corresponds to
    $\gamma=-1, a=1, \beta=-c$.
  \item \textbf{(P4) Addition from another coordinate:} for $i \ne j$,
    the coupling $\mathrm{P4}(i\!\leftarrow\!j)$ is
    $x\mapsto x+\ReLU(x_j)e_i$. Its realization in
    Definition~\ref{def:ripr}(b) is required to agree only when $x_j\ge0$
    and only in coordinates other than the source $j$; the realization
    may change $x_j$.
\end{itemize}
In the P3 realizations for each manifold,
if the surviving ReLU term is multiplied by $Ae_j=\mu e_i$ with
$\mu\ne0$, the outer scalar gate $s=\gamma/\mu$ gives amplitude $\gamma$,
so both signs of $\gamma$ are
available through the sign of $s$.
\end{definition}

\begin{remark}[Both signs of $\gamma$]
\label{app:rem:alpha-lt-1}
The construction in the proof of Theorem~\ref{app:thm:p1p4-l1-density} uses both signs.  An
update $R\leftarrow\max\{R,\alpha R+\beta\}$ is P3 with
$\gamma=1$, and an update $R\leftarrow\min\{R,\alpha R+\beta\}$ is P3 with $\gamma=-1$.
The one-dimensional codes assign levels to grid intervals away from their boundaries and use both forms.
Every step of the final value-adjustment pass has $\gamma_m<-1$.
\end{remark}

\begin{remark}[Why P4 is needed for $d>1$]\label{app:rem:p4-needed}
Each of P1--P3 changes one register as a function of
that register alone.  A program built from P1--P3 therefore keeps
register~$q$ a function of $x_q$, and the construction needs a
cross-register primitive to combine the coordinate codes.  The program
of Theorem~\ref{app:thm:p1p4-l1-density} builds the $d$ one-dimensional
codes independently, one per register, with levels whose sums distinguish the grid cells.
It adds them into register~$1$ by
the $d-1$ couplings $\mathrm{P4}(1\!\leftarrow\!q)$, $q=2,\ldots,d$,
and then applies a single threshold and subtraction step.  Lin and
Jegelka~\cite[arXiv version, App.~C]{LinJegelka2018} reach dimension
$d$ by induction on the dimension instead, adding a one-dimensional
indicator to a nonnegative $(d-1)$-dimensional indicator and applying
a threshold and subtraction step at each of the $d-1$ steps.
\end{remark}

\begin{definition}[Register isolation]\label{app:def:register}
An $\cM$-weighted block
$g(x) = x + s \cdot A \cdot \ReLU(t \cdot B x + b)$
($A, B \in \cM$, $s, t \in \mathbb{R}$, $b \in \mathbb{R}^d$)
\emph{isolates register coordinate $i$} on a compact
$K \subseteq \mathbb{R}^d$ if there exists $c_i : K \to \mathbb{R}$
with $g(x) = x + c_i(x) \, e_i$ for all $x \in K$ (equivalently,
$g(x)_j = x_j$ for all $j \ne i$).
\end{definition}

\begin{remark}[The case $k<d$]\label{app:rem:rect-ripr}
When $\cM \subseteq \mathbb{R}^{d \times k}$ with $k < d$ (e.g.,
$\cM = \V(k, d)$), the $\cM$-weighted block reads
$g(x) = x + s \cdot A \cdot \ReLU(t \cdot B^\tp x + b)$ with
$A, B \in \cM$, $b \in \mathbb{R}^k$ (Eq.~\ref{app:eq:resblock}).
The conditions in Definition~\ref{def:ripr} apply with
$B x$ replaced by $B^\tp x$.
\end{remark}

\subsubsection*{Direct $L^p$ density of P1--P4 programs}\label{app:lp-density}

\begin{definition}[P1--P4 programs]\label{app:def:p1p4-program}
Fix an input dimension $d_1$.  For $d\ge d_1$, write
$\iota_d(x)=(x_1,\ldots,x_{d_1},0,\ldots,0)\in\mathbb{R}^d$.
A \emph{P1--P4 program} of width $d$ is a finite composition
$P=P_N\circ\cdots\circ P_1$ of register primitives, each
acting on the current state $z\in\mathbb{R}^d$, drawn from
P1--P4 of Definition~\ref{app:def:lj-primitives}.
A scalar-output P1--P4 program is a pair $(P,a^\tp)$
with $a\in\mathbb{R}^d$ and realizes the scalar function
$x\mapsto a^\tp P(\iota_d(x))$.
In a program, a coupling
$\mathrm{P4}(i\!\leftarrow\!j)$ denotes the map
$z\mapsto z+\ReLU(z_j)\,e_i$ on all of $\mathbb{R}^d$; at states with $z_j\ge0$
it replaces $z_i$ by $z_i+z_j$, and it leaves every other
coordinate, including $z_j$, unchanged.  Definition~\ref{def:ripr}(b)
asks a composition of $\cM$-weighted residual blocks to reproduce this map only at states with
$z_j\ge0$ and imposes no condition on its coordinate $j$; this suffices
because the programs of Theorem~\ref{app:thm:p1p4-l1-density} read only
nonnegative sources and never read a source again.
\end{definition}

\begin{theorem}[P1--P4 programs are $L^p(\mathbb{R}^d)$-dense]
\label{app:thm:p1p4-l1-density}
Let $1\le p<\infty$.  For every $f\in L^p(\mathbb{R}^d)$ and every
$\varepsilon>0$, there is a finite P1--P4 program $P$ of width $d$ ($d_1=d$, so
$\iota_d$ is the identity) such that the readout
$e_1^\tp$ satisfies
\[
  \bigl\|f-e_1^\tp P\bigr\|_{L^p(\mathbb{R}^d)}
  <\varepsilon .
\]
The program can be chosen so that, for every coupling
$\mathrm{P4}(i\!\leftarrow\!j)$ in it, the source register $j$ is
nonnegative at every input $x\in\mathbb{R}^d$ when it is read, and
register $j$ is read neither by a later primitive nor by
$e_1^\tp$.
\end{theorem}

\begin{proof}
The final value adjustment follows Lin and
Jegelka~\cite[\S3, Eq.~(2)]{LinJegelka2018}; the one-dimensional codes
and the $d$-dimensional assembly differ from their construction
(Remark~\ref{app:rem:p4-needed}).  Every update below is a primitive
of Definition~\ref{app:def:lj-primitives}.  By the identities
\[
  \max\{R,\alpha R+\beta\}=R+\ReLU((\alpha-1)R+\beta),
  \qquad
  \min\{R,\alpha R+\beta\}=R-\ReLU((1-\alpha)R-\beta),
\]
these two forms are P3 with parameters $(1,\alpha-1,\beta)$
and $(-1,1-\alpha,-\beta)$, respectively, and a shift
$R\leftarrow R+c$ is P3 with parameters $(c,0,1)$.

\emph{Step 1: reduction to a step function.}
Continuous functions with compact support are dense in
$L^p(\mathbb{R}^d)$~\cite[Proposition~7.9]{Folland1999}.  A function
$\varphi\in C_c(\mathbb{R}^d)$ supported in a box $\mathcal Q_\varphi$ is
uniformly continuous, so for every $\alpha>0$ there is a rectangular
grid on $\mathcal Q_\varphi$ on each of whose cells $\varphi$ varies by
less than $\alpha$; choosing one value of $\varphi$ in each cell gives
a rectangular step function $u$ with
$\|\varphi-u\|_{L^p}\le\alpha|\mathcal Q_\varphi|^{1/p}$.  Choosing first
$\varphi$ with $\|f-\varphi\|_{L^p}<\varepsilon/4$ and then $\alpha$ with
$\alpha|\mathcal Q_\varphi|^{1/p}<\varepsilon/4$, we obtain
\[
  u=\sum_{\nu\in\mathcal I}u_\nu\mathbf 1_{Q_\nu},
  \qquad
  Q_\nu=\prod_{q=1}^d[a_{q,\nu_q-1},a_{q,\nu_q}),
  \qquad
  \mathcal I=\prod_{q=1}^d\{1,\ldots,M_q\},
\]
with $a_{q,0}<a_{q,1}<\cdots<a_{q,M_q}$ and
$\|f-u\|_{L^p(\mathbb{R}^d)}<\varepsilon/2$.  Put
$M_u\coloneqq \max\{1,\max_\nu|u_\nu|\}$, let
$\mathcal Q\coloneqq \prod_q[a_{q,0},a_{q,M_q}]$ be the support box, and put
$\delta_0\coloneqq \tfrac12\min_{q,k}(a_{q,k}-a_{q,k-1})$.  It remains to
approximate $u$ to accuracy $\varepsilon/2$.

\emph{Step 2: one-dimensional codes.}
Let $a_0<a_1<\cdots<a_M$, let $\ell_1,\ldots,\ell_M\ge0$ with
$\bar\ell\coloneqq \max_k\ell_k>0$, put $D_k\coloneqq a_k-a_{k-1}$, let
$0<\delta<\tfrac12\min_kD_k$, and write
$\pi(x)\coloneqq \min\{\max\{x,a_0\},a_M\}$.  Starting from the register value
$R=x$, apply the following updates.
\begin{enumerate}[(A)]
\item $R\leftarrow\min\{R,a_M\}$, $R\leftarrow\max\{R,a_0\}$,
  $R\leftarrow R-a_0$, $R\leftarrow\min\{R,-R\}$.
\item For $k=1,\ldots,M$: $R\leftarrow\max\{R,-R\}$,
  $R\leftarrow\min\{R,D_k-R\}$, $R\leftarrow\min\{R,\delta\}$, and, if
  $k<M$, $R\leftarrow\min\{R,\tfrac{k+1}{k+2}R\}$.
\item $R\leftarrow\sigma R$ with $\sigma\coloneqq \bar\ell(M+1)/\delta$, written
  as $\max\{R,\sigma R\}$ if $\sigma\ge1$ and as $\min\{R,\sigma R\}$ if
  $\sigma<1$; both equal $\sigma R$ when $R\ge0$.
\item For $k=M,M-1,\ldots,1$:
  $R\leftarrow\min\{R,(1+\gamma_k)R-\gamma_kk\bar\ell\}$, where
  $\gamma_k\coloneqq (\ell_k-(k+1)\bar\ell)/\bar\ell\le-k$.
\end{enumerate}
These are $4+(4M-1)+1+M=5M+4$ P3 updates of one register.  We
claim that the resulting continuous piecewise-affine function
$\chi_\delta$ satisfies
\begin{align*}
  \chi_\delta&=\ell_k\ \text{on}\ [a_{k-1}+\delta,a_k-\delta]
  \ (1\le k\le M),\\
  \chi_\delta&=0\ \text{on}\ (-\infty,a_0]\cup[a_M,\infty),\\
  0\le\chi_\delta&\le\bar\ell\ \text{on}\ \mathbb{R}.
\end{align*}

After (A), $R=a_0-\pi(x)$: it vanishes for $x\le a_0$, equals $a_0-x$
on $[a_0,a_M]$, and equals $a_0-a_M$ for $x\ge a_M$.  On
$[a_{j-1},a_j]$ write $\phi_j(x)\coloneqq \min\{x-a_{j-1},a_j-x,\delta\}$.  We
show by induction on $m=0,\ldots,M-1$ that after the updates of (B)
with indices $k\le m$,
\[
  R=\tfrac{j+1}{m+2}\,\phi_j\ \text{on}\ [a_{j-1},a_j]\ (j\le m),
  \qquad
  R=a_m-\pi(x)\ \text{for}\ x\ge a_m,
  \qquad
  R=0\ \text{for}\ x\le a_0;
\]
for $m=0$ this is the state after (A).  Apply the first three updates
with index $k=m+1$.  For $x\ge a_m$ put $t\coloneqq \pi(x)-a_m\ge0$, so that
$R=-t$; the updates produce $t$, then $\min\{t,D_{m+1}-t\}$, then
$\min\{t,D_{m+1}-t,\delta\}$, which equals $\phi_{m+1}$ on
$[a_m,a_{m+1}]$ and $a_{m+1}-\pi(x)\le0$ for $x\ge a_{m+1}$.  On a
completed cell ($j\le m$), $0\le R<\delta$, hence $2R<2\delta<D_{m+1}$, so the
three updates leave $R$ unchanged there, as they do where $R=0$.  The last update with index $k=m+1$ multiplies nonnegative values by $\tfrac{m+2}{m+3}$ and
fixes nonpositive values; since
$\tfrac{j+1}{m+2}\cdot\tfrac{m+2}{m+3}=\tfrac{j+1}{m+3}$, the statement
holds for $m+1$.  The three updates with index $k=M$, applied to the
state for $m=M-1$, give $\tfrac{j+1}{M+1}\phi_j$ on $[a_{j-1},a_j]$ for
every $j\le M$ and $0$ for $x\le a_0$; for $x\ge a_M$ the register
before these updates equals $a_{M-1}-a_M=-D_M$, and the updates give
$\min\{D_M,0,\delta\}=0$.  Thus after (B) the register lies in
$[0,\delta]$, equals $\tfrac{k+1}{M+1}\delta$ on
$[a_{k-1}+\delta,a_k-\delta]$, and vanishes on both closed exterior
rays.  After (C) it lies in $[0,(M+1)\bar\ell]$, equals
$(k+1)\bar\ell$ on $[a_{k-1}+\delta,a_k-\delta]$, and still vanishes on
the exterior rays.

The $k$-th update of (D) fixes every value $y\le k\bar\ell$, because
$(1+\gamma_k)y-\gamma_kk\bar\ell-y=\gamma_k(y-k\bar\ell)\ge0$ there,
and it is affine on $[k\bar\ell,\infty)$, mapping $k\bar\ell$ to itself
and $(k+1)\bar\ell$ to $\ell_k$.  Suppose that before this update the
register lies in $[0,(k+1)\bar\ell]$, equals $(j+1)\bar\ell$ on the
$j$-th plateau for $j\le k$ and $\ell_j$ for $j>k$, and vanishes on the
exterior rays; this holds for $k=M$.  The update maps
$[k\bar\ell,(k+1)\bar\ell]$ into the interval between $\ell_k$ and
$k\bar\ell$, which lies in $[0,k\bar\ell]$ because
$\ell_k\le\bar\ell\le k\bar\ell$, and it fixes $0$, the values
$\ell_j\le k\bar\ell$ for $j>k$, and the values
$(j+1)\bar\ell\le k\bar\ell$ for $j<k$.  Hence the supposition holds
with $k-1$ in place of $k$, and after the update with $k=1$ the three
properties of the claim follow.  The bound
$0\le\chi_\delta\le\bar\ell$ holds on the transition intervals as well
as on the plateaus, and it does not depend on $\delta$.

\emph{Step 3: the $d$-dimensional code.}
Put $B_1\coloneqq 1$, $B_q\coloneqq \prod_{s<q}M_s$, $W\coloneqq \prod_qM_q-1$, and
$\omega(\nu)\coloneqq \sum_q(\nu_q-1)B_q$; by mixed-radix expansion, $\omega$
is a bijection from $\mathcal I$ onto $\{0,\ldots,W\}$.  Set
$M_0\coloneqq 4M_u+1$, $L\coloneqq (d-1)W+M_0+1$ and $T\coloneqq dL-M_0$, and fix
$0<\delta<\delta_0$.  In each register $q$ apply Step~2 with the
partition $(a_{q,k})_k$, the levels $\ell_{q,k}\coloneqq L+(k-1)B_q$ and the
transition width $\delta$, and call the result $\chi_q(x_q)$.  By
Step~2, $\chi_q(x_q)=\ell_{q,\nu_q}$ for
$x_q\in[a_{q,\nu_q-1}+\delta,a_{q,\nu_q}-\delta]$,
$\chi_q(x_q)=0$ for $x_q\notin(a_{q,0},a_{q,M_q})$, and
$0\le\chi_q\le L+(M_q-1)B_q\le L+W$ on $\mathbb{R}$.  Next apply
$\mathrm{P4}(1\!\leftarrow\!2),\ldots,\mathrm{P4}(1\!\leftarrow\!d)$.
Each source register holds $\chi_q(x_q)\ge0$ at every input and is not
read afterwards, so register $1$ becomes
$S(x)\coloneqq \sum_q\chi_q(x_q)\in[0,d(L+W)]$.  The threshold and subtraction step
$R\leftarrow\max\{R,T\}-T$ (P2 with $c=T$, followed by the shift by
$-T$) then gives values in $[0,M_0+dW]$.  If
$x_q\in[a_{q,\nu_q-1}+\delta,a_{q,\nu_q}-\delta]$ for every $q$, then
$S(x)=dL+\omega(\nu)$, and after the cut register $1$ equals
$\lambda_{\omega(\nu)}$, where $\lambda_j\coloneqq M_0+j$.  If
$x\notin\mathcal Q$, some code vanishes and
$S(x)\le(d-1)(L+W)=T-1$, so after the cut register $1$ equals $0$.

For $j=0,\ldots,W$ let $\nu^{(j)}\coloneqq \omega^{-1}(j)$ and
$\tau_j\coloneqq \lambda_j-\tfrac12$; then $\tau_0>M_u$, and
$\lambda_{j-1}<\tau_j<\lambda_j$ for $1\le j\le W$.  For
$j=W,W-1,\ldots,0$ apply
\begin{equation}\label{app:eq:p1p4-value-adjust}
  A_j(y)\coloneqq y+\gamma_j\ReLU(y-\tau_j),
  \qquad
  \gamma_j\coloneqq \frac{u_{\nu^{(j)}}-\lambda_j}{\lambda_j-\tau_j}
  =2\bigl(u_{\nu^{(j)}}-\lambda_j\bigr),
\end{equation}
which is P3 with parameters $(\gamma_j,1,-\tau_j)$ and
$\gamma_j<-1$.  The map $A_j$ sends $\lambda_j$ to $u_{\nu^{(j)}}$ and
fixes every value at most $\tau_j$; these include $0$, the unadjusted
levels $\lambda_{j'}$ with $j'<j$, and the adjusted values, which lie
in $[-M_u,M_u]$.  Let $u_\delta$ denote the final value of register $1$.
Then $u_\delta(x)=u_\nu$ whenever
$x_q\in[a_{q,\nu_q-1}+\delta,a_{q,\nu_q}-\delta]$ for every $q$, and
$u_\delta(x)=0$ for $x\notin\mathcal Q$.  The thresholds and gains depend
only on $u$ and the grid, not on $\delta$.  Since
$\Phi\coloneqq A_0\circ\cdots\circ A_W$ is continuous,
$C_u\coloneqq \max_{y\in[0,M_0+dW]}|\Phi(y)|$ is finite, and
$|u_\delta(x)|\le C_u$ for every $x\in\mathbb{R}^d$ and every
$\delta\in(0,\delta_0)$.  The only couplings are
$\mathrm{P4}(1\!\leftarrow\!q)$, and their sources have the property
stated in the theorem.

\emph{Step 4: the $L^p$ estimate.}
Let $B_\delta$ be the set of points $x\in\mathcal Q$ with
$|x_q-a_{q,k}|<\delta$ for some $q$ and $k$.  Every point of
$\mathcal Q\setminus B_\delta$ satisfies
$x_q\in[a_{q,\nu_q-1}+\delta,a_{q,\nu_q}-\delta]$ for every $q$ and some
$\nu$; hence $u_\delta=u$ on $\mathbb{R}^d\setminus B_\delta$.  Moreover
$|B_\delta|\le C_{\mathrm{grid}}\delta$ with
$C_{\mathrm{grid}}\coloneqq 2\sum_q(M_q+1)\prod_{s\ne q}(a_{s,M_s}-a_{s,0})$.
Since $|u|\le M_u$ and $|u_\delta|\le C_u$,
\[
  \|u-u_\delta\|_{L^p(\mathbb{R}^d)}^p
  \le(M_u+C_u)^p\,|B_\delta|
  \le(M_u+C_u)^p\,C_{\mathrm{grid}}\,\delta .
\]
The constants $C_u$ and $C_{\mathrm{grid}}$ are fixed before $\delta$,
so we may choose $\delta\in(0,\delta_0)$ with
$(M_u+C_u)^pC_{\mathrm{grid}}\,\delta<(\varepsilon/2)^p$.  Then
$\|f-u_\delta\|_{L^p(\mathbb{R}^d)}<\varepsilon$, and $u_\delta$ is the
output of the program above with readout $e_1^\tp$.  The
program has at most $\prod_qM_q+5\sum_qM_q+5d+1$ primitives, a number
determined by the grid alone.
\end{proof}

\subsubsection*{Proof of Theorem~\ref{thm:ripr}}

\begin{proof}
Fix $1\le p<\infty$, a compact $K\subseteq \mathbb{R}^d$, a target
$f\in L^p(K)$, $\varepsilon>0$, and a nonzero $a\in\mathbb R^d$.

\emph{Step 1: ideal program and live coordinates.}
Choose $i_*$ with $a_{i_*}\ne0$. In the proof of Theorem~\ref{app:thm:p1p4-l1-density},
choose the grid for the zero extension of $f$ and tolerance $\varepsilon$ with a box containing $K$.
For $f/a_{i_*}$ and tolerance $\varepsilon/|a_{i_*}|$, divide the cell values by $a_{i_*}$
on the same grid and choose the transition width for those values. Add the other registers
to register $i_*$ in Step~3 of that construction. This gives a program
$P=P_N\circ\cdots\circ P_1$ of width $d$ with the same source property relative to $e_{i_*}^\tp$ and
$\|f-a_{i_*}e_{i_*}^\tp P\|_{L^p(K)}<\varepsilon$.
Its primitive count $N=N(\varepsilon)$ depends only on the grid.  Let $\mathrm{Read}(P_r)=\{i\}$ if $P_r$
is a same-coordinate primitive on register $i$, and
$\mathrm{Read}(P_r)=\{i,j\}$ if $P_r=\mathrm{P4}(i\!\leftarrow\!j)$.
Write $\pi_\Lambda$ for projection onto the coordinates in $\Lambda$. Define the \emph{live-coordinate sets} backward by
\[
  \Lambda_N\coloneqq \{i_*\},
  \qquad
  \Lambda_{r-1}\coloneqq \Lambda_r\cup\mathrm{Read}(P_r).
\]
Then (L1) $\Lambda_r\subseteq\Lambda_{r-1}$; (L2)
$\mathrm{Read}(P_r)\subseteq\Lambda_{r-1}$; and (L3) if
$P_r=\mathrm{P4}(i\!\leftarrow\!j)$, then $j\notin\Lambda_r$, because
$\Lambda_r=\Lambda_N\cup\bigcup_{r'>r}\mathrm{Read}(P_{r'})$ and
register $j$ differs from $i_*$ and is never read by a later primitive.  Let $z_0(x)=x$ and $z_r(x)=P_r(z_{r-1}(x))$.  By
Theorem~\ref{app:thm:p1p4-l1-density}, $z_{r-1}(x)_j\ge0$ for every
$x$ whenever $P_r=\mathrm{P4}(i\!\leftarrow\!j)$.

\emph{Step 2: $\cM$-weighted replacement on the reachable sets.}
Set $T_0\coloneqq K$.  Suppose that $\Gamma_1,\ldots,\Gamma_{r-1}$ have been chosen,
each a composition of at most $\cprim$ $\cM$-weighted blocks.  These maps
are continuous, so $T_{r-1}\coloneqq (\Gamma_{r-1}\circ\cdots\circ \Gamma_1)(K)$ is
compact.  Apply Definition~\ref{def:ripr} on $T_{r-1}$.
For a same-coordinate primitive $P_r$ it yields $\Gamma_r$ with
$\Gamma_r(u)=P_r(u)$ for every $u\in T_{r-1}$.  For
$P_r=\mathrm{P4}(i\!\leftarrow\!j)$ it yields $\Gamma_r$ with
$\Gamma_r(u)_i=u_i+u_j$ and $\Gamma_r(u)_m=u_m$ for $m\notin\{i,j\}$ at every
$u\in T_{r-1}$ with $u_j\ge0$; the construction of $\Gamma_r$ requires no
sign condition on $T_{r-1}$.  The first two updates in part~(A) of each
one-dimensional code clamp its input coordinate to the grid interval. On $K$ this
coordinate already lies in that interval, and the preceding codes leave it unchanged.
Take $\Gamma_r$ to be the identity for these $2d$ updates.
Number the blocks in the replacements consecutively as $g_1,\ldots,g_{L_N}$.  If the realization of step $r$ uses $n_r\le\cprim$
blocks, put $L_0=0$ and $L_r=\sum_{q=1}^r n_q$, so that
\[
  \Gamma_r=g_{L_r}\circ\cdots\circ g_{L_{r-1}+1},
  \qquad
  L_N\le (N-2d)\cprim.
\]
The $2d$ identity replacements are empty compositions and use no blocks.

\emph{Step 3: agreement on live coordinates.}
Write $x_0(x)=x$ and $x_m(x)=g_m(x_{m-1}(x))$ for the
states after individual blocks.  At the end of program step $r$, put
$y_r(x)=x_{L_r}(x)=\Gamma_r(y_{r-1}(x))$, with $y_0(x)=x$, so that
$y_r(x)\in T_r$.  We show that
$\pi_{\Lambda_r}y_r(x)=\pi_{\Lambda_r}z_r(x)$ for every $x\in K$ and
$r=0,\ldots,N$.  The case $r=0$ is immediate.  Assume the claim for
$r-1$, fix $x\in K$, and put $u\coloneqq y_{r-1}(x)$ and $v\coloneqq z_{r-1}(x)$.
Since $\Lambda_{r-1}=\Lambda_r\cup\mathrm{Read}(P_r)$, the induction
hypothesis gives $u_q=v_q$ for every $q\in\Lambda_r\cup\mathrm{Read}(P_r)$.
\begin{itemize}
\item If $P_r$ acts on register $i$ alone, then $\Gamma_r(u)=P_r(u)$.  For
  $q\in\Lambda_r\setminus\{i\}$, $\Gamma_r(u)_q=u_q=v_q=z_r(x)_q$.  If
  $i\in\Lambda_r$, then $P_r(u)_i$ depends only on $u_i=v_i$, so
  $\Gamma_r(u)_i=z_r(x)_i$.
\item If $P_r=\mathrm{P4}(i\!\leftarrow\!j)$, then
  $j\in\mathrm{Read}(P_r)$ gives $u_j=v_j\ge0$, so the coupling
  identities hold at $u$.  Hence $\Gamma_r(u)_i=u_i+u_j=v_i+v_j=z_r(x)_i$,
  and every $q\in\Lambda_r\setminus\{i\}$ satisfies $q\ne j$ by (L3),
  so $\Gamma_r(u)_q=u_q=v_q=z_r(x)_q$.
\end{itemize}

\emph{Step 4: readout and error.}
The induction gives $(y_N(x))_{i_*}=(z_N(x))_{i_*}$ on $K$.
For each $q\ne i_*$ with $a_q\ne0$, apply $z\mapsto z-\ReLU(z)$ followed by
$z\mapsto z+\ReLU(-z)$ in coordinate $q$. Their composition sets that coordinate
to zero. By Definition~\ref{def:ripr}(a), each update uses at most $\cprim$ blocks
on its compact reachable set and leaves every other coordinate unchanged.
The resulting network satisfies
\[
 G(x)=a^\tp(g_{\ell-1}\circ\cdots\circ g_1)(x)
     =a_{i_*}(z_N(x))_{i_*}\qquad(x\in K).
\]
Thus $\|f-G\|_{L^p(K)}<\varepsilon$. At most $d-1$ coordinates require the two
final updates, so $\ell-1\le (N-2d)\cprim+2(d-1)\cprim\le N\cprim$.  The statement is restricted to the
compact domain: outside the compact sets $T_{r-1}$ the negative
biases inside the block compositions need not keep the inactive preactivations
negative, so the network is not controlled outside $K$.
\end{proof}

\begin{remark}[Scalar gates at a fixed target and tolerance]\label{app:rem:multiplier-bound}
Fix $\cM$, $1\le p<\infty$, a compact $K$, a target $f\in L^p(K)$ and
$\varepsilon>0$.  The program of Theorem~\ref{app:thm:p1p4-l1-density}
is finite, and each of its primitives $(\gamma_r,a_r,\beta_r)$ is replaced
by at most $\cprim$ blocks whose scalar gates are computed from
$(\gamma_r,a_r,\beta_r)$ and fixed witness constants (for example
$s=\gamma/\lambda$ and $t=a/\lambda$ for the fixed-spectrum orbit).
The networks of Theorem~\ref{thm:ripr} and
Corollary~\ref{cor:approx-ripr} therefore have finitely many scalar
gates, so $\max_\ell\{|s_\ell|,|t_\ell|\}<\infty$; this is the
sense of bounded scalar gates in \S\ref{sec:defs-arch}.
The bound depends on $f$, $\varepsilon$ and the chosen readout, and in general grows as
$\varepsilon$ decreases: update (C) in the proof of
Theorem~\ref{app:thm:p1p4-l1-density} multiplies the register by
$\sigma=\bar\ell(M+1)/\delta$, which grows as the transition width
$\delta$ shrinks, and $\delta$ is chosen after the tolerance.  No bound independent of the tolerance and
no bound uniform over a class of targets is claimed for the RIPR
constructions.  Biases and readout coefficients are not scalar
gates and are not bounded.  The tolerance-independent bound
$s_\ell,t_\ell\in[-1,1]$ is proved separately, for the families covered
by the CAFC routes, in Appendix~\ref{app:unit-bounded-multiplier}.
\end{remark}

\subsubsection*{Approximate RIPR corollary}

\begin{definition}[Approximate RIPR on a fixed P1--P4 composition]\label{def:approx-ripr}
Fix a finite P1--P4 program $P_1,\ldots,P_N$ with readout
$e_1^\tp$ supplied by Theorem~\ref{app:thm:p1p4-l1-density},
a compact input set $K_0$, the live-coordinate sets
$\Lambda_r\subseteq\{1,\ldots,d\}$ defined backward from $\Lambda_N=\{1\}$
as in Step~1 of the proof of Theorem~\ref{thm:ripr}, and tolerances $\eta_1,\ldots,\eta_N>0$.  The family $\mathcal{B}_{\cM}$
satisfies \emph{approximate RIPR on this composition with at most $\cprim$
residual blocks per primitive} if, with $T_0=K_0$, the following recursive replacement
is possible.  After $\Gamma_1,\ldots,\Gamma_{r-1}$ have been chosen and
$T_{r-1}=(\Gamma_{r-1}\circ\cdots\circ \Gamma_1)(K_0)$ has been formed, there is
a composition $\Gamma_r$ of at most $\cprim$ $\cM$-weighted blocks, grouped
as in Step~2 of the proof of Theorem~\ref{thm:ripr}, such that
\[
  \sup_{u\in T_{r-1}}
  \bigl\|
    \pi_{\Lambda_r}\bigl(\Gamma_r(u)-\widehat P_r(u)\bigr)
  \bigr\|_\infty
  \le \eta_r.
\]
Here $\widehat P_r\coloneqq P_r$ is the map of
Definition~\ref{app:def:p1p4-program}; for a coupling primitive
$i\leftarrow j$,
\[
  \widehat P_r(u)_i=u_i+\ReLU(u_j),
  \qquad
  \widehat P_r(u)_m=u_m\quad(m\ne i),
\]
which is defined without a sign condition on $u_j$, so the comparison
above can be required at every $u\in T_{r-1}$.
\end{definition}

\begin{corollary}[Approximate RIPR $\Rightarrow$ $L^p(K)$-universality]\label{cor:approx-ripr}
Suppose $\mathcal{B}_{\cM}$ satisfies
Definition~\ref{def:approx-ripr} with at most $\cprim$ residual blocks per primitive for every
finite P1--P4 composition, compact input set, live-coordinate family, and
positive tolerance vector described there.  Then the $\cM$-weighted
ResNet class (Eq.~\ref{app:eq:resnet}) with unconstrained linear
readout is dense in $L^p(K)$ for every $p\in[1,\infty)$ and every
compact $K\subseteq \mathbb{R}^d$ (cf.\ Theorem~\ref{thm:ripr}).
\end{corollary}

\begin{proof}[Proof of Corollary~\ref{cor:approx-ripr}]
Fix $1\le p<\infty$, a compact $K_0\subseteq \mathbb{R}^d$, a target
$f\in L^p(K_0)$, and $\varepsilon>0$.  Applying
Theorem~\ref{app:thm:p1p4-l1-density} to the extension of $f$ by zero
gives a program $P_1,\ldots,P_N$ with readout $e_1^\tp$ such
that
$\|f-e_1^\tp(P_N\circ\cdots\circ P_1)\|_{L^p(K_0)}
<\varepsilon/2$.
For any chosen replacements, number their actual blocks consecutively as
$g_1,\ldots,g_{L_N}$, where $L_0=0$, $L_r=\sum_{q=1}^r n_q$, and
$n_r\le\cprim$ is the number of blocks used for step $r$.  Thus
$\Gamma_r=g_{L_r}\circ\cdots\circ g_{L_{r-1}+1}$, and the implemented
network is $G(x)=e_1^\tp(g_{\ell-1}\circ\cdots\circ g_1)(x)$ with $\ell-1=L_N$.
Write $x_0(x)=x$, $x_m(x)=g_m(x_{m-1}(x))$, and
$y_r(x)=x_{L_r}(x)$ for the endpoints of these groups.  The ideal
trajectory $z_r$ and these endpoints satisfy
\[
  z_0(x)=y_0(x)=x,\qquad
  z_r(x)=P_r(z_{r-1}(x)),\qquad
  y_r(x)=\Gamma_r(y_{r-1}(x)).
\]
For a coordinate set $\Lambda$, write
$\|v\|_{\Lambda}\coloneqq \|\pi_{\Lambda}v\|_\infty$, and define the live
error
\[
  e_r\coloneqq \sup_{x\in K_0}\|y_r(x)-z_r(x)\|_{\Lambda_r}.
\]
Then $e_0=0$.

For each $r$, the primitive $\widehat P_r$ satisfies
\[
  \|\widehat P_r(u)-\widehat P_r(v)\|_{\Lambda_r}
  \le
  \ell_r\,\|u-v\|_{\Lambda_{r-1}}
  \qquad\text{for every } u,v\in\mathbb{R}^d.
\]
One may take $\ell_r=1+|\gamma_r||a_r|$ for a same-coordinate P3 primitive with parameters $(\gamma_r,a_r,\beta_r)$, and $\ell_r=2$ for
a coupling primitive.  These bounds use only coordinates in
$\Lambda_{r-1}$: a coordinate $q\in\Lambda_r$ that $\widehat P_r$ does
not write is copied and lies in $\Lambda_{r-1}$ by (L1), and the written
coordinate depends only on $\mathrm{Read}(P_r)\subseteq\Lambda_{r-1}$ by
(L2).

Since $y_{r-1}(x)\in T_{r-1}$, the approximate RIPR property gives
\[
  \|\Gamma_r(y_{r-1}(x))-\widehat P_r(y_{r-1}(x))\|_{\Lambda_r}
  \le \eta_r.
\]
Since $\widehat P_r=P_r$, we have $\widehat P_r(z_{r-1}(x))=z_r(x)$.
Therefore
\begin{align*}
  \|y_r(x)-z_r(x)\|_{\Lambda_r}
  &=
  \|\Gamma_r(y_{r-1}(x))-P_r(z_{r-1}(x))\|_{\Lambda_r} \\
  &\le
  \|\Gamma_r(y_{r-1}(x))-\widehat P_r(y_{r-1}(x))\|_{\Lambda_r} \\
  &\quad+
  \|\widehat P_r(y_{r-1}(x))-\widehat P_r(z_{r-1}(x))\|_{\Lambda_r} \\
  &\le
  \eta_r+\ell_r\,\|y_{r-1}(x)-z_{r-1}(x)\|_{\Lambda_{r-1}}.
\end{align*}
Taking the supremum over $x\in K_0$ gives the recurrence
\[
  e_r\le \eta_r+\ell_r e_{r-1}.
\]
Hence
\[
  e_N
  \le
  \sum_{r=1}^N
    \eta_r\prod_{q=r+1}^N \ell_q.
\]

Let $B_{\mathrm{out}}
\coloneqq \max\{1,\|e_1^\tp\|_{\ell^\infty(\Lambda_N)\to\mathbb{R}}\}$.
If $|K_0|=0$, every $L^p(K_0)$ error vanishes.  Otherwise choose the
tolerances so that
\[
  \sum_{r=1}^N
    \eta_r\prod_{q=r+1}^N \ell_q
  \le
  \frac{\varepsilon}{2B_{\mathrm{out}}|K_0|^{1/p}},
\]
for instance
$\eta_r\coloneqq \varepsilon\big/\bigl(2NB_{\mathrm{out}}|K_0|^{1/p}
\prod_{q=r+1}^N\ell_q\bigr)$.  These tolerances depend only on the
ideal program, so they are fixed before the block compositions $\Gamma_r$ are chosen.
Since $|e_1^\tp y_N(x)-e_1^\tp z_N(x)|\le
B_{\mathrm{out}}e_N$ for every $x\in K_0$,
\[
  \bigl\|e_1^\tp y_N-e_1^\tp z_N
  \bigr\|_{L^p(K_0)}
  \le
  B_{\mathrm{out}}|K_0|^{1/p}e_N
  \le \varepsilon/2 .
\]
Adding the ideal program's $L^p(K_0)$ error, which is less than
$\varepsilon/2$, gives $\|f-G\|_{L^p(K_0)}<\varepsilon$.
\end{proof}

\begin{remark}[P4 sources and state growth]\label{rem:contamination}
Definition~\ref{def:ripr}(b) imposes no condition on the source
coordinate after a coupling.  The Grassmann realization of
Lemma~\ref{app:lem:coupling} changes it:
$g(x)_j=x_j+\ReLU(x_j)$, which equals $2x_j$ when $x_j\ge0$.  Since the
source is not read again in the ideal program, no live coordinate is affected.  The change
does affect the reachable sets, from which later negative biases
are chosen.  Independently of the source, the target of a coupling
receives $x_i+x_j$, so a coupling can enlarge the state even when the
source is unchanged.  For the P4 realizations of $\V(k,d)$,
$\Gr(k,d)$ and $\SOGr(d)$, each coupling at most doubles $\|x\|_\infty$,
so the $d-1$ couplings of Theorem~\ref{app:thm:p1p4-l1-density} enlarge
it by at most a factor $2^{d-1}$.  For the fixed-spectrum realization of
Proposition~\ref{prop:fixed-spec-port}, the source is multiplied on
$\{x_j\ge0\}$ by the witness-dependent constant
$2\lambda_1/(\lambda_1-\lambda_2)$.  These bounds affect only the size
of the biases; no density argument depends on them.
\end{remark}

\subsection{Cross-axis fold-and-cut (CAFC) framework}\label{app:op}

The single-block P3 realization on Grassmann manifolds needs both scalar
gates $s$ and~$t$ (\S\ref{app:separation}).  The CAFC route avoids the inner gate $t$ by using folds that read one
rotated coordinate and update a perpendicular coordinate.  The construction moves the strips of the input along
$w_d$ into disjoint transverse regions by folds and approximates the
target there by ridge sums.

\begin{definition}[Fold]\label{app:def:fold}
A \emph{fold} with write direction $w\in\mathbb{R}^d$, read direction
$v\in\mathbb{R}^d$, amplitude $c\in\mathbb{R}$, and threshold
$\beta\in\mathbb{R}$ is the map
\[
  \mathcal F(x) = x + c\cdot w\cdot \ReLU(v^\tp x + \beta).
\]
\end{definition}

\begin{figure}[!htb]
\centering
\begin{tikzpicture}[>={Stealth[length=2mm]},font=\scriptsize,scale=0.9]
\draw[->,thick] (0,0)--(2.4,0) node[anchor=west] {$w_j$};
\draw[->,thick] (0,0)--(0,1.8) node[anchor=south] {$w_i$};
\coordinate (xx) at (1.0, 0.4);
\coordinate (xfoot) at (0, 0.4);
\coordinate (Fxx) at (1.0, 1.9);
\draw[gray!55!black,thin,dotted] (xx) -- (xfoot);
\node[gray!50!black,anchor=south,font=\scriptsize] at (0.5, 0.4) {$r$};
\fill[black] (xx) circle (1.2pt) node[anchor=north west,font=\scriptsize] {$x$};
\draw[->,blue!75!black,very thick] (xx) -- (Fxx);
\fill[blue!75!black] (Fxx) circle (1.2pt) node[anchor=west,font=\scriptsize] {$\mathcal F(x)$};
\end{tikzpicture}
\caption{\textbf{A single CAFC fold:} $\mathcal F(x)=x+c\,w_i\,\ReLU(w_j^\tp x+\beta)$
with $w_i\perp w_j$ in a totally-nonzero orthonormal basis. The read coordinate
$r \coloneqq  w_j^\tp x + \beta$ is the signed distance from $x$ to the hinge
line $\{r=0\}$ along $w_j$. The displacement $\mathcal F(x)-x$ is along $w_i$
with magnitude $c\cdot r$ on the active side ($r>0$).}
\label{fig:cafc-atom}
\end{figure}
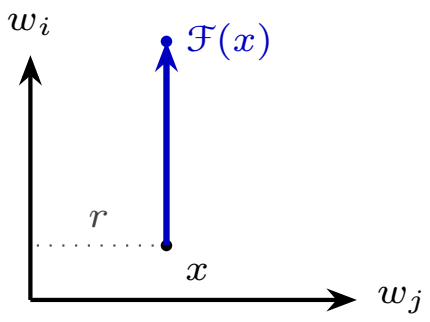

\begin{lemma}[Block reduction]\label{app:lem:block-reduction}
Let $\cM\subseteq\mathbb{R}^{d\times d}$ and consider a block
$g(x)=x+s\cdot A\cdot \ReLU(Bx+b)$ with $A,B\in\cM$.  Suppose there
exists an index $j\in\{1,\dots,d\}$ such that:
\begin{enumerate}[\upshape(i)]
  \item\label{app:it:write} $Ae_j = \alpha_A\,w_i + z$ with
    $\alpha_A\ne 0$ and $z\in w_i^\perp$;
  \item\label{app:it:read} $\mathrm{row}_j(B) = \nu\cdot v^\tp$ for
    some nonzero scalar $\nu\in\mathbb{R}$ and nonzero
    $v\in w_i^\perp$ (not necessarily unit);
  \item\label{app:it:kill} for every $m\ne j$, the bias $b_m$ can be
    chosen so that $\ReLU((Bx+b)_m)=0$ for all $x\in K$.
\end{enumerate}
Then on $K$, setting $\eta=\operatorname{sgn}(\nu)$:
\[
  g(x) = x + c\cdot w_i\cdot \ReLU(\eta(v^\tp x + \beta))
       + s\cdot z\cdot |\nu|\,\ReLU(\eta(v^\tp x + \beta)),
\]
where $c=s\cdot\alpha_A\cdot|\nu|$ and $\beta=b_j/\nu$.  If
additionally $z=0$ (i.e., $Ae_j\propto w_i$), the block realizes an
exact fold (Definition~\ref{app:def:fold}) with write direction $w_i$
and read direction $\eta v$, and the map $(s,b_j)\mapsto(c,\beta)$
is a bijection $\mathbb{R}^2\to\mathbb{R}^2$.
\end{lemma}

\begin{proof}
Choose sufficiently negative biases (\ref{app:it:kill}): for $m\ne j$, set
$b_m<-(\|B\|\sup_K\|x\|+1)$ to ensure $(Bx+b)_m<0$ on
$K$, hence $\ReLU((Bx+b)_m)=0$.  Only $\ReLU((Bx+b)_j)$ survives.  By
\ref{app:it:read}, $(Bx+b)_j=\nu(v^\tp x)+b_j$.  Then
$A\cdot\ReLU(Bx+b)=Ae_j\cdot\ReLU(\nu\,v^\tp x+b_j)$.  Factoring gives
$\ReLU(\nu\,v^\tp x+b_j)
   =|\nu|\,\ReLU(\eta(v^\tp x+b_j/\nu))$
since $\ReLU(\alpha t)=|\alpha|\,\ReLU(\operatorname{sgn}(\alpha)\,t)$
for $\alpha\ne 0$.  Substituting~\ref{app:it:write} then gives
$g(x)-x=s(\alpha_A w_i+z)\,|\nu|\,\ReLU(\eta(v^\tp x+\beta))$.
When $z=0$, the second term vanishes.
\end{proof}

\begin{definition}[CAFC-fold condition (square and rectangular cases)]\label{app:def:op-fold}
For $\cM\subseteq\mathbb{R}^{d\times d}$, this is
Definition~\ref{def:op-fold}.  For
$\cM\subseteq\mathbb{R}^{d\times k}$ with $k<d$, impose the same
condition after replacing $Bx$ by $B^\tp x$ and $b\in\mathbb{R}^d$ by $b\in\mathbb{R}^k$ in the two fold-realization clauses.
\end{definition}

Lemma~\ref{app:lem:block-reduction} gives the verification template for
both square and rectangular cases: it suffices to find an index $j$
with $Ae_j\propto w$ (write column proportional to the write
direction), the surviving read row of the linear part proportional to
$v^\tp$ with positive coefficient $\nu>0$, and sufficiently negative biases
forcing $\ReLU(\cdot)$ to vanish on the non-surviving rows for all
$x\in K$.

\begin{lemma}[Dense-direction ridge density]\label{app:lem:dense-ridge}
Let $m\ge1$, let $\Omega\subseteq \mathbb{R}^{m}$ be compact, and let
$\mathcal D\subseteq S^{m-1}$ be a dense subset of the unit sphere.
Finite sums of the form
$\psi(z)=\sum_{r=1}^{N_\psi} c_r\ReLU(a_r^\tp z+\zeta_r)$ with
$a_r\ne0$, $a_r/\|a_r\|\in\mathcal D$, $\zeta_r\in\mathbb{R}$ and
$c_r\in\mathbb{R}$ are dense in $C(\Omega)$ with respect to the
supremum norm.
\end{lemma}

\begin{proof}
Fix $f\in C(\Omega)$ and $\varepsilon>0$.  By Theorem~1 of Leshno et
al.~\cite{Leshno1993}, there is a finite sum
$\tilde\psi(z)=\sum_{r=1}^{\tilde N}\tilde c_r
\ReLU(\tilde a_r^\tp z+\tilde\zeta_r)$ with $\tilde a_r\in\mathbb{R}^m$
and $\tilde\zeta_r,\tilde c_r\in\mathbb{R}$ such that
$\|\tilde\psi-f\|_{\infty,\Omega}\le\varepsilon/2$.  A term with
$\tilde a_r=0$ is constant on $\Omega$; for $v\in\mathcal D$ and
$\beta>\sup_{z\in\Omega}|v^\tp z|+1$, the constant $1$ equals
$\ReLU(v^\tp z+\beta)-\ReLU(v^\tp z+\beta-1)$ on $\Omega$, so we may
assume $\tilde a_r\ne0$ for every $r$.  By positive homogeneity of
$\ReLU$, with $\hat a_r\coloneqq \tilde a_r/\|\tilde a_r\|$,
\[
  \tilde c_r\ReLU(\tilde a_r^\tp z+\tilde\zeta_r)
  =\tilde c_r\|\tilde a_r\|\ReLU\bigl(\hat a_r^\tp z
  +\tilde\zeta_r/\|\tilde a_r\|\bigr).
\]
Since $\ReLU$ is $1$-Lipschitz, replacing $\hat a_r$ by $a_r$ changes
the $r$-th term by at most
$|\tilde c_r|\|\tilde a_r\|\,\|a_r-\hat a_r\|\sup_{z\in\Omega}\|z\|$
on $\Omega$.  By density of $\mathcal D$, choose $a_r\in\mathcal D$ so
close to $\hat a_r$ that the sum of these changes is at most
$\varepsilon/2$.  With $c_r\coloneqq \tilde c_r\|\tilde a_r\|$ and
$\zeta_r\coloneqq \tilde\zeta_r/\|\tilde a_r\|$, the sum
$\psi=\sum_rc_r\ReLU(a_r^\tp z+\zeta_r)$ satisfies
$\|\psi-f\|_{\infty,\Omega}\le\varepsilon$.
\end{proof}

\begin{theorem}[CAFC $\Rightarrow$ $L^p(K)$-universality]\label{app:thm:op}
Let $d\ge 2$.  If $\mathcal{B}'_{\cM}$ satisfies the CAFC-fold condition
(Definition~\ref{app:def:op-fold}), each $\cM$-weighted block has the
outer scalar gate $s\in\mathbb{R}$ available (so arbitrary
nonzero fold amplitudes are realizable), and the ResNet has the
fixed terminal readout $x\mapsto e_1^\tp x$, then the $\cM$-weighted ResNet class is
dense in $L^p(K)$ for every $p\in[1,\infty)$ and every compact
$K\subseteq \mathbb{R}^d$.
\end{theorem}

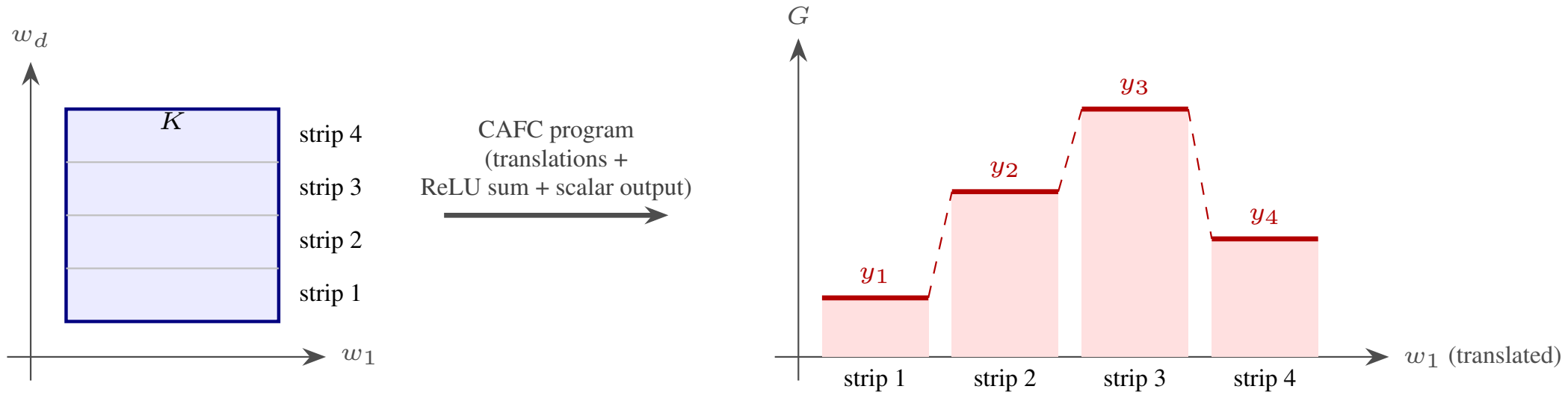
\begin{figure}[!htb]
\centering
\resizebox{\linewidth}{!}{%
\begin{tikzpicture}[>={Stealth[length=2mm]},font=\scriptsize]
\begin{scope}
  \draw[gray!60!black,thin,->] (-0.2,0)--(2.5,0) node[right,font=\tiny] {$w_1$};
  \draw[gray!60!black,thin,->] (0,-0.2)--(0,2.5) node[above,font=\tiny] {$w_d$};
  \fill[blue!8] (0.3,0.3) rectangle (2.1,2.1);
  \draw[blue!50!black,thick] (0.3,0.3) rectangle (2.1,2.1);
  \draw[gray!50] (0.3,0.75) -- (2.1,0.75);
  \draw[gray!50] (0.3,1.20) -- (2.1,1.20);
  \draw[gray!50] (0.3,1.65) -- (2.1,1.65);
  \node[font=\tiny] at (1.2,2.0) {$K$};
  \node[font=\tiny,anchor=west] at (2.15,0.52) {strip 1};
  \node[font=\tiny,anchor=west] at (2.15,0.97) {strip 2};
  \node[font=\tiny,anchor=west] at (2.15,1.42) {strip 3};
  \node[font=\tiny,anchor=west] at (2.15,1.87) {strip 4};
  \node[anchor=north,align=center] at (1.2,-0.6) {\textbf{(a) input:} $K$ partitioned\\into $w_d$-strips of width $\Delta$};
\end{scope}
\draw[->,very thick,gray!60!black] (3.5,1.2) -- (5.4,1.2);
\node[anchor=south,font=\tiny,align=center,gray!50!black] at (4.45,1.2)
  {CAFC program\\(translations +\\ ReLU sum + scalar output)};
\begin{scope}[xshift=6.5cm]
  \draw[gray!60!black,thin,->] (-0.2,0)--(5.0,0) node[right,font=\tiny] {$w_1$ (translated)};
  \draw[gray!60!black,thin,->] (0,-0.2)--(0,2.7) node[above,font=\tiny] {$G$};
  \fill[red!12] (0.2,0)   rectangle (1.1,0.5);
  \fill[red!12] (1.3,0)   rectangle (2.2,1.4);
  \fill[red!12] (2.4,0)   rectangle (3.3,2.1);
  \fill[red!12] (3.5,0)   rectangle (4.4,1.0);
  \draw[red!70!black,very thick] (0.2,0.5)--(1.1,0.5);
  \draw[red!70!black,very thick] (1.3,1.4)--(2.2,1.4);
  \draw[red!70!black,very thick] (2.4,2.1)--(3.3,2.1);
  \draw[red!70!black,very thick] (3.5,1.0)--(4.4,1.0);
  \draw[red!70!black,thin,dashed] (1.1,0.5)--(1.3,1.4);
  \draw[red!70!black,thin,dashed] (2.2,1.4)--(2.4,2.1);
  \draw[red!70!black,thin,dashed] (3.3,2.1)--(3.5,1.0);
  \node[font=\tiny] at (0.65,-0.2) {strip 1};
  \node[font=\tiny] at (1.75,-0.2) {strip 2};
  \node[font=\tiny] at (2.85,-0.2) {strip 3};
  \node[font=\tiny] at (3.95,-0.2) {strip 4};
  \node[font=\tiny,red!70!black,anchor=south] at (0.65,0.5) {$y_1$};
  \node[font=\tiny,red!70!black,anchor=south] at (1.75,1.4) {$y_2$};
  \node[font=\tiny,red!70!black,anchor=south] at (2.85,2.1) {$y_3$};
  \node[font=\tiny,red!70!black,anchor=south] at (3.95,1.0) {$y_4$};
  \node[anchor=north,align=center] at (2.4,-0.6) {\textbf{(b) output:} scalar approximant\\$G \approx y_k$ on strip $k$, in its own $w_1$-interval};
\end{scope}
\end{tikzpicture}}
\caption{\textbf{CAFC program}, schematic two-dimensional illustration for
a target that is constant on each input strip; the displayed output
levels are approximate.  Here $\xi_d$ is the original $w_d$-coordinate,
$z_\tau(x)$ is the transverse state after the translations, and the translations have transition
intervals of width $2\tau$ in $\xi_d$. In general the output is
$\sum_{i<d}\alpha_i(z_\tau(x))_i+\alpha_d[\xi_d+\psi(z_\tau(x))]$,
where $\alpha_i=e_1^\tp w_i$, and the ridge sum $\psi$ varies within each
transverse region.
\textbf{(a) Input:} compact $K$ partitioned into $w_d$-strips of width
$\Delta$. \textbf{(b) Output:} the scalar approximant $G$ realized
by the $\cM$-weighted ResNet, plotted against the translated $w_1$
coordinate. The proof realizes three internal stages: translations
(folds with read $w_d$, write $w_i$, $i<d$), ridge approximation
(along $\mathcal{D}\subseteq w_d^\perp$), and the scalar output
(folds with write $w_d$); the
arrow summarizes them.}
\label{fig:cafc-program}
\end{figure}

\begin{proof}[Outline of proof]
Given a target $f \in L^p(K)$, the CAFC construction approximates
$f$ by a continuous function $u$ and then proceeds in three steps
(Theorem~\ref{app:thm:op}; Figure~\ref{fig:cafc-program}).
(i) \emph{Translations.} Using folds with read direction $w_d$ and write
directions $w_i$, $i<d$, we add a staircase function of
$\xi_d=w_d^\tp x$ to every transverse coordinate. For $n$ strips and a fixed
translation spacing $S$, the staircase function equals $jS$ in the
$j$-th $w_d$-strip away from the transition intervals. Across these
intervals, each of width $2\tau$, it rises without overshoot; for every $\tau$, its
values lie in $[0,(n-1)S]$. This moves the strip cores to
pairwise disjoint transverse boxes while every transverse state lies in
one compact box $\Omega_n$ that does not depend on $\tau$.
(ii) \emph{Transverse ridge approximation.} On $\Omega_n$, a bounded
continuous function defined from $u$ on each translated core is approximated uniformly by a finite ridge sum
$\sum_m c_m\,\mathrm{ReLU}(a_m^\tp z + \zeta_m)$ whose normalized
directions lie in the dense set $\mathcal D \subseteq w_d^\perp$
(Lemma~\ref{app:lem:dense-ridge}, based on Leshno et
al.~\cite[Theorem~1]{Leshno1993}).
(iii) \emph{Scalar output.}  Folds with write direction $w_d$ add
the ridge sum to $\xi_d$.  The function approximated in (ii) accounts for the transverse
coordinates so that the fixed terminal readout $x\mapsto e_1^\tp x$
approximates $u$.
The error is small on the strip cores and bounded on the transition
intervals by a constant fixed before $\tau$. Hence choosing $\tau$ last
makes the $L^p(K)$ error as small as required.
\end{proof}

\begin{proof}
Fix $1\le p<\infty$, a compact $K\subseteq \mathbb{R}^d$, a target
$f\in L^p(K)$, and $\varepsilon>0$.  If $|K|=0$ there is nothing to
prove, so assume $|K|>0$.  Let $\{w_1,\dots,w_d\}$ and $\mathcal D$ be
the basis and the direction set of Definition~\ref{app:def:op-fold};
they are fixed before $K$.  Write $\xi_i\coloneqq w_i^\tp x$; the map
$x\mapsto\xi$ is orthogonal and preserves Lebesgue measure.
Put $\alpha_i\coloneqq e_1^\tp w_i$.  Since $w_d$ is a unit vector with
all-positive coordinates, $0<\alpha_d\le1$.

\emph{Continuous target.}
Since $C(K)$ is dense in $L^p(K)$, choose $u_0\in C(K)$ with
$\|f-u_0\|_{L^p(K)}<\varepsilon/3$.  Let
$K_\xi\coloneqq \{(w_1^\tp x,\dots,w_d^\tp x):x\in K\}$,
$a_i\coloneqq \min_{K_\xi}\xi_i$, $b_i\coloneqq \max_{K_\xi}\xi_i$, and
$Q\coloneqq \prod_{i=1}^d[a_i,b_i]$; since $|K|>0$, $b_d>a_d$.  Extend
$\xi\mapsto u_0(\sum_i\xi_iw_i)$ from $K_\xi$ to a continuous function
on $Q$ by Tietze's theorem and clip it to
$[-\|u_0\|_{\infty,K},\|u_0\|_{\infty,K}]$; the result $u\in C(Q)$ is
still an extension.  Put $M\coloneqq \|u\|_{\infty,Q}$ and
$R_d\coloneqq \max\{|a_d|,|b_d|\}$, and let $\omega_u$ be the modulus of
continuity of $u$ on $Q$.

\emph{Strips and staircase.}
Fix an integer $n\ge1$, put $\Delta\coloneqq (b_d-a_d)/n$, and let
$I_j\coloneqq [a_d+j\Delta,a_d+(j+1)\Delta]$ with midpoint
$m_j\coloneqq a_d+(j+\tfrac12)\Delta$, $j=0,\ldots,n-1$.  Fix
$S>\max_{i<d}(b_i-a_i)$ and $0<\tau<\Delta/2$, and let
\[
  \phi_\tau(t)\coloneqq \frac{S}{2\tau}\sum_{j=1}^{n-1}
  \bigl[\ReLU(t-a_d-j\Delta+\tau)-\ReLU(t-a_d-j\Delta-\tau)\bigr].
\]
The $j$-th bracket rises from $0$ to $2\tau$ across
$[a_d+j\Delta-\tau,a_d+j\Delta+\tau]$ and is constant on each side of this interval.  Hence
$0\le\phi_\tau\le(n-1)S$ on $\mathbb{R}$, and $\phi_\tau=jS$ on the
core $I_j^\tau\coloneqq \{t\in I_j:|t-a_d-j'\Delta|\ge\tau$ for
$j'=1,\ldots,n-1\}$.  For each $i<d$, the $2(n-1)$ folds
$x\mapsto x\pm\frac{S}{2\tau}\,w_i\ReLU(w_d^\tp x+\beta)$ with the
corresponding thresholds $\beta$ add $\phi_\tau(\xi_d)$ to $\xi_i$;
since $w_i\perp w_d$, none of them changes $\xi_d$, so their
contributions add exactly.  After these folds for all $i<d$, the
transverse coordinates are
$z_\tau(x)\coloneqq (\xi_1+\phi_\tau(\xi_d),\ldots,\xi_{d-1}+\phi_\tau(\xi_d))$,
and $\xi_d$ is unchanged.

\emph{A transverse box and target fixed before $\tau$.}
The rectangles $R_j\coloneqq \prod_{i<d}[a_i+jS,b_i+jS]$, $j=0,\ldots,n-1$,
are pairwise disjoint because $S>b_i-a_i$, and the box
$\Omega_n\coloneqq \prod_{i<d}[a_i,b_i+(n-1)S]$ contains every $R_j$ and every
$z_\tau(x)$ with $x\in K$ and $0<\tau<\Delta/2$.  If
$\xi_d(x)\in I_j^\tau$, then $z_\tau(x)\in R_j$.  On $\bigcup_jR_j$
define
\[
  \varphi(z)\coloneqq \frac{u(z_1-jS,\ldots,z_{d-1}-jS,m_j)
                 -\sum_{i<d}\alpha_i z_i}{\alpha_d}-m_j
  \qquad(z\in R_j);
\]
the argument of $u$ lies in $Q$, and $\varphi$ is continuous because the $R_j$
are disjoint and compact.  Put
$Z_n\coloneqq \max_{z\in\Omega_n}|\sum_{i<d}\alpha_i z_i|$ and
$M_n\coloneqq (M+Z_n)/\alpha_d+R_d$, so $|\varphi|\le M_n$.
Extend $\varphi$ to $\Omega_n$ by Tietze's theorem and clip the extension to
$[-M_n,M_n]$; call the result $\tilde \varphi$.

\emph{Ridge approximation and output identity.}
Identify $w_d^\perp$ with $\mathbb{R}^{d-1}$ through the coordinates
$(\xi_1,\ldots,\xi_{d-1})$; then $\mathcal D$ becomes a dense subset of
$S^{d-2}$.  Let $0<\eta\le1$.  By Lemma~\ref{app:lem:dense-ridge} there
is $\psi(z)=\sum_{r=1}^{N_\psi}c_r\ReLU(a_r^\tp z+\zeta_r)$ with
$a_r\ne0$ and $a_r/\|a_r\|\in\mathcal D$ such that
$\|\psi-\tilde \varphi\|_{\infty,\Omega_n}\le\eta$; hence
$|\psi|\le M_n+1$ on $\Omega_n$.  Let
$v_r\coloneqq \sum_{i<d}(a_r)_iw_i/\|a_r\|\in\mathcal D$.  For a state $y$
whose transverse coordinates are $z$, positive homogeneity gives
$c_r\ReLU(a_r^\tp z+\zeta_r)
=c_r\|a_r\|\ReLU(v_r^\tp y+\zeta_r/\|a_r\|)$, so the folds
$y\mapsto y+c_r\|a_r\|\,w_d\ReLU(v_r^\tp y+\zeta_r/\|a_r\|)$, omitted
when $c_r=0$, add $\psi(z)$ to $\xi_d$; since $v_r\perp w_d$, none of
them changes $z$.  Let $\mathcal F_\tau$ be the composition of all staircase
folds followed by all ridge folds. Then
\[
  e_1^\tp\mathcal F_\tau(x)
  =\sum_{i<d}\alpha_i(z_\tau(x))_i
    +\alpha_d[\xi_d+\psi(z_\tau(x))]
  \qquad(x\in K).
\]

\emph{Error.}
Let $T_\tau\coloneqq \{x\in K:|\xi_d-a_d-j\Delta|<\tau$ for some
$j=1,\ldots,n-1\}$.  If $x\in K\setminus T_\tau$, then
$\xi_d\in I_j^\tau$ for some $j$ and $z_\tau(x)\in R_j$; since
$u(\xi)=u_0(x)$,
\begin{align*}
  |e_1^\tp\mathcal F_\tau(x)-u_0(x)|
  &\le\alpha_d|\psi(z_\tau(x))-\varphi(z_\tau(x))|
       +\alpha_d|\xi_d-m_j|\\
  &\qquad+|u(\xi_1,\ldots,\xi_{d-1},m_j)-u(\xi)|\\
  &\le E\coloneqq \eta+\tfrac{\Delta}{2}+\omega_u(\tfrac{\Delta}{2}).
\end{align*}
For every $x\in K$, the inclusion $z_\tau(x)\in\Omega_n$ gives
$|e_1^\tp\mathcal F_\tau(x)-u_0(x)|
\le Z_n+\alpha_d(R_d+M_n+1)+M=:A_n$, a
constant that, for fixed $n$, does not depend on $\eta$, $\psi$ or $\tau$.  Since
$|T_\tau|\le2(n-1)\tau\prod_{i<d}(b_i-a_i)$,
\[
  \|e_1^\tp\mathcal F_\tau-u_0\|_{L^p(K)}
  \le E\,|K|^{1/p}
  +A_n\Bigl(2(n-1)\tau\prod_{i<d}(b_i-a_i)\Bigr)^{1/p}.
\]
Choose $n$ with
$\bigl(\tfrac{\Delta}{2}+\omega_u(\tfrac{\Delta}{2})\bigr)|K|^{1/p}
<\varepsilon/6$ and then $\eta\le1$ with
$\eta|K|^{1/p}<\varepsilon/6$; this fixes $\Omega_n$, $\tilde \varphi$ and
$\psi$.  Only then choose $\tau\in(0,\Delta/2)$ so small that the last
term is less than $\varepsilon/3$.  Then
$\|f-e_1^\tp\mathcal F_\tau\|_{L^p(K)}<\varepsilon$.

\emph{$\cM$-weighted realization.}
List the folds of $\mathcal F_\tau$ in the order applied as
$\mathcal F_0,\ldots,\mathcal F_{N-1}$; each has the form
$x\mapsto x+c\,w\ReLU(v^\tp x+\beta)$ with $c\ne0$, and either
$(w,v)=(w_i,w_d)$ with $i<d$, or $w=w_d$ and $v\in\mathcal D$.  Set
$K_0\coloneqq K$ and $K_{m+1}\coloneqq K_m\cup\mathcal F_m(K_m)$; these sets are
compact, and $K_*\coloneqq K_N$ contains every state reached on inputs in $K$.
By Definition~\ref{app:def:op-fold} applied on $K_*$, each
$\mathcal F_m$ coincides on $K_*$ with one $\cM$-weighted block $g_{m+1}$.
With $\ell-1=N$, the $\cM$-weighted network
\[
  G_\tau(x)=e_1^\tp(g_{\ell-1}\circ\cdots\circ g_1)(x)
\]
equals $e_1^\tp\mathcal F_\tau$ on $K$ and has the same error.  The set $K_*$ depends on $\tau$, because the first fold of a
staircase pair has amplitude $S/(2\tau)$, but it is compact once $\tau$
is fixed.  The realizing parameters supplied by
Definition~\ref{app:def:op-fold} may depend on $K_*$; the completed
fold composition $\mathcal F_\tau$ and the bound $A_n$ do not.
\end{proof}

\begin{remark}[Depth of the two constructions]\label{app:rem:depth-comparison}
\emph{RIPR route.}  Let $Q\subseteq \mathbb{R}^d$ be a box, let
$f\in\BV(Q)$ be bounded, and let $u_N$ be the step function
that, on each cell of the uniform grid of $Q$ with $N$ cells per
coordinate, equals the average of $f$ over that cell.  Then
\[
  \|f-u_N\|_{L^1(Q)}\le C(Q,d)\,N^{-1}\,|Df|(Q),
  \qquad
  \|u_N\|_\infty\le\|f\|_\infty .
\]
For smooth $f$ this follows on each cell by averaging successively in
the coordinate directions: each one-coordinate average is an $L^1$
contraction, and replacing $f$ by its average in the $i$-th coordinate
changes it in $L^1$ of the cell by at most the side length of the cell
in that direction times the $L^1$ norm of $\partial_if$ on the cell.
For $f\in\BV(Q)$ it follows by approximating $f$ in $L^1(Q)$ by
smooth functions whose total variations on $Q$ converge to $|Df|(Q)$.
Choosing $N=O(\varepsilon^{-1})$ makes this error at most
$\varepsilon/2$.  The program of Theorem~\ref{app:thm:p1p4-l1-density}
for $u_N$ uses at most $5dN+4d$ updates for the one-dimensional codes, $d-1$
couplings, two primitives for the threshold and subtraction step and $N^d$ value
adjustments, hence at most $N^d+5dN+5d+1$ primitives, and its
transition width can be chosen to make the remaining $L^1(Q)$ error at
most $\varepsilon/2$ without changing this count.  Under exact
RIPR, Theorem~\ref{thm:ripr} multiplies the count by $\cprim$, so
$\ell(\varepsilon)=O(\cprim\varepsilon^{-d})$ for the $L^1(Q)$
error, with a constant depending on $Q$, $d$, $f$ and $\cM$.  The bound
concerns depth only; the scalar gates may grow as
$\varepsilon\to0$ (Remark~\ref{app:rem:multiplier-bound}).  For $p>1$
the grid estimate controls the $L^p$ error only through the $L^1$ error
and the uniform bound, and no rate with exponent $d$ is claimed.

\emph{Compact domains.} Let $K\subseteq Q$ be compact and let $f\in L^\infty(K)$.
For each dyadic $N$, partition $Q$ into $N^d$ cells. On a cell $C$, let
$c_C$ be the average of $f$ over $K\cap C$, or zero if $|K\cap C|=0$.
Suppose that, for a constant $C_0$ independent of $N$,
\[
  \sum_C\int_{K\cap C}|f-c_C|\,dx\le C_0/N.
\]
Choose a dyadic $N=O(\varepsilon^{-1})$ making this error at most
$\varepsilon/2$, and set $u_N=c_C$ on the whole cell $C$.
Steps 2--4 of Theorem~\ref{app:thm:p1p4-l1-density} apply to this step
function on $Q$. With the grid and cell values fixed, choose the
transition width so that the remaining $L^1(K)$ error is less than
$\varepsilon/2$. The same primitive count gives
$\ell(\varepsilon)=O(\cprim\varepsilon^{-d})$.

A bounded BV extension $F$ to $Q$ implies the displayed condition:
if $F_C$ is its average on $C$, then
\[
  \int_{K\cap C}|f-c_C|\,dx
  \le 2\int_C|F-F_C|\,dx,
\]
and the box estimate applies. The condition can also be verified directly
on $K$. Let $U_N$ be the union of the interiors of grid cells contained
in $K$. If $f|_{K^{\latexcirc}}\in\BV(K^{\latexcirc})$ and
$|K\setminus U_N|\le C_1/N$, summing the box estimate on these cells
bounds their total error by $C(Q,d)|Df|(K^{\latexcirc})/N$.
The remaining cells contribute at most $2\|f\|_\infty C_1/N$.

For example, in $Q=[0,1]$ take
$K=\{0\}\cup\bigcup_{j\ge0}[2^{-(2j+1)},2^{-2j}]$
and let $f$ alternate between zero and one on successive intervals.
Its variation on $K^{\latexcirc}$ is zero and $|K\setminus U_N|\le 1/N$
for dyadic $N$. Every extension to $[0,1]$ has infinite variation,
because it takes alternating values on infinitely many successive intervals.

\emph{CAFC route.}  The construction of Theorem~\ref{app:thm:op} uses
$2(n-1)$ staircase folds for each of the $d-1$ transverse directions
and one fold for each nonzero ridge term, hence $2(d-1)(n-1)+N_\psi$
$\cM$-weighted blocks when each fold is realized by one block.  The proof gives no bound on
$N_\psi$ in terms of $\varepsilon$, because the domain $\Omega_n$ and
the function $\tilde\varphi$ change with $n$; accordingly, no depth rate is
claimed for the CAFC route.  For $\SOGr(d)$ and $\GrSp$ the one-block CAFC realization is unavailable (zero diagonal for $\SOGr(d)$, a
forced zero between coordinates paired by the symplectic form for $\GrSp$); the macro-CAFC variant
(Theorem~\ref{app:thm:macro-op}) realizes each ideal fold by $O(d^2)$
blocks.
\end{remark}

\subsection{Macro-CAFC replacement}\label{app:macro-op}

\begin{definition}[Macro-CAFC fold]\label{app:def:macro-op-fold}
Let $\cM\subseteq\mathbb{R}^{d\times d}$ and consider residual blocks
$g_\ell(x)=x+s_\ell A_\ell\ReLU(B_\ell x+b_\ell)$ with
$A_\ell,B_\ell\in\cM$ and outer scalar gates $s_\ell\in\mathbb{R}$.
We say that $\cM$ admits \emph{exact macro-CAFC folds} if, for every
rank-one ReLU fold
$\mathcal F(x) = x + c\,w\,\ReLU(u^\tp x + \beta)$,
every nonempty compact set $K\subseteq \mathbb{R}^d$, and all
$w,u\in\mathbb{R}^d$, $c,\beta\in\mathbb{R}$, there is a finite block
program $P=g_m\circ\cdots\circ g_1$ such that $P(x)=\mathcal F(x)$
for all $x\in K$.  This variant allows a finite composition of blocks per fold, whereas
Definition~\ref{app:def:op-fold} requires one block.
\end{definition}

\begin{theorem}[Macro-CAFC replacement for the CAFC proof]\label{app:thm:macro-op}
Let $d\ge 2$.  Suppose $\cM$ admits exact macro-CAFC folds on every
nonempty compact set, with only outer scalar gates as in
Definition~\ref{app:def:macro-op-fold}, and suppose the scalar CAFC
proof above uses a finite ideal fold sequence of length
$N_{\mathrm{fold}}$.  Then replacing each ideal fold by its macro
realization gives the same scalar-output $L^p(K)$-density conclusion as
Theorem~\ref{app:thm:op}, for every $p\in[1,\infty)$, with the same
fixed terminal readout $x\mapsto e_1^\tp x$.  If each ideal fold is realized by
$O(d^2)$ $\cM$-weighted blocks, the resulting realization uses
$O(d^2 N_{\mathrm{fold}})$ $\cM$-weighted blocks in total.
\end{theorem}

\begin{proof}
Run the proof of Theorem~\ref{app:thm:op}, with the basis and direction
set of Proposition~\ref{prop:stiefel-op-port}, up to the finite ideal fold
list $\mathcal F_0,\ldots,\mathcal F_{N_{\mathrm{fold}}-1}$.  Set
$K_0=K$.  At step $m$, the current set $K_m$ is compact because
it is the image of a compact set under a finite composition of
continuous residual blocks.  By Definition~\ref{app:def:macro-op-fold},
choose a finite $\cM$-weighted block program $P_m$ that equals
$\mathcal F_m$ on $K_m$, and set $K_{m+1}=\mathcal F_m(K_m)=P_m(K_m)$.
Induction over the finite list shows that the composed macro program
agrees exactly with the ideal CAFC fold program on the original
compact set.  The readout and the $L^p(K)$ estimate of
Theorem~\ref{app:thm:op} therefore apply unchanged.
Summing the per-fold block counts gives the stated
$O(d^2 N_{\mathrm{fold}})$ total.
\end{proof}

\subsection{Verification for each manifold}\label{app:per-manifold}

\begin{table}[ht]
\caption{We summarize how the $\cM$-weighted block families are verified to satisfy the RIPR and CAFC conditions. The \emph{Status} labels distinguish exact and approximate RIPR realizations, and CAFC realizations by one block or a composition of blocks. The \emph{Sufficient gates} column lists
the scalar gates used by these constructions.
We give detailed constructions and proofs for each manifold
in Appendix~\ref{app:per-manifold}.}
\label{tab:main}
\centering
\footnotesize\setlength{\tabcolsep}{4pt}\renewcommand{\arraystretch}{1.2}
\begin{tabular}{@{}l cc cc c@{}}
\toprule
& \multicolumn{2}{c}{RIPR}
  & \multicolumn{2}{c}{CAFC}
  & Sufficient \\
\cmidrule(lr){2-3}\cmidrule(lr){4-5}\cmidrule(lr){6-6}
Manifold $\cM$ & Scalar gates & Status
  & Scalar gates & Status
  & Gates \\
\midrule
$\V(k,d)$             & $s,t$           & exact
  & $s$ ($d\ge2$)     & one block
  & $s$ ($d\ge2$) \\
$\St(k,d)$            & $\varnothing$ & exact
  & $\varnothing$ & one block
  & $\varnothing$ \\
$\Gr(k,d)$            &$s,t$          & exact
  & $s$     & one block
  & $s$ \\
$\Ca(k,d)$           & $s,t$          & exact
  & $s$     & one block
  & $s$ \\
$\Fl(\Lambda, d)$ &$s,t$          & exact
  & $?$     & open
  & $s,t$ \\
$\SOGr(d)$  & $s,t$         & exact
  & $s$ & macro
  & $s$ \\
$\LGr$                & $s,t$      & exact
  & $s$     & one block
  & $s$ \\
$\PGr(k,d)$              & $s$ & approx
  & $s$     & one block
  & $s$ \\
$\GrSp$               & $s$ & approx
  & $s$ & macro
  & $s$ \\
\bottomrule
\end{tabular}
\end{table}

The verifications below establish, for each $\cM$-weighted block
family in Table~\ref{tab:main}, exact RIPR with
a finite bound on residual blocks per primitive (usually $\cprim = 1$; scalar-free noncompact
Stiefel uses $\cprim\le2$) or approximate RIPR with
$\cprim = 1$, with the scalar gate prescriptions recorded in
Table~\ref{tab:main}.
The manifolds where the CAFC condition fails ($\SOGr(d)$, $\GrSp$)
additionally admit macro-CAFC folds at $O(d^2)$ blocks per ideal
fold (Theorem~\ref{app:thm:macro-op}); this per-fold block count belongs
to the CAFC route and is separate from the RIPR bound $\cprim$.  All proofs are
self-contained in this appendix.

\paragraph{Witness table.}
Table~\ref{tab:witnesses} consolidates, for each manifold, the
witness pairs $(A,B)\in\cM\times\cM$, the read direction (the row
of $B$, or of $B^\tp$ for Stiefel weights with $k<d$, whose ReLU term survives), the
write direction (the column of $A$), the scalar gates used in the RIPR
construction, and whether the realization is exact or approximate, as recorded in
Table~\ref{tab:main}.  The table points to the proofs for each manifold in
\S\S\ref{app:stiefel}--\ref{app:lgr}.

\begin{table}[ht]
\caption{Summary of the witnesses for each manifold in the RIPR verifications.
``P3 (read $\to$ write)'' records the row of $B$ (or $B^\tp$ for
Stiefel weights with $k<d$) whose ReLU contribution remains and the
corresponding column of $A$ determining which coordinates are updated.
``P4''
uses an analogous witness for the register-coupling primitive
(\S\ref{app:ripr}).  ``Scalars'' lists the scalar gates
used in the construction for each manifold.  Full constructions in
the cited proof locations. In the $\SOGr(d)$ row ($d=2n$),
$(\hat i,\epsilon_i,\delta_i)$ equals $(i+n,-1,+1)$ for $1\le i\le n$
and $(i-n,+1,-1)$ for $n<i\le 2n$.}
\label{tab:witnesses}
\centering
\scriptsize\setlength{\tabcolsep}{1.5pt}\renewcommand{\arraystretch}{1.15}
\begin{tabular}{@{}l p{1.4cm} p{2.9cm} p{2.9cm} c p{2.5cm} l@{}}
\toprule
Manifold & Mech.\ & P3 (read $\to$ write)
  & P4 (read $\to$ write)
  & Scalars & Route & Proof \\
\midrule
$\V(k,d)$ & frame embed.
  & $\mathrm{row}_j(B^\tp)=\nu e_i^\tp$ ($k\!<\!d$) or
    $\mathrm{row}_j(B)=\nu e_i^\tp$ ($k\!=\!d$);\, $A e_j=e_i$
  & coupled witness; transpose read frame for $k=d$
  & $s{,}t$ & RIPR/CAFC exact
  & \S\ref{app:stiefel} \\
$\St(k,d)$ & full-rank frame
  & full-rank witness; const.\ shift two blocks
  & full-rank witness
  & $\varnothing$ & RIPR exact ($\cprim{\le}2$); CAFC
  & \S\ref{app:stiefel} \\
$\Gr(k,d)$ & projector row
  & $\mathrm{row}_i(B)=e_i^\tp$;\, $A e_i=e_i$
  & $\mathrm{row}_j(B)=e_j^\tp$;\, $A e_j=\tfrac12(e_i{+}e_j)$, $s{=}2$
  & $s{,}t$ & CAFC/RIPR exact
  & \S\ref{app:grassmann} \\
$\Ca(k,d),\,k\!<\!d$ & Gr incl.\ ($A{=}QQ^\tp$)
  & inherited Gr witness
  & inherited Gr witness
  & $s{,}t$ & RIPR exact; CAFC via Gr
  & \S\ref{app:grassmann} \\
$\Fl(\Lambda,d)$ & fixed-spec.\ orbit
  & $A e_i=B e_i=\lambda e_i$, $\lambda\ne0$
  & coupled-eigvec at chosen level
  & $s{,}t$ & RIPR exact (fixed-spec.)
  & \S\ref{app:fixed-spectrum} \\
$\SOGr(d)$ & partner-pair
  & $\mathrm{row}_{\hat i}(B)=\epsilon_i e_i^\tp$;\, $A e_{\hat i}=\delta_i e_i$
  & aux $\mathrm{row}_r(B)=e_j^\tp$;\, $A e_r=e_i$
  & $s{,}t$ & RIPR exact; macro-CAFC exact
  & \S\ref{app:diii} \\
$\LGr$ & symm.-unitary
  & symm.-unitary col.\ completion
  & symm.-unitary col.\ completion
  & $s{,}t$ & RIPR exact; CAFC
  & \S\ref{app:lgr} \\
$\PGr(k,d)$ & oblique idemp.
  & approx.\ $\mathrm{row}_i(B){=}a\,e_i^\tp{+}\varepsilon e_j^\tp$;\, $A e_i=e_i$
  & oblique-coupled witness
  & $s$ & RIPR approx ($s=\gamma$)
  & \S\ref{app:oblique} \\
$\GrSp$ & symp.\ involution
  & approx.\ $\mathrm{row}_i(B){=}(\alpha{-}1)e_i^\tp{+}\varepsilon e_j^\tp$;\, $A e_i=e_i$
  & signed-swap $e_j\to e_i$
  & $s$ & RIPR approx; macro-CAFC exact
  & \S\ref{app:grsp} \\
\bottomrule
\end{tabular}
\end{table}

\begin{lemma}[Suppression of contributions by sufficiently negative biases]\label{app:lem:bias-kill}
Let $K \subseteq \mathbb{R}^d$ be compact and let
$B \in \mathbb{R}^{d\times k}$ and $b\in\mathbb{R}^k$. For any coordinate $1\le m\le k$, the choice
\[
  b_m \;<\; -\,\sup_{x \in K} (B^\tp x)_m
\]
ensures $(B^\tp x + b)_m < 0$ for every $x \in K$, hence
$\ReLU\bigl((B^\tp x + b)_m\bigr) = 0$ on $K$. In particular, any
$b_m < -\|B\| \cdot \sup_{x \in K} \|x\|_2$
suffices, and any pointwise upper bound on $(B^\tp x)_m$ over $K$ may be
used in place of the operator-norm estimate.  In a block
$x+s\,A\ReLU(tBx+b)$ the lemma is applied to the matrix $tB^\tp$ (to $tB$
in the rectangular case), so
$b_m<-|t|\,\|B\|\sup_{x\in K}\|x\|_2$ suffices.
\end{lemma}

\subsubsection{Orthonormal Stiefel $\V(k,d)$ and noncompact Stiefel $\St(k,d)$}\label{app:stiefel}

Every P3 primitive (with $a\in\mathbb{R}$, including the
constant-shift $a=0$ case via $t=0$) and P4 register coupling are
realized exactly in a single $\V(k,d)$-weighted block, using both
scalar gates $s,t\in\mathbb{R}$ as needed.  The key observation
is that $\V(k,d)$ admits columns in any direction, a property we
formalize as \emph{directional richness}.  For the noncompact manifold $\St(k,d)$, nonzero scalar gates in the $\V(k,d)$ RIPR construction are
absorbed into full column rank factors, and the constant-shift
primitive is handled by a two-block construction.  The CAFC route for $\St(k,d)$ similarly absorbs nonzero fold gains.

\begin{definition}[Directional richness]\label{app:def:dr}
  A matrix set $\cM\subseteq\mathbb{R}^{d\times k}$ (with $k\le d$)
  satisfies \emph{directional richness} if for every unit vector
  $v\in S^{d-1}$ and every column index $j\in\{1,\dots,k\}$, there exists
  $A\in\cM$ with $Ae_j=v$.
\end{definition}

\begin{proposition}[Stiefel and $\O(d)$ are directionally rich]\label{prop:stiefel-dr-port}
  $\V(k,d)$ and $\O(d)$ satisfy directional richness.
\end{proposition}

\begin{proof}
  For $\V(k,d)$ with $k\le d$: given unit $v\in S^{d-1}$, extend
  to an orthonormal set $\{v,q_2,\dots,q_k\}$; define
  $A=[q_2\;\cdots\;q_j\;v\;q_{j+1}\;\cdots\;q_k]\in\V(k,d)$
  (with $v$ in column~$j$) so that $Ae_j=v$.
\end{proof}

\begin{corollary}[Orthonormal Stiefel exact RIPR, $\cprim=1$]\label{cor:stiefel-ripr-port}
  The $\V(k,d)$-weighted block family with both scalar gates
  $s,t\in\mathbb{R}$ satisfies exact RIPR with $\cprim=1$, for any
  $1\le k\le d$.
\end{corollary}

\begin{proof}
  Fix register $i$ and a compact set $K_0$.  We realize
  each RIPR primitive (P3 with $a\in\mathbb{R}$, and P4) in
  one $\V(k,d)$-weighted block.  The read frames $B$ below are written for the
  rectangular block, which reads $B^\tp x$.  For $k=d$ the block is
  square and reads $Bx$; there the read matrix is the transpose of the
  constructed frame, which lies in $\O(d)=\V(d,d)$ and gives the same
  preactivation, while the write matrix $A$ is unchanged.

  \emph{P3 with $a\ne 0$.}
  If $\gamma=0$, the primitive is the identity and can be omitted; assume
  $\gamma\ne0$.  Let $u_0=\mathrm{sign}(a)e_i$ and
  $v_0=\mathrm{sign}(\gamma)e_i$.  Set
  $B=[u_0,q_2,\dots,q_k]\in\V(k,d)$ with $\{q_2,\dots,q_k\}\subset
  e_i^\perp$ orthonormal, and $A=[v_0,v_2,\dots,v_k]\in\V(k,d)$ with
  $\{v_2,\dots,v_k\}\subseteq e_i^\perp$ orthonormal.  Set
  $s=|\gamma|$, $b_1=\beta$, $t=|a|$, and set
  $b_m=-C$ ($m\ge 2$), where $C>|a|\sup_{K_0}\|x\|_2$
  (Lemma~\ref{app:lem:bias-kill} applied to $tB$): the inactive
  preactivations are $|a|\,q_m^\tp x-C<0$ on $K_0$.  The block
  produces
  \[
    g(x)_i = x_i + \gamma\,\ReLU(a x_i + \beta),\qquad
    g(x)_m = x_m\quad(m\ne i),
  \]
  realizing P3 exactly with $\cprim=1$.

  \emph{P3 with $a=0$ (constant shift).}
  The primitive is $x_i\mapsto x_i+\gamma\,\ReLU(\beta)=x_i+c$ with $c\coloneqq \gamma\,\ReLU(\beta)$.
  When $\beta\le 0$ the shift is $c=0$ and $s=0$ realizes the identity
  exactly.  When $\beta>0$ and $\gamma\ne 0$, take $A=[e_i,v_2,\dots,v_k]
  \in\V(k,d)$ with $\{v_2,\dots,v_k\}$ orthonormal in $e_i^\perp$,
  $B$ any element of $\V(k,d)$, and \emph{set $t=0$} so that the
  ReLU argument is the constant bias vector:
  \[
    \ReLU(t B^\tp x + b) = \ReLU(b)
    = (\ReLU(b_1),\ReLU(b_2),\dots,\ReLU(b_k)).
  \]
  Choose $b_1=\beta>0$ and $b_m=-1$ for $m\ge 2$.  Then
  $\ReLU(b)=\beta\,e_1$, and
  $A\,\ReLU(b) = \beta\,A e_1 = \beta\,e_i$.  Setting $s=\gamma$ gives
  $g(x)_i = x_i+\gamma\,\beta = x_i + c$ on $K_0$, realizing
  P3 with $a=0$ \emph{exactly} in one block.

  \emph{P4 register coupling.}
  For $i\ne j$, take $u_0=e_j$ and $v_0=e_i$.  Set
  $B=[e_j,q_2,\dots,q_k]$, $A=[e_i,v_2,\dots,v_k]\in\V(k,d)$ with
  the usual orthonormal extensions in $e_j^\perp$ and $e_i^\perp$,
  $s=1$, $t=1$, $b_1=0$, and $b_m=-C$ for $m\ge 2$ with
  $C>\sup_{K_0}\|x\|_2$.  The block produces
  $g(x)=x+\ReLU(x_j)\,e_i$ on $K_0$, hence $g(x)_i=x_i+x_j$ at
  every $x\in K_0$ with $x_j\ge 0$, realizing P4 exactly.
\end{proof}

\begin{corollary}[Noncompact Stiefel exact RIPR without scalar gates]\label{cor:full-rank-stiefel-ripr}
The \(\St(k,d)\)-weighted block family satisfies exact RIPR with
a bound \(\cprim\le2\) on residual blocks per primitive and no explicit scalar gates, for
every \(1\le k\le d\).
\end{corollary}

\begin{proof}
Fix register \(i\) and compact set \(K_0\).  As in
Corollary~\ref{cor:stiefel-ripr-port}, for \(k=d\) the read matrix is
the transpose of the constructed read frame; transposition preserves
\(\GL(d)=\St(d,d)\).  The
nonconstant P3 and P4 realizations above become scalar-free over
\(\St(k,d)\) by replacing the active read and write columns with the
scaled columns themselves: for P3 with \(a\ne0\), use active
read column \(a e_i\) and active write column \(\gamma e_i\); for P4,
use active read column \(e_j\) and active write column \(e_i\).  Complete
these active columns to full column rank matrices and choose sufficiently negative biases for all
inactive preactivation coordinates.  If the primitive has zero gain, it
is the identity map and is omitted.

It remains to realize the P3 constant shift
\(x_i\mapsto x_i+c\), where \(c=\gamma\ReLU(\beta)\ne0\).  First suppose
\(d\ge2\).  Choose a nonzero \(r\in e_i^\perp\) and choose \(M\) so
large that \(r^\tp x+M>0\) on \(K_0\).  Use two scalar-free
\(\St(k,d)\) blocks whose active read column is \(r\), whose active
write columns are \(c e_i\) and \(-c e_i\), and whose active biases are
\(M+1\) and \(M\), respectively; complete all active columns to
full column rank matrices and choose sufficiently negative biases for inactive coordinates on the
successive compact sets.  Because \(r^\tp e_i=0\), the first
block does not change the read value used by the second block, and the
two active contributions are
\[
  c e_i(r^\tp x+M+1)-c e_i(r^\tp x+M)=c e_i .
\]
Thus the two-block composition realizes the constant shift exactly.

For \(d=1\), choose \(M\) large enough on the compact set
\(K_0\).  The scalar-free full-rank blocks
\[
  x\mapsto x+\ReLU(x+M)=2x+M,
  \qquad
  y\mapsto y-\ReLU\!\left(\tfrac12 y+\tfrac12 M-c\right)
       =\tfrac12 y-\tfrac12 M+c
\]
are both in their active ReLU regimes on the relevant compact sets and
compose to \(x\mapsto x+c\).  Hence every RIPR primitive is realized
with at most two scalar-free \(\St(k,d)\) blocks.
\end{proof}

\begin{theorem}[Orthonormal Stiefel universality]\label{thm:stiefel-ripr-port}
  $\V(k,d)$-weighted ResNets with both scalar gates
  $s,t\in\mathbb{R}$ and an unconstrained readout are
  $L^p(K)$-universal on every compact $K\subseteq \mathbb{R}^d$, with
  at most one residual block per primitive.
\end{theorem}

\begin{proof}
  Apply Theorem~\ref{thm:ripr} to the exact RIPR realization of
  Corollary~\ref{cor:stiefel-ripr-port}.
\end{proof}

\begin{proposition}[Orthonormal Stiefel satisfies the CAFC-fold condition]\label{prop:stiefel-op-port}
  Let $d\ge 2$ and $1\le k\le d-1$.  Then $\mathcal{B}'_{\V(k,d)}$ satisfies the
  CAFC-fold condition (Definition~\ref{app:def:op-fold}, rectangular
  variant).  Consequently, $\V(k,d)$-weighted ResNets with outer
  scalar gate~$s$ only and the fixed terminal readout $x\mapsto e_1^\tp x$ are
  $L^p(K)$-universal on every compact $K\subseteq \mathbb{R}^d$
  (Theorem~\ref{app:thm:op}).  The square case $k=d\ge2$ is treated in
  Remark~\ref{rem:od-op-port}.  For $d=1$, $\V(1,1)$ is covered by the exact RIPR route of
  Corollary~\ref{cor:stiefel-ripr-port}, which uses both scalar
  gates.
\end{proposition}

\begin{proof}
  Set $w_d=\mathbf{1}/\sqrt{d}$ and complete it to a totally-nonzero orthonormal basis
  $\{w_1,\dots,w_d\}$ (as in Theorem~\ref{thm:d2-gatefree}; the orthonormal completions with some zero entry form a proper algebraic
  subvariety of the space of compatible frames and hence have Haar measure
  zero, so totally-nonzero completions exist).  Take
  $\mathcal{D}=\{v\in w_d^\perp:\|v\|=1\}$ as the read-direction family.
  These choices do not depend on any compact set.  Now fix a compact
  $K\subseteq \mathbb{R}^d$, a write direction~$w_i$ and a nonzero read
  direction $v\in w_i^\perp$:

  \emph{Write matrix.}  Extend $\{w_i\}$ to an orthonormal set
  $\{w_i,q_2,\dots,q_k\}\subseteq \mathbb{R}^d$ and define
  $A=[w_i,q_2,\dots,q_k]\in\V(k,d)$.  Then $Ae_1=w_i$
  (so $\alpha_A=1$ and $z=0$ in Lemma~\ref{app:lem:block-reduction}).

  \emph{Read matrix.}  Set $\hat v=v/\|v\|$.  Extend $\{\hat v\}$ to
  an orthonormal set $\{\hat v,r_2,\dots,r_k\}\subseteq \mathbb{R}^d$
  and define $B=[\hat v,r_2,\dots,r_k]\in\V(k,d)$.
  The first preactivation component is $(B^\tp x)_1=\hat v^\tp x=\|v\|^{-1}v^\tp x$.

  \emph{Sufficiently negative biases.}  Apply Lemma~\ref{app:lem:bias-kill} to the
  $j \ge 2$ preactivation coordinates, zeroing their ReLUs on $K$.

  \emph{Assembly.}  $A\cdot\ReLU(B^\tp x+b)=Ae_1\cdot\ReLU(\|v\|^{-1}v^\tp x+b_1)
  =w_i\cdot\ReLU(\|v\|^{-1}v^\tp x+b_1)$.
  The surviving coefficient is $\nu=\|v\|^{-1}>0$.
  Setting $c=s\|v\|^{-1}$ and $\beta=\|v\| b_1$ gives
  $g(x)=x+c\cdot w_i\cdot\ReLU(v^\tp x+\beta)$.
  The map $(s,b_1)\mapsto(c,\beta)$ is a bijection $\mathbb{R}^2\to\mathbb{R}^2$.
  This verifies Lemma~\ref{app:lem:block-reduction}(i)--(iii) with $z=0$.
\end{proof}

\begin{remark}[$\O(d)$ and the CAFC-fold condition]\label{rem:od-op-port}
  Let $d\ge2$.  Since $\O(d)=\V(d,d)$, the same construction extends to
  $\O(d)$ by using full square frames: take $A=[w_i,q_2,\dots,q_d]$ and
  the frame $[\hat v,r_2,\dots,r_d]$, both orthogonal.  A square block
  reads $Bx$, so the read matrix is the transposed frame
  $B=[\hat v,r_2,\dots,r_d]^\tp\in\O(d)$, whose first row is
  $\hat v^\tp$, as required by Lemma~\ref{app:lem:block-reduction}.  The
  bias choice applies unchanged to the remaining $d-1$
  rows, so $\mathcal{B}'_{\O(d)}$ satisfies the CAFC-fold condition with the basis and
  direction set of Proposition~\ref{prop:stiefel-op-port}.
\end{remark}

\begin{corollary}[Noncompact Stiefel CAFC by absorption]\label{cor:full-rank-stiefel-absorb}
Let \(1\le k\le d\) and
\(\St(k,d)=\{A\in\mathbb{R}^{d\times k}:\rank(A)=k\}\).  The
\(\St(k,d)\)-weighted ResNet class is \(L^p(K)\)-universal on
every compact \(K\subseteq \mathbb{R}^d\) with no explicit scalar
gates.
\end{corollary}

\begin{proof}
Use the CAFC route above.  Each nonzero ideal fold is realized over
\(\V(k,d)\) by a rectangular block of the form
\[
  x+sA\ReLU(B^\tp x+b),
  \qquad A,B\in\V(k,d),
\]
with no inner scalar gate.  Replacing \(A\) by
\(\widetilde A=sA\) absorbs the remaining scalar gate, and
\(\widetilde A\in\St(k,d)\) whenever \(s\ne0\).  Folds with zero amplitude are
omitted.  The same argument applies to the \(\O(d)=\V(d,d)\)
case.  Hence, for \(d\ge2\), the CAFC approximants are realized with
\(A,B\in\St(k,d)\) and no explicit gates.  For \(d=1\), apply Corollary~\ref{cor:full-rank-stiefel-ripr} and Theorem~\ref{thm:ripr}.
\end{proof}

\subsubsection{Grassmann $\Gr(k,d)$ and fixed-rank PSD $\Ca(k,d)$}\label{app:grassmann}

The nonnegative diagonal entries of Grassmann projectors prevent directional richness.

\begin{proposition}[PSD diagonal constraint]\label{app:prop:psd}
  For any $\Pi\in\Gr(k,d)$: $\Pi=QQ^\tp$ for some $Q\in\mathbb{R}^{d\times k}$
  with orthonormal columns, hence
  \[
    \Pi_{ii} = (QQ^\tp)_{ii} = \|Q^\tp e_i\|^2 \ge 0
    \quad\text{for every } i.
  \]
  In particular, $\mathrm{row}_i(\Pi)\cdot e_i=\Pi_{ii}\ge 0$, so no Grassmann
  projector has $\mathrm{row}_i(\Pi)=-e_i^\tp$.  \emph{Grassmann projectors
  do not satisfy directional richness.}
\end{proposition}

\begin{remark}[Stiefel reparametrization]\label{app:rem:stiefel-reparam}
  Since $\Gr(k,d)\cong\V(k,d)/\O(k)$, every projector $\Pi\in\Gr(k,d)$
  admits a factorization $\Pi=QQ^\tp$ with $Q\in\V(k,d)$.  Under this parametrization,
  the weight matrix entering the residual block is $\Pi=QQ^\tp$, with
  $\Pi_{ii}=\|Q^\tp e_i\|^2\ge 0$.
  If instead one uses $Q\in\V(k,d)$ \emph{directly} as the weight matrix
  (rectangular $d{\times}k$ Stiefel blocks as in
  Remark~\ref{app:rem:rect-ripr}), then directional richness holds, and
  for $d\ge2$ the outer scalar gate~$s$ alone suffices through the
  CAFC route (Appendix~\ref{app:stiefel}).
\end{remark}

This motivates the following weaker condition.

\begin{definition}[Projector directional richness]\label{app:def:pdr}
  A matrix set $\cM\subseteq\mathbb{R}^{d\times d}$ satisfies
  \emph{projector directional richness} if for every nonzero
  $u\in\mathbb{R}^d$ and index $i$ with $u_i\ne 0$, there exist
  $A\in\cM$ and nonzero $c\in\mathbb{R}$ such that
  $\mathrm{row}_i(A)=c\cdot u^\tp$.
\end{definition}

\begin{lemma}[Grassmann satisfies projector directional richness]\label{app:lem:pdr}
For any $0 < k < d$, $\Gr(k, d)$ satisfies \emph{projector
directional richness}: for every nonzero $u \in \mathbb{R}^d$ with
$u_i \ne 0$, there is $\Pi \in \Gr(k, d)$ with
$\mathrm{row}_i(\Pi) = c \cdot u^\tp$ for some $c \ne 0$.
\end{lemma}

\begin{proof}
Set $q_1 = u / \|u\|$.  Since
$\dim(e_i^\perp \cap q_1^\perp) \ge d - 2 \ge k - 1$ (for
$d \ge k + 1$), choose $q_2, \ldots, q_k \in e_i^\perp \cap q_1^\perp$
orthonormal, and set
$\Pi = \sum_{m=1}^k q_m q_m^\tp \in \Gr(k, d)$.  For $m \ge 2$,
$(q_m)_i = 0$ since $q_m \perp e_i$, so
$\mathrm{row}_i(\Pi) = (q_1)_i q_1^\tp = (u_i / \|u\|^2) u^\tp
= c u^\tp$ with $c = u_i / \|u\|^2 \ne 0$.
\end{proof}

\begin{lemma}[Grassmann realization of P3]\label{app:lem:gadget}
Fix compact $K \subseteq \mathbb{R}^d$ with
$\sup_K \|x\|_\infty \le M$, register $i$, and
$\gamma, a, \beta \in \mathbb{R}$.  Choose
$C > |a| M \sqrt{d} + |\beta|$, orthonormal
$q_2, \ldots, q_k \in e_i^\perp$, and define
\[
  B = A = e_i e_i^\tp + \sum_{m=2}^k q_m q_m^\tp \in \Gr(k, d),
\]
with inner scalar gate $t = a$, outer scalar gate
$s = \gamma$, active bias $b_i = \beta$, and sufficiently negative biases
$b_j = -C$ for $j \ne i$.  Then on $K$, the $\Gr(k,d)$-weighted block
$g(x) = x + s \cdot A \cdot \ReLU(t \cdot B x + b)$ satisfies
$g(x)_i = x_i + \gamma\,\ReLU(a x_i + \beta)$ and $g(x)_j = x_j$ for all
$j \ne i$.  This realizes P3 on register $i$ \emph{exactly}
with $\cprim = 1$.
\end{lemma}

\begin{proof}
\emph{Read.}  Since $q_m \perp e_i$ for $m \ge 2$,
$(B x)_i = e_i^\tp B x = x_i$, so the active preactivation is
$(t B x + b)_i = a x_i + \beta$.

\emph{Sufficiently negative biases.}  Apply Lemma~\ref{app:lem:bias-kill} to the
scaled matrix $tB^\tp$: since $B$ is an orthogonal projector
($\|tB\| = |a|$), the choice $b_j = -C$ with
$C > |a| M \sqrt{d}$ satisfies the lemma's hypothesis on
the $j \ne i$ coordinates, so $\ReLU(tBx + b)_j = 0$ on $K$. The
ReLU output is $\ReLU(a x_i + \beta) \cdot e_i$.

\emph{Write-back.}  $A e_i = e_i e_i^\tp e_i + \sum_{m \ge 2} q_m q_m^\tp e_i = e_i$
(again $q_m \perp e_i$).  Hence
$g(x) = x + s\,\ReLU(a x_i + \beta) \cdot e_i = x + \gamma\,\ReLU(a x_i + \beta) \cdot e_i$.
\end{proof}

\begin{lemma}[Grassmann realization of P4]\label{app:lem:coupling}
Let $d \ge 2$ and $1 \le k \le d - 1$.  For every compact
$K \subseteq \mathbb{R}^d$ and registers $i \ne j$, there exist
$A,B\in\Gr(k,d)$, biases $b\in\mathbb{R}^d$, and scalars
$s,t\in\mathbb{R}$ such that the corresponding block satisfies the following identities on $K$:
$g(x)_i = x_i + \ReLU(x_j)$,
$g(x)_m = x_m$ for $m \notin \{i, j\}$, and
$g(x)_j = x_j + \ReLU(x_j)$.  In particular, on
$K \cap \{x_j \ge 0\}$ it realizes the P4 update
$g(x)_i = x_i + x_j$, while Definition~\ref{def:ripr}(b) imposes no condition on the source coordinate $j$.
\end{lemma}

\begin{proof}
\emph{Choice of projectors.}  Let $\sup_K\|x\|_\infty\le M$ and choose
$C>M\sqrt d$.  Set $v=(e_i+e_j)/\sqrt2$.  Choose orthonormal padding
directions $q_2,\ldots,q_k\in e_j^\perp$ and
$p_2,\ldots,p_k\in e_j^\perp\cap v^\perp$; these exist because
$\dim e_j^\perp=d-1\ge k-1$ and
$\dim(e_j^\perp\cap v^\perp)=d-2\ge k-1$.  Define
\[
  B = e_j e_j^\tp + \sum_{m=2}^k q_m q_m^\tp \in \Gr(k, d),
  \quad
  A = v v^\tp + \sum_{m=2}^k p_m p_m^\tp \in \Gr(k, d),
\]
and set $s=2$, $t=1$, $b_j=0$, and $b_m=-C$ for $m\ne j$.

\emph{Read.}  $\mathrm{row}_j(B) = e_j^\tp$, so $(B x)_j = x_j$.
For $m \ne j$, the inequality $(B x + b)_m \le M \sqrt{d} - C < 0$ ensures that the corresponding ReLU output is zero.
Thus
$\ReLU(B x + b)|_{m \ne j} = 0$, and the active coordinate gives
$\ReLU(B x + b)_j = \ReLU(x_j)$.

\emph{Write-back.}  $A e_j = v v^\tp e_j = (1 / \sqrt{2}) v
= (e_i + e_j) / 2$.  Multiplying the ReLU output by $A$ and scaling it by $s = 2$
gives the contribution
$2 \cdot \tfrac{1}{2} (e_i + e_j) \ReLU(x_j) = (e_i + e_j)\ReLU(x_j)$
to $g(x) - x$.  Therefore $g(x)_i = x_i + \ReLU(x_j)$ and
$g(x)_j = x_j + \ReLU(x_j)$, while $g(x)_m = x_m$ for
$m \notin \{i, j\}$.  On $K\cap\{x_j \ge 0\}$ this gives
$g(x)_i = x_i + x_j$ and $g(x)_j = 2 x_j$.
\end{proof}

\begin{theorem}[Grassmann RIPR, $\cprim=1$]\label{app:thm:grassmann}
  Let $d \ge 2$ and $1 \le k \le d - 1$.  $\Gr(k,d)$-weighted
  ResNets with two scalar gates $(s,t)$ and unconstrained
  readout are $L^p(K)$-universal on every compact
  $K\subseteq \mathbb{R}^d$, with at most one residual block per primitive.
\end{theorem}

\begin{proof}
  Lemmas~\ref{app:lem:gadget} and~\ref{app:lem:coupling} realize P3 and
  P4, respectively, each with one block ($\cprim=1$).
  Theorem~\ref{thm:ripr} then gives universality.
\end{proof}

\paragraph{Why the single-block P3 realization uses $t$.}
The PSD constraint on Grassmann projectors forces every diagonal
entry $B_{ii} \ge 0$, so a single-block same-register P3 hinge with
negative slope $a<0$ needs an inner scalar gate $t < 0$
to provide the sign flip.  Proposition~\ref{prop:t-necessary}
(Appendix~\ref{app:separation}) proves that no single Grassmann block
with $t = 1$ realizes an exact register-isolated negative-slope hinge.  The CAFC construction
(Theorem~\ref{thm:d2-gatefree}, Appendix~\ref{app:separation})
bypasses the PSD obstruction by using a rotated frame and recovers
scalar-output $L^p(K)$-universality on every compact
$K\subseteq \mathbb{R}^d$ with the fixed terminal readout
$x\mapsto e_1^\tp x$ and outer scalar gate $s$ alone.

\paragraph{Parameter count.}
The Stiefel-factor implementation
$\Pi = Q Q^\tp$ with $Q \in \V(k, d)$ reduces per-layer parameter
count from $2 d^2 + d + 2$ to $2 d k + d + 2$, a fractional savings
of $(d - k) / d$ (e.g., $69\%$ at $k = 160$, $d = 512$).

\begin{corollary}[Fixed-rank PSD by Grassmann inclusion]\label{cor:psd-grassmann-inclusion}
Let \(d\ge2\) and \(1\le k\le d-1\).  The
\(\Ca(k,d)\)-weighted residual class is \(L^p(K)\)-universal on
every compact \(K\subseteq \mathbb{R}^d\) with both scalar gates
\(s,t\) via the RIPR route, and scalar-output \(L^p(K)\)-universal with
outer scalar gate \(s\) alone via the CAFC route.
\end{corollary}

\begin{proof}
Every \(\Pi\in\Gr(k,d)\) is symmetric positive semidefinite and has
rank \(k\), hence \(\Gr(k,d)\subseteq \Ca(k,d)\).  Therefore every
\(\Gr(k,d)\)-weighted block and network is also a
valid \(\Ca(k,d)\)-weighted block and network.  The RIPR statement
follows from Theorem~\ref{app:thm:grassmann}, and the \(s\)-only
scalar-output statement follows from Theorem~\ref{thm:d2-gatefree}.
\end{proof}

\begin{remark}[PSD inheritance is not absorption]\label{rem:psd-inheritance-not-absorption}
The preceding corollary uses inclusion inheritance, not absorption:
multiplying a projector by an arbitrary signed scalar can leave the
PSD cone, and zero scaling drops rank, so the scalar gates remain
external.
\end{remark}

\subsubsection{Fixed-spectrum symmetric orbits}
\label{app:fixed-spectrum}

\begin{proposition}[Fixed-spectrum orbit, $\cprim = 1$]
\label{prop:fixed-spec-port}
Let $d\ge2$ and let
$\Lambda=\mathrm{diag}(\lambda_1,\ldots,\lambda_d)$ have at least two
distinct eigenvalues, at least one nonzero.  Then
the block family $\mathcal{B}_{\Fl(\Lambda,d)}$, where
$\Fl(\Lambda, d)=\{Q\Lambda Q^\tp:Q\in \O(d)\}$, satisfies RIPR
with $\cprim=1$, using scalar gates $s,t$, and the corresponding ResNet class is
$L^p(K)$-universal on every compact $K\subseteq \mathbb{R}^d$ by
Theorem~\ref{thm:ripr}.
\end{proposition}

\begin{proof}
Fix a compact set $K_0$.
For P3 on coordinate $i$, choose a nonzero eigenvalue $\lambda$ and rotate its
eigenvector to $e_i$.  With $A=B=Q\Lambda Q^\tp$, sufficiently negative biases
(Lemma~\ref{app:lem:bias-kill}) set all inactive ReLU coordinates to zero, while
$A e_i=\lambda e_i$ gives
\[
  g(x)_i=x_i+s\lambda\,\ReLU(t\lambda x_i+b_i).
\]
Taking $t=a/\lambda$, $s=\gamma/\lambda$, $b_i=\beta$ realizes the P3 update $x_i\mapsto x_i+\gamma\ReLU(a x_i+\beta)$ exactly.

For P4, relabel the eigenvalues so that $\lambda_1\ne\lambda_2$ and
$\lambda_1\ne0$.  Rotate $B$ so that $B e_j=\lambda_1 e_j$, choose sufficiently negative biases for all
coordinates except $j$, and set $t=1/\lambda_1$.
Rotate $A$ by $\pi/4$ in the $(e_i,e_j)$ plane between the
$\lambda_1,\lambda_2$ eigenspaces; then
$A_{ij}=(\lambda_1-\lambda_2)/2$ and $A_{mj}=0$ for
$m\notin\{i,j\}$.  With $s=1/A_{ij}$, the block gives
$g(x)_i=x_i+\ReLU(x_j)$ on $K_0$, hence the P4 update whenever
$x_j\ge0$, while all registers other than $i,j$ are unchanged.  This
verifies RIPR with one block per primitive.
\end{proof}

\begin{remark}[Fixed-spectrum orbits and the CAFC-fold condition]
\label{rem:gen-grass-op-open}
For general $\Fl(\Lambda, d)$ with distinct nonzero eigenvalues,
it remains open whether the CAFC-fold condition holds.
\end{remark}

\subsubsection{Oblique projectors $\PGr(k,d)$}
\label{app:oblique}

\begin{proposition}[Oblique projectors, $\cprim = 1$, outer scalar $s$]
\label{prop:oblique-port}
For $0<k<d$, the block family $\mathcal{B}'_{\PGr(k,d)}$, where
$\PGr(k,d)=\{P:P^2=P,\operatorname{rank}P=k\}$, satisfies approximate RIPR
with $\cprim=1$ using the outer scalar gate $s$; hence
$\PGr(k,d)$-weighted ResNets are $L^p(K)$-universal on every
compact $K\subseteq \mathbb{R}^d$ by Corollary~\ref{cor:approx-ripr}.
\end{proposition}

\begin{proof}
For P3 on register $i$, choose $j\ne i$ and
$S\subseteq \{1,\ldots,d\}\setminus\{i,j\}$ with $|S|=k-1$.  Let
$A=e_i e_i^\tp+\sum_{m\in S}e_m e_m^\tp$, so $A e_i=e_i$ and
$A e_j=0$.  Put in the $(i,j)$ block of $B$ the rank-one idempotent
\[
  \begin{pmatrix} a & \varepsilon\\ a(1-a)/\varepsilon & 1-a \end{pmatrix},
\]
and keep the same diagonal entries on $S$.  With sufficiently negative inactive biases,
the write map annihilates the auxiliary $j$ component, giving
\[
  g(x)_i=x_i+\gamma\ReLU(a x_i+\varepsilon x_j+\beta),\qquad g(x)_\ell=x_\ell\;(\ell\ne i),
\]
with $s=\gamma$.  On the current compact set $T_{r-1}$, choose
$|\varepsilon|$ small enough that the live-coordinate error is below the
tolerance in Corollary~\ref{cor:approx-ripr}.

For P4, take $B=e_j e_j^\tp+\sum_{m\in S}e_m e_m^\tp$ and
$A=e_i(e_i+e_j)^\tp+\sum_{m\in S}e_m e_m^\tp$.  Both are rank-$k$
idempotents, $A e_j=e_i$, and sufficiently negative biases leave only
$\ReLU(x_j)e_j$, so the block realizes
$g(x)_i=x_i+\ReLU(x_j)$ and fixes all registers outside $\{i,j\}$.
\end{proof}

\begin{proposition}[$\PGr(k,d)$ satisfies the CAFC-fold condition]
\label{prop:oblique-op-port}
Let $0<k<d$.  The oblique projector block family $\mathcal{B}'_{\PGr(k,d)}$ satisfies the
CAFC-fold condition.  Consequently, Theorem~\ref{app:thm:op} applies to $\PGr(k,d)$-weighted ResNets with
the outer scalar gate $s$.
\end{proposition}

\begin{proof}
Fix, independently of any compact set, a totally-nonzero orthonormal
basis with $w_d=\mathbf 1/\sqrt d$ as in the proof of
Proposition~\ref{prop:stiefel-op-port}, and take $\mathcal D$ to be the unit
sphere of $w_d^\perp$.  Then fix a compact set $K$, a CAFC write
direction $w_i$ and a read direction $v\perp w_i$ from the two fold
families, and choose an index $j$ with $v_j\ne0$ and $(w_i)_j\ne0$.
For the write side, choose biorthogonal columns/covectors
$\widehat U,\widehat V$ with first pair
$\widehat u_1=w_i/(w_i)_j$, $\widehat p_1=e_j$ and the remaining
$k-1$ pairs supported in $e_j^\perp\cap w_i^\perp$.  Then
$A=\widehat U\widehat V^\tp$ is a rank-$k$ idempotent and
$A e_j=w_i/(w_i)_j$.

For the read side, choose $U,V$ with $V^\tp U=I_k$ and
$\mathrm{row}_j(UV^\tp)=\nu v^\tp$ for some $\nu>0$: if $v_j>0$ take
$u_1=e_j$, and if $v_j<0$ take $u_1=-e_j-Mv$ with
$|v_j|/\|v\|^2<M<1/|v_j|$; pair $u_1$ with the covector $v/(v^\tp u_1)$,
let the remaining pairs lie in $e_j^\perp\cap v^\perp$, and set $B=UV^\tp$.  Sufficiently negative biases set all ReLU components
except $j$ to zero, leaving a positive read coefficient and a write vector
parallel to $w_i$.  By Lemma~\ref{app:lem:block-reduction}, the block realizes the
CAFC fold.
\end{proof}

\subsubsection{$\SOGr(d)$}\label{app:diii}

\begin{proposition}[$\SOGr(d)$ exact RIPR]
\label{prop:diii-rih}
For even $d = 2n \ge 4$, $\SOGr(d)$-weighted residual blocks satisfy exact RIPR with at most one residual block per primitive ($\cprim = 1$), using both scalar gates $s, t$. Theorem~\ref{thm:ripr} gives scalar-output $L^p(K)$-density on every compact $K\subseteq \mathbb{R}^{2n}$ for $1\le p<\infty$.
\end{proposition}

\noindent\textit{Proof.}

\paragraph{Setup.}
For even $d = 2n$ with $n \ge 2$, set
$\SOGr(d) = \{J \in \SO(2n) : J^2 = -I_{2n}\}$
(complex structures on $\mathbb{R}^{2n}$ compatible with the standard inner product).
For odd $d$, $\det(J)^2 = \det(J^2) = \det(-I_d) = (-1)^d$ together with $|\det(J)|=1$
forces $d$ even, so $\SOGr(d) = \emptyset$. For $d=2$ the manifold is the
two-point set $\{J_0,-J_0\}$, which is too small to implement P4
(no cross-coordinate coupling); RIPR-based universality therefore requires $n \ge 2$.

We exhibit the standard base point
\[
  J_0 = \begin{bmatrix} 0 & I_n \\ -I_n & 0 \end{bmatrix} \in \SOGr(d).
\]
Then $J_0^\tp = -J_0$ (skew), $J_0^\tp J_0 = -J_0^2 = I_{2n}$ (orthogonal),
and $\det(J_0) = (i \cdot (-i))^n = 1$, so $J_0 \in \SO(2n)$.

\paragraph{Partner pairing and signs.}
For $i \in \{1,\dots,2n\}$, define the symplectic partner
$\hat\imath = i + n$ (if $i \le n$) or $\hat\imath = i - n$ (if $i > n$),
and the sign sequences
\[
  \epsilon_i = \begin{cases} -1 & i \le n, \\ +1 & i > n, \end{cases}
  \qquad
  \delta_i = \begin{cases} +1 & i \le n, \\ -1 & i > n. \end{cases}
\]
Writing $x = (a,b) \in \mathbb{R}^n \oplus \mathbb{R}^n$ gives $J_0 x = (b, -a)$, from which the
two key identities follow directly:
\begin{equation}\label{eq:diii-partner-ids}
  (J_0 x)_{\hat\imath} = \epsilon_i \, x_i,
  \qquad
  (J_0 e_{\hat\imath})_i = \delta_i.
\end{equation}
Their product satisfies $\epsilon_i \delta_i = (J_0^2)_{ii} = -1$ for every $i$. The choices of
$s$ and $t$ below compensate for these signs.

\paragraph{P3 block.}
Fix a primitive of type P3,
$x_i \mapsto x_i + \gamma\,\ReLU(a x_i + \beta)$, for chosen
$\gamma, a, \beta \in \mathbb{R}$, on a compact set $K$ with
$\sup_K \|x\|_\infty \le M$.
Choose
\[
  A = B = J_0,
  \qquad
  t = a\,\epsilon_i,
  \qquad
  s = \gamma\,\delta_i,
\]
biases $b_{\hat\imath} = \beta$ and $b_j = -C$ for all $j \ne \hat\imath$, with
$C > |t|\,M\sqrt{2n} + |\beta| + 1$.  We compute the resulting residual block
$g(x) = x + s\,A\,\ReLU(t\,B x + b)$ coordinatewise.

\smallskip
\emph{Inactive coordinates.} For $j \ne \hat\imath$, every entry of $J_0 x$ is bounded by
$\|J_0 x\|_\infty \le \|J_0\| \|x\|_2 \le \sqrt{2n}\, M$, so
$(t J_0 x + b)_j \le |t|\, M\sqrt{2n} - C < 0$ and $\ReLU(t J_0 x + b)_j = 0$.

\smallskip
\emph{Active coordinate.} By~\eqref{eq:diii-partner-ids} and
$\epsilon_i^2 = 1$,
\[
  (t J_0 x + b)_{\hat\imath}
  = t\,\epsilon_i\,x_i + \beta
  = a\,\epsilon_i^2\,x_i + \beta
  = a\,x_i + \beta.
\]
Hence
$\ReLU(t J_0 x + b) = \ReLU(a x_i + \beta)\cdot e_{\hat\imath}$.

\smallskip
\emph{Write-back.} Using~\eqref{eq:diii-partner-ids} again,
\[
  J_0\bigl[\ReLU(a x_i + \beta)\,e_{\hat\imath}\bigr]
  = \ReLU(a x_i + \beta)\,\delta_i\,e_i.
\]

\smallskip
\emph{Assembly.} Multiplying by the outer scalar gate
$s = \gamma\,\delta_i$ gives $s\,\delta_i = \gamma\,\delta_i^2 = \gamma$,
so
\[
  g(x)_i = x_i + \gamma\,\ReLU(a x_i + \beta),
  \qquad
  g(x)_j = x_j \quad (j \ne i).
\]

\paragraph{P4 block (cross-coordinate addition; requires $n \ge 2$).}
Fix an arbitrary compact set $K_0\subseteq \mathbb{R}^{2n}$
with $\sup_{K_0} \|x\|_\infty \le M$.  Fix $i \ne j$.  We
construct one block satisfying the coupling identities of
Definition~\ref{def:approx-ripr}: $g(x)_i = x_i + \ReLU(x_j)$ on all
of $K_0$, specializing to $x_i + x_j$ on
$K_0 \cap \{x_j \ge 0\}$, and $g(x)_m = x_m$ for
$m \notin \{i, j\}$.  Choose an auxiliary index $r \notin \{i,j\}$;
this is possible because $d = 2n \ge 4$.

\smallskip
\emph{Choice of $A,B \in \SOGr(d)$.}
Extend $\{e_j, e_r\}$ to an orthonormal basis of $\mathbb{R}^{2n}$, declare
the pair $(e_j, e_r)$ to be a complex-structure pair, and assign arbitrary
complex-structure pairings to the remaining $2n - 2$ basis vectors (possible
because $2n - 2$ is even when $n \ge 2$). The resulting block-diagonal $B$
satisfies $B e_j = e_r$, $B e_r = -e_j$, $B^\tp = -B$, $B^2 = -I_{2n}$,
$\det B = 1$, hence $B \in \SOGr(d)$. By the same construction
with the pair $(e_r, e_i)$, choose $A \in \SOGr(d)$ with
$A e_r = e_i$ and $A e_i = -e_r$.

\smallskip
\emph{Block parameters.} Set $t = 1$, $s = 1$, $b_r = 0$, and $b_m = -C$ for
$m \ne r$, with $C > M\sqrt{2n} + 1$.

\smallskip
\emph{Read.} Since $B$ is orthogonal and skew, $B^\tp = B^{-1} = -B$, so
$B^\tp e_r = -B e_r = e_j$, i.e.\ $\mathrm{row}_r(B) = e_j^\tp$. Thus
$(B x)_r = e_j^\tp x = x_j$.

\smallskip
\emph{Sufficiently negative biases.} Since $B$ is orthogonal
($\|B\| = 1$), the choice of block parameters
$C > M\sqrt{2n} + 1$ above satisfies the hypothesis of
Lemma~\ref{app:lem:bias-kill}, giving $\ReLU(Bx + b)_m = 0$ for all
$m \ne r$.

\smallskip
\emph{Active coordinate.} Without any sign assumption on $x_j$,
$\ReLU(B x + b)_r = \ReLU(x_j)$, so
$\ReLU(B x + b) = \ReLU(x_j) \cdot e_r$.

\smallskip
\emph{Write.} $A \cdot (\ReLU(x_j) e_r) = \ReLU(x_j) \cdot A e_r
= \ReLU(x_j) \cdot e_i$. With $s = 1$, the residual update is
$\ReLU(x_j) \cdot e_i$, giving
\[
  g(x)_i = x_i + \ReLU(x_j), \qquad g(x)_m = x_m \quad (m \notin \{i,j\}),
\]
which specializes to $g(x)_i = x_i + x_j$ on $K_0\cap\{x_j\ge 0\}$.
This realizes the coupling form of P4 with $\cprim = 1$.
\hfill$\square$

\paragraph{Why directional richness fails.}
The skew-symmetry constraint $J_{ii} = 0$ rules out the
diagonal-row construction underlying both directional richness and
its projector variant: no $J \in \SOGr(d)$ has
$\mathrm{row}_i(J) = c\, e_i^\tp$.

\paragraph{Macro-CAFC variant.}
The one-block CAFC route fails for $\SOGr(d)$
because every $J$ has zero diagonal.  The macro-CAFC construction
(Theorem~\ref{app:thm:diii-macro-op}) realizes each ideal fold with
$O(d^2)$ $\SOGr(d)$ blocks via coordinate transvections generating
$SL(d, \mathbb{R})$, and uses only the outer scalar gate $s$ in the
constituent blocks.

\begin{theorem}[$\SOGr(d)$ exact macro-CAFC folds]
\label{app:thm:diii-macro-op}
Let $d=2n\ge4$.  For every rank-one ReLU fold
\[
  \mathcal F(x)=x+c\,w\,\ReLU(u^\tp x+\beta)
\]
and every nonempty compact set $X\subseteq \mathbb R^d$, there is
a finite $\SOGr(d)$-weighted block program $P$ using only
outer scalar gates such that
\[
  P(x)=\mathcal F(x)\qquad\text{for every } x\in X.
\]
For $c\ne0$ and $u,w\ne0$, the program uses $4N+1$ blocks, where
$N$ is the transvection length of one chosen $SL(d,\mathbb R)$
decomposition of a conjugating matrix constructed in the proof.  In particular the block
count is $O(d^2)$ per ideal fold.
\end{theorem}

\begin{proof}
We use three elementary facts.  First, every ordered orthonormal
pairing \((u_j,v_j)_{j=1}^n\) defines
\[
  J_{\mathcal P}=\sum_j(v_ju_j^\tp-u_jv_j^\tp)\in\SOGr(d),
  \qquad J_{\mathcal P}u_j=v_j,\quad J_{\mathcal P}v_j=-u_j .
\]
Second, for every transvection \(T_{pq}(a)x=x+a x_q e_p\) and compact
\(X\), choose \(r\notin\{p,q\}\), \(A\in\SOGr(d)\) with \(Ae_r=e_p\),
and \(B\in\SOGr(d)\) with \(e_r^\tp B=e_q^\tp\).  On
\(X_0=X\) and
\(X_1=\{x+s_1(x_q+\beta_1)e_p:x\in X\}\), choose inactive biases
sufficiently negative and choose \(\beta_1,\beta_2>\sup_X|x_q|\) with
\[
  s_1+s_2=a,\qquad s_1\beta_1+s_2\beta_2=0 .
\]
The two blocks then give
\[
  x\mapsto x+\bigl[s_1(x_q+\beta_1)+s_2(x_q+\beta_2)\bigr]e_p
  =x+a x_q e_p
\]
on \(X\).  The update writes coordinate \(p\ne q\), so the second
block reads the same \(x_q\); inactive biases are chosen on the successive compact images.

Third, elementary transvections generate \(SL(d,\mathbb R)\); choosing
a finite transvection decomposition of length \(N=O(d^2)\) and applying
the two-block realization on successive compact images realizes any
\(L\in SL(d,\mathbb R)\) on \(X\) with \(2N\) $\SOGr(d)$ blocks.  If
\(a,v\in e_1^\perp\) are nonzero, the pairing construction also gives
one $\SOGr(d)$ block realizing \(y\mapsto y+c\,a\,\ReLU(v^\tp y+\beta)\) on
compact sets: take \(Ae_1=a/\|a\|\) and \(e_1^\tp B=v^\tp/\|v\|\), set
the active bias to \(b_1=\beta/\|v\|\), choose sufficiently negative biases for the inactive rows,
and set \(s=c\|a\|\,\|v\|\); then
\(s\,Ae_1\ReLU\bigl((v^\tp y+\beta)/\|v\|\bigr)=c\,a\,\ReLU(v^\tp y+\beta)\).

For a nonzero fold choose \(L\in SL(d,\mathbb R)\) with
\(Lw,L^{-\tp}u\in e_1^\perp\), that is, with first row in \(w^\perp\) and
\(L^{-1}e_1\in u^\perp\).  Since \(d\ge4\), there is \(r\in w^\perp\) not
parallel to \(u\), and then \(z\in u^\perp\) with \(r^\tp z=1\).
Complete \(z\) by a basis \(z_2,\ldots,z_d\) of \(r^\perp\) and let
\(L^{-1}\coloneqq [z,z_2,\ldots,z_d]\), so that the first row of \(L\) is
\(r^\tp\) and \(L^{-1}e_1=z\); rescaling \(z_d\) gives determinant one
and preserves both conditions.  Realize \(L\), the
fold with write direction \(Lw\) and read direction \(L^{-\tp}u\), and \(L^{-1}\) on the successive compact sets.  The
composition is exactly
\[
  L^{-1}\bigl(Lx+c\,Lw\,\ReLU((L^{-\tp}u)^\tp Lx+\beta)\bigr)
  =x+c\,w\,\ReLU(u^\tp x+\beta).
\]
If \(u=0\), the fold is a translation; realize each nonzero coordinate
of \(c\ReLU(\beta)w\) by the same two-block transvection identity with
the \(x_q\)-coefficient cancelled.  Thus the nonzero fold costs
\(4N+1=O(d^2)\) blocks and uses only outer scalar gates.
\end{proof}

\subsubsection{Symplectic Grassmannian}\label{app:grsp}

For $\GrSp(2k, \mathbb{R}^{2n})$ with even $d = 2n \ge 4$ and
$1 \le k \le n - 1$, the elements are symplectic involutions of
prescribed trace,
\[
  \GrSp(2k, \mathbb{R}^{2n})
  = \{X \in \mathbb{R}^{2n \times 2n} :
       X^\tp J_{2n} X = J_{2n},\ X^2 = I,\ \tr(X) = 4k - 2n\},
\]
where $J_{2n} = \bigl[\begin{smallmatrix} 0 & I_n \\ -I_n & 0
\end{smallmatrix}\bigr]$.

\begin{proposition}[Symplectic Grassmannian, $\cprim = 1$, outer scalar \(s\)]\label{app:prop:grsp}
Let $n \ge 2$ and $1 \le k \le n - 1$.  Then
the block family $\mathcal{B}'_{\GrSp(2k,\mathbb{R}^{2n})}$ with outer scalar
gate $s\in\mathbb{R}$,
\[
  g(x) = x + s\cdot A \cdot \ReLU(B x + b),
  \qquad A, B \in \GrSp(2k, \mathbb{R}^{2n}),\ b \in \mathbb{R}^{2n},
\]
satisfies \emph{approximate} RIPR
(Corollary~\ref{cor:approx-ripr}) with at most one residual block per primitive ($\cprim = 1$),
and the corresponding ResNets with unconstrained readout are therefore scalar-output $L^p(K)$-dense on every compact
$K\subseteq \mathbb{R}^{2n}$, $1\le p<\infty$.
\end{proposition}

\begin{proof}
Concretely, writing the active row coefficient as $a=\alpha-1$, the
live update on register $i$ below is
$x_i + s\cdot\ReLU((\alpha-1)x_i + \varepsilon\, x_j + \beta)$, an
approximate P3 with $|\varepsilon|$-dependent error
on $T_{r-1}$, with $\varepsilon\ne0$ chosen after $T_{r-1}$ has been formed
to meet the prescribed tolerance;
the coefficient $\gamma$ is realized by setting $s=\gamma$.

For P3, choose \(A\in\GrSp\) with \(Ae_i=e_i\).  The
\(4\times4\) involution block
\[
  \begin{pmatrix}
  a&\varepsilon&0&0\\ (1-a^2)/\varepsilon&-a&0&0\\
  0&0&a&(1-a^2)/\varepsilon\\0&0&\varepsilon&-a
  \end{pmatrix}
\]
has the form \(\operatorname{diag}(C,C^{-\tp})\), where
\[
  C=\begin{pmatrix}a&\varepsilon\\ (1-a^2)/\varepsilon&-a\end{pmatrix},
  \qquad C^2=I_2.
\]
Thus the block is symplectic and involutive; its trace is zero, so
replacing one positive and one negative symplectic pair preserves the
prescribed trace.  Embedded on a pair of symplectic coordinate pairs,
this block gives \(B\in\GrSp\) with active row
\((Bx)_i=a x_i+\varepsilon x_j\).
Once \(\varepsilon\) is fixed, sufficiently negative biases on \(T_{r-1}\) set every ReLU component except \(i\) to zero, and
setting \(s=\gamma\) gives
\[
  g(x)_i=x_i+\gamma\ReLU(a x_i+\varepsilon x_j+\beta),\qquad
  g(x)_m=x_m\ (m\ne i).
\]
Choosing \(|\gamma\varepsilon|\sup_{T_{r-1}}|x_j|\le\eta_r\) gives the
live-coordinate error required by Corollary~\ref{cor:approx-ripr}.

For P4, use signed swaps between non-partner symplectic coordinate pairs:
on \(\{e_p,e_q,e_{\hat p},e_{\hat q}\}\), swap \(e_p,e_q\) and swap
their partners with the sign preserving the symplectic form, extending
by \(\pm I\) on the remaining pairs to keep trace \(4k-2n\).  If
\(j\ne\hat i\), take \(B\) with row \(i\) equal to \(e_j^\tp\) and \(A\) with
\(Ae_i=e_i\); if \(j=\hat i\), route through a coordinate \(r\) in a disjoint symplectic pair, with
\(B\) reading \(x_j\) into row \(r\) and \(A e_r=e_i\).  Sufficiently negative
biases leave only the active ReLU coordinate, so the block realizes
\(g(x)_i=x_i+\ReLU(x_j)\), which is P4 when the source coordinate is nonnegative.
The approximate-RIPR corollary completes the proof.
\end{proof}

\begin{remark}[$\GrSp$ and CAFC routes]\label{app:rem:grsp-op}
One-block CAFC fails for \(\GrSp\): \(X^\tp JX=J\) and
\(X^2=I\) imply \(JX\) is skew, hence every column and row has a forced
zero in its partner coordinate.  The macro-CAFC construction below realizes arbitrary folds through
transvections and conjugation.
\end{remark}

\begin{theorem}[$\GrSp$ exact macro-CAFC folds]
\label{app:thm:grsp-macro-op}
Let \(d=2n\ge4\) and \(1\le k\le n-1\).  For every rank-one ReLU fold
\[
  \mathcal F(x)=x+c\,w\,\ReLU(u^\tp x+\beta)
\]
and every nonempty compact set \(K\subseteq \mathbb R^d\), there is a
finite \(\GrSp(2k,2n)\)-weighted block program \(P\) using only
outer scalar gates such that
\[
  P(x)=\mathcal F(x)\qquad\text{for every } x\in K.
\]
If \(c\ne0\) and \(u,w\ne0\), the program uses \(4N+1\) residual blocks, where
\(N=O(d^2)\) is the transvection length of one chosen \(SL(d,\mathbb R)\)
normalizing matrix constructed in the proof.  If \(u=0\), the translation case uses at most \(2d\)
residual blocks.
\end{theorem}

\begin{proof}
Use two types of matrices.  Diagonal selectors
\(\operatorname{diag}(\epsilon_1,\ldots,\epsilon_n,\epsilon_1,\ldots,\epsilon_n)\)
with exactly \(k\) positive symplectic pairs lie in \(\GrSp\) and provide
rows \(\pm e_q^\tp\).  Signed swaps of two non-partner symplectic pairs
also lie in \(\GrSp\), preserve the trace \(4k-2n\), and can write a
chosen coordinate into another.  These matrices give the same two-block
transvection identity as in the proof of Theorem~\ref{app:thm:diii-macro-op}: choose \(A,B\) with
\(Ae_r=e_p\) and \(e_r^\tp B=e_q^\tp\), choose two active biases $\gamma_1,\gamma_2$ above
\(\sup_K|x_q|\), choose \(s_1,s_2\) with
\[
  s_1+s_2=a,\qquad s_1\gamma_1+s_2\gamma_2=0,
\]
and choose sufficiently negative biases for inactive rows on the compact sets before the first and
second block.  The composition is exactly \(x\mapsto x+a x_qe_p\).
Thus any \(SL(d)\) map is realized on compact sets with \(O(d^2)\)
blocks, using only outer scalar gates.

Each canonical fold is realized by one block: diagonal selectors realize
\(y\mapsto y+C e_1\ReLU(\pm y_1+\theta)\), and a signed swap plus a
selector realizes \(y\mapsto y+C e_1\ReLU(y_2+\theta)\).  If
\(u^\tp w\ne0\), choose \(L\in SL(d)\) with
\(Lw=e_1\) and \(L^{-\tp}u=(u^\tp w)e_1\); if \(u^\tp w=0\), choose
\(Lw=e_1\) and \(L^{-\tp}u=e_2\).  Realize \(L\), the corresponding
canonical fold, and \(L^{-1}\) on the successive compact sets.  The
result is the desired fold.  The \(u=0\) case is a translation and is
handled coordinatewise by the same two-block identity with the
\(x_q\)-coefficient cancelled.  The nonzero fold costs \(4N+1\) blocks
with \(N=O(d^2)\).
\end{proof}

\begin{corollary}[Macro-CAFC for $\SOGr(d)$ and $\GrSp$]\label{cor:macro-op-diii-grsp}
The macro-CAFC hypothesis of Theorem~\ref{app:thm:macro-op} holds for
\(\SOGr(d)\) when \(d=2n\ge4\), and it holds for
\(\GrSp(2k,2n)\) when \(n\ge2\) and \(1\le k\le n-1\).
In both cases the construction uses only outer scalar gates.  Consequently,
the scalar-output CAFC proof gives \(L^p(K)\)-universality, for every
\(p\in[1,\infty)\), with the fixed terminal readout \(x\mapsto e_1^\tp x\) and
\(O(d^2)\) manifold-weighted blocks per ideal fold for both families.
\end{corollary}

\begin{proof}
The constructions in Theorems~\ref{app:thm:diii-macro-op} and~\ref{app:thm:grsp-macro-op}
realize every rank-one fold required by
Definition~\ref{app:def:macro-op-fold} on every compact set,
for $\SOGr(d)$ and $\GrSp$ respectively.  Applying
Theorem~\ref{app:thm:macro-op} to each gives the scalar-output
$L^p(K)$ conclusion.
\end{proof}

\subsubsection{Lagrangian Grassmannian}\label{app:lgr}

We use the realified compact model
\[
  M(P,Q)=\begin{pmatrix}P&-Q\\ Q&P\end{pmatrix},\qquad
  P,Q=P^\tp,Q^\tp,\quad P^2+Q^2=I,\quad PQ=QP ,
\]
for $\LGr(2n)\cong \U(n)/\O(n)$.  Its elements are
orthogonal and $I_{2n}\in\LGr$.

\begin{proposition}[Lagrangian Grassmannian, $\cprim =
1$]\label{app:prop:lgr}
$\LGr(2n)$-weighted ResNets with scalar gates
$s,t\in\mathbb{R}$ and unconstrained readout are
$L^p(K)$-dense on every compact $K\subseteq \mathbb{R}^{2n}$,
$1\le p<\infty$, with $\cprim=1$.
\end{proposition}

\begin{proof}
For P3, take $A=B=I_{2n}\in\LGr$.  Sufficiently negative biases on all
inactive coordinates give
$g(x)_i=x_i+s\ReLU(t x_i+b_i)$ and $g(x)_m=x_m$ for $m\ne i$; setting
$s=\gamma$, $t=a$, $b_i=\beta$ realizes
$x_i\mapsto x_i+\gamma\ReLU(a x_i+\beta)$ exactly.

For P4, take $B=I_{2n}$, choose sufficiently negative biases for all coordinates except $j$,
and choose $A\in\LGr$ with $Ae_j=e_i$.  Such $A$ is
given by the following realification witnesses, with $u_a$ the $a$-th standard
basis vector of $\mathbb R^n$, $E_a=u_a u_a^\tp$, $T_{ab}=u_a u_b^\tp+u_b u_a^\tp$, and
$P_{ab}$ the transposition matrix:
\[
\begin{array}{c|c}
(i,j) & (P,Q)\\
\hline
(a,b),\ (n+a,n+b),\ a\ne b & (P_{ab},0)\\
(a,n+b),\ a\ne b & (I-E_a-E_b,-T_{ab})\\
(n+a,b),\ a\ne b & (I-E_a-E_b,T_{ab})\\
(a,n+a) & (I-E_a,-E_a)\\
(n+a,a) & (I-E_a,E_a).
\end{array}
\]
Each row satisfies $P^2+Q^2=I$ and $PQ=QP=0$, and direct substitution
shows $M(P,Q)e_j=e_i$.  Therefore
$g(x)_i=x_i+\ReLU(x_j)$ and all registers outside $\{i,j\}$ are fixed,
which verifies P4.
\end{proof}

\begin{lemma}[Symmetric-unitary column completion]
\label{app:lem:lgr-symmetric-unitary-completion}
For every unit $z\in\mathbb{C}^n$ there exists a symmetric unitary
$U_z\in\mathbb{C}^{n\times n}$ with $U_z e_1=z$.
\end{lemma}

\begin{proof}
For $n=1$ take $U_z=[z]$.  For $n\ge2$, write
$z=(z_1,z_{\rm tail})$, $r=\|z_{\rm tail}\|_2$.  If $r=0$, use
$\mathrm{diag}(z_1,1,\ldots,1)$.  If $r>0$, choose
$P\in \U(n-1)$ with $P e_1=z_{\rm tail}/r$, set $Q=\mathrm{diag}(1,P)$,
and define
\[
S_0=\begin{pmatrix}z_1&r&0\\ r&-\overline{z_1}&0\\0&0&I_{n-2}\end{pmatrix}.
\]
The leading block is symmetric unitary because $|z_1|^2+r^2=1$ and
the two columns are orthogonal.  Then $U_z=Q S_0 Q^\tp$ is symmetric
unitary and maps $e_1$ to $z$.
\end{proof}

\begin{proposition}[$\LGr$ satisfies the CAFC-fold condition]\label{app:prop:lgr-op}
In the realified compact $\U(n)/\O(n)$ model, $\LGr$ realizes every
rank-one fold $x\mapsto x+c\,w\,\ReLU(u^\tp x+\beta)$ with nonzero
$u,w\in\mathbb{R}^{2n}$ and $c,\beta\in\mathbb{R}$ on every compact
$K\subseteq \mathbb{R}^{2n}$, using one $\LGr$-weighted block and the outer
scalar gate $s$ only.
\end{proposition}

\begin{proof}
Normalize $\hat w=w/\|w\|$, $\hat u=u/\|u\|$ and write
$\hat w=(p,q)$, $\hat u=(r,s')$ in the
$\mathbb{R}^n\times\mathbb{R}^n$ split.  By
Lemma~\ref{app:lem:lgr-symmetric-unitary-completion}, choose symmetric
unitaries whose realifications $A,B\in\LGr$ satisfy
$Ae_1=\hat w$ and $\mathrm{row}_1(B)=\hat u^\tp$.  Bias every
inactive preactivation below zero on $K$, set
$b_1=\beta/\|u\|$ and $s=c\|w\|\|u\|$, and use ReLU homogeneity.
\end{proof}

\begin{corollary}[$\LGr$ via CAFC-fold and the CAFC theorem]
\label{app:cor:lgr-op-route}
For any totally-nonzero orthonormal basis with
$w_{2n}=\mathbf{1}/\sqrt{2n}$, Proposition~\ref{app:prop:lgr-op}
verifies both fold families in Definition~\ref{app:def:op-fold}.  Hence
Theorem~\ref{app:thm:op} gives $L^p(K)$-density, for every
$p\in[1,\infty)$, for $\LGr$-weighted ResNets with the outer scalar
gate $s$ only and the fixed terminal readout $x\mapsto e_1^\tp x$.
\end{corollary}

\begin{remark}[Convention scope]\label{app:rem:lgr-op-scope}
The CAFC proof uses the compact realified $\U(n)/\O(n)$ model of $\LGr$.
\end{remark}

\subsection{Single-block separation: the Grassmann P3 realization needs $t$}\label{app:separation}

The two constructions can use different scalar gates on the same manifold.  On $\Gr(k,d)$, the single-block P3
realization needs the inner scalar gate $t$
(Proposition~\ref{prop:t-necessary}), whereas the CAFC route does not
(Theorem~\ref{thm:d2-gatefree}).

\begin{proposition}[Inner scalar gate $t$ necessary for the single-block P3 realization on $\Gr(k, d)$]\label{prop:t-necessary}
Fix $0<k<d$, a compact $K\subseteq \mathbb{R}^d$ with nonempty interior,
and a register coordinate $i$.  Let $a<0$ and $\beta\in\mathbb{R}$, and assume the
P3 hinge is nontrivial on $K$, i.e.,
$\Omega\coloneqq \{x\in\mathrm{int}\,K : a x_i + \beta > 0\}\ne\varnothing$.
Then there are no $A,B\in\Gr(k,d)$, $b\in\mathbb{R}^d$,
$s\in\mathbb{R}$ such that the \emph{single} block with inner scalar gate
fixed to $t=1$, $g(x)=x+s\cdot A\cdot\ReLU(Bx+b)$, realizes the
register-isolated negative-slope hinge $g(x)_i = x_i + \ReLU(ax_i+\beta)$,
$g(x)_m=x_m$ ($m\ne i$) on $K$.  Hence a trainable inner scalar gate $t$
is necessary for the single-block P3 realization on $\Gr(k,d)$.
\end{proposition}

The PSD constraint on rank-$k$ projectors forces the diagonal entry
$(B)_{ii}$ to be nonnegative. With $t$ fixed to $1$, the $i$-th
preactivation has nonnegative slope in $x_i$, and the negative-slope hinge
is unreachable in a single block.

\begin{theorem}[Grassmann fold-and-cut without inner gate]\label{thm:d2-gatefree}
Let $d\ge 2$, $1\le k\le d-1$, and let
$K\subseteq \mathbb{R}^d$ be compact.  Consider residual blocks
\[
  g_m(x)
  = x + s_m A_m \ReLU(B_m x+b_m),
  \qquad
  A_m,B_m\in\Gr(k,d),\quad s_m\in\mathbb{R},
  \quad b_m\in\mathbb{R}^d,
\]
with the inner scalar gate fixed to $t_m=1$ and the
fixed terminal readout $e_1^\tp$.
Then the scalar-output class $\{x\mapsto e_1^\tp(g_{\ell-1}\circ\cdots\circ g_1)(x) : \ell-1\in\mathbb{N}\}$ is dense in $L^p(K)$ for
every $p\in[1,\infty)$.
\end{theorem}

\begin{proof}[Proof of Proposition~\ref{prop:t-necessary}]
Suppose for contradiction such a block exists, and write
\[
  \varphi(x) \coloneqq  \ReLU(a x_i + \beta), \quad
  y(x) \coloneqq  \ReLU(B x + b), \quad
  \Delta(x) \coloneqq  g(x) - x = s A y(x).
\]

\emph{Step 1 (exact register isolation).}
The hypotheses give $\Delta(x) = \varphi(x) e_i$ for all $x \in K$.
Since $\Omega \ne \emptyset$, choose $x^0 \in \Omega$; then
$\varphi(x^0) > 0$, so $\Delta(x^0) = \varphi(x^0) e_i$ is a nonzero vector in
$\mathrm{range}(A)$.  Hence $e_i \in \mathrm{range}(A)$.

\emph{Step 2 (write-side projector fixes $e_i$).}
Because $A \in \Gr(k, d)$, $A = A^\tp = A^2$ is the orthogonal
projector onto $\mathrm{range}(A)$.  Since $e_i \in \mathrm{range}(A)$,
$A e_i = e_i$, and by symmetry $e_i^\tp A = e_i^\tp$.  Consequently
for every $z \in \mathbb{R}^d$:
$(A z)_i = e_i^\tp A z = e_i^\tp z = z_i$.

\emph{Step 3 (reduction to the $i$-th read coordinate).}
Taking the $i$-th component of $\Delta(x) = s A y(x)$ and using
Step 2:
\[
  \varphi(x) = \Delta_i(x) = s \, y_i(x)
       = s \ReLU(e_i^\tp B x + b_i)
  \quad \text{for every } x \in K.
\]
Since $\varphi > 0$ on $\Omega$ and $\ReLU \ge 0$, we have $s > 0$.  On
$\Omega$ the $i$-th preactivation is positive and the $\ReLU$ is
linear, giving
$s (e_i^\tp B x + b_i) = a x_i + \beta$ for all $x \in \Omega$.
Equality of affine functions on a nonempty open subset of
$\mathbb{R}^d$ implies equality of coefficients; in particular,
$s B_{ii} = a$.  Since $s > 0$ and $a < 0$, $B_{ii} < 0$.

\emph{Step 4 (Grassmann PSD obstruction).}
But $B \in \Gr(k, d)$ is an orthogonal projector
($B = B^\tp = B^2$), so
\[
  B_{ii}
  = e_i^\tp B e_i
  = e_i^\tp B^2 e_i
  = \|B e_i\|^2
  \ge 0,
\]
contradicting $B_{ii} < 0$.
\end{proof}

\subsubsection*{Proof of Theorem~\ref{thm:d2-gatefree} (Grassmann fold-and-cut)}

\begin{proof}
We show that $\mathcal{B}'_{\Gr(k,d)}$ satisfies the CAFC-fold
condition for $d \ge 2$, $k \in \{1, \ldots, d - 1\}$, on every
compact $K \subseteq \mathbb{R}^d$, and then apply
Theorem~\ref{app:thm:op}.

Set $w_d = \mathbf{1} / \sqrt{d}$ (unit vector with all entries
positive) and complete it to a totally-nonzero orthonormal basis
$\{w_1, \ldots, w_{d-1}, w_d\}$.  The set of orthonormal completions
with some zero entry is a proper algebraic subvariety of the space of compatible orthogonal frames and hence has
Haar measure zero, so
totally-nonzero completions exist.  Take $\mathcal D$ to be the unit
sphere of $w_d^\perp$; the basis and $\mathcal D$ do not depend on any
compact set.  It suffices to verify the two fold families:
writing along $w_i$ ($i < d$) while reading along $v = w_d$, and writing along $w_d$ while reading along
any unit $v \in w_d^\perp$.  Fix one requested pair $(w_i, v)$, with $i=d$ in
the second family, and a compact $K$.

\emph{Step 1 (surviving index with $\nu > 0$).}
By the totally-nonzero property, $(w_i)_j \ne 0$ for all $j$.  If
$v = w_d$, every $v_j = (w_d)_j > 0$ so any $j$ works.  If
$v \in w_d^\perp$ and $v \ne 0$, then $\sum_j v_j (w_d)_j = 0$ with
all $(w_d)_j > 0$, so $v$ has at least one positive standard-basis
coordinate; pick such $j$, giving $\nu = v_j / \|v\|^2 > 0$.

\emph{Step 2 (write projector).}
Set $A = w_i w_i^\tp \in \Gr(1, d)$; then
$A e_j = (w_i)_j \cdot w_i$.

\emph{Step 3 (read projector).}
Set $B = v v^\tp / \|v\|^2 \in \Gr(1, d)$; then
$\mathrm{row}_j(B) = v_j \cdot v^\tp / \|v\|^2$ is proportional
to $v^\tp$ with coefficient $\nu = v_j / \|v\|^2 \ne 0$.

\emph{Step 4 (sufficiently negative biases).}
For $m \ne j$, the preactivation
$(B x)_m = \|v\|^{-2} v_m (v^\tp x)$ satisfies
$|(B x)_m| \le \|v\|^{-2} \|v\|^2 \sup_K \|x\| = \sup_K \|x\|$ by
Cauchy--Schwarz.  Choose $b_m < -(\sup_K \|x\| + 1)$ so that
$(B x + b)_m < 0$ on $K$, hence
$\ReLU((B x + b)_m) = 0$.  Only the $j$-th component survives.

\emph{Step 5 (assembly).}
Since $\operatorname{sgn}(\nu)=+1$, the $\Gr(k,d)$-weighted block
$g(x) = x + s A \ReLU(B x + b)$ realizes
\[
  g(x)
  = x + c \cdot w_i \cdot \ReLU(v^\tp x + \beta)
\]
with $c = s \cdot (w_i)_j \cdot v_j / \|v\|^2$ and
$\beta = b_j \|v\|^2 / v_j$.  The map $(s, b_j) \mapsto (c, \beta)$
is bijective.

\emph{Step 6 (rank-$k$ embedding).}
For $k \ge 2$ given $w_i$ and $v$, build rank-$k$ projectors by
padding:
$\tilde A = w_i w_i^\tp + \sum_{m=2}^k q_m q_m^\tp \in \Gr(k, d)$
with $q_m \perp w_i$, $(q_m)_j = 0$ (possible since
$w_i^\perp \cap e_j^\perp$ has dimension $d - 2 \ge k - 1$ when
$k \le d - 1$); the padding contributes nothing to column $j$,
so $\tilde A e_j = (w_i)_j \, w_i$ as before.  Similarly pad
$\tilde B = v v^\tp / \|v\|^2 + \sum_{m=2}^k r_m r_m^\tp$ with
$r_m \perp v$, $r_m \perp e_j$; orthogonality $r_m \perp v$ ensures
$\tilde B$ is a valid orthogonal projector
($\tilde B^2 = \tilde B^\tp = \tilde B$), and
$r_m \perp e_j$ ensures that
$\mathrm{row}_j(\tilde B) = v_j v^\tp / \|v\|^2$ is unchanged.
The same choice of sufficiently negative biases applies to the extra coordinates.

The CAFC-fold condition (Definition~\ref{app:def:op-fold}) is therefore
satisfied for $\mathcal{B}'_{\Gr(k,d)}$, $d\ge 2$, $1\le k\le d-1$.  Applying
Theorem~\ref{app:thm:op} yields scalar-output $L^p(K)$-density, for
every $p\in[1,\infty)$, of $\Gr(k,d)$-weighted ResNets with outer
scalar gate $s$ only, with the
fixed terminal readout $x\mapsto e_1^\tp x$.
\end{proof}

\section{Experimental details}\label{app:expt}

\paragraph{Scope of finite-scale studies.}\label{appsub:scope}
The CIFAR-10 and nanoGPT studies in this appendix examine
regularization and optimization behavior in related constrained
models, complementing the controlled synthetic diagnostic in
\S\ref{sec:experiments}.  Tables report sample
mean$\pm$sample standard deviation over the seeds shown.

\paragraph{Compute resources.}
All training experiments used single-node SLURM jobs.  The synthetic
Lipschitz-separation job arrays (\S\ref{appsub:synth}) used up to four scheduler-assigned GPUs,
16 CPU cores, and 12--16 GB host memory; the main T1--T7 arrays used
2-hour allocations, while the scalar gate initialization sweep and intervention/factorial
diagnostics used 20--30 minute allocations.  The direct CAFC
construction diagnostic is a CPU-only deterministic NumPy grid
evaluation with no training.  The S1q augmented-width unit diagnostic used CPU-local
PyTorch runs, $5{,}000$ iterations, batch size $256$, and about
2--3 minutes per primary seed.  The CIFAR-10 C-series
used one GPU per condition/seed, 4 CPU cores, 16 GB host memory, and
6--12 hour allocations; primary arrays used H100/H200 GPUs, with A100
allowed in later completion runs.  nanoGPT resources are reported in
\S\ref{appsub:nanogpt-setup}.

\phantomsection
\subsection{CIFAR-10 setup (C-series, $400$ epochs)}\label{appsub:cifar-setup}

We used an $8$-layer constant-width ReLU MLP at width $512$, with dropout $0.05$,
biases enabled, and no residual skip connections.  The C-series
therefore tests finite-budget regularization effects of hidden
square-weight constraints.
We trained the MLP on the standard CIFAR-10 split~\cite{Krizhevsky2009CIFAR}
($50{,}000$ training images,
$10{,}000$ test images, per-channel mean/std normalization, with
RandomCrop$(32, \mathrm{padding}{=}4)$ and random horizontal flip
augmentation). Training ran for $400$ epochs with AdamW, batch size $256$,
base learning rate $10^{-3}$, a cosine schedule with $5$-epoch linear
warmup, and gradient clipping $1.0$. Weight decay was $0$ on the hidden
square weights and $5{\cdot}10^{-4}$ on the rectangular input/output
projections. The rank target was $r = 160$ ($31\%$ of $512$). C0--C12 use
seeds $\{11,31,42,91,137\}$ where the condition completed; C13 uses
all compatible completed seeds $\{7,11,31,42,91,123,137\}$.

\phantomsection
\subsection{CIFAR-10 C-series main results}\label{appsub:cifar-cseries}

Table~\ref{tab:cifar-cseries} reports the C-series results.  All rows
use the same non-residual MLP and differ only in the rule applied to
each hidden $512\times512$ square weight after an optimizer step, or
in the factorization used to generate that weight.

\begin{table}[ht]
\caption{CIFAR-10 C-series, $400$ epochs.  Entries are
mean$\pm$sample SD over the indicated seeds; for symmetrized
$UV^\tp$ rows, Rank gives factor rank.  $^\dagger$C4 combines
three complete runs with the seed-$42$ partial trajectory
through epoch $372$; final means use the last available value for that
partial run.  C3 and C5 diverged after early best snapshots; C5's
terminal failure was eigendecomposition nonconvergence after loss
explosion.}
\label{tab:cifar-cseries}
\centering
\scriptsize
\setlength{\tabcolsep}{2.6pt}
\begin{tabular}{@{}lllccc@{}}
\toprule
Cond.\ & Form & Rank & $n$ &
Best test \% & Final test \% \\
\midrule
C0  & dense AdamW & full & $5$ & $58.60 \pm 0.33$ & $58.23 \pm 0.45$ \\
C1  & symmetrized dense & full & $4$ & $57.89 \pm 0.12$ & $57.50 \pm 0.16$ \\
C2  & polar factor $UV^\tp$ & full & $4$ & $61.58 \pm 0.44$ & $61.45 \pm 0.37$ \\
C3  & truncated SVD, free $\sigma_i$ & $160$ & diverged & -- & -- \\
C4  & partial isometry $U_rV_r^\tp$ & $160$ & $4^\dagger$ & $66.15 \pm 0.33$ & $66.04 \pm 0.28$ \\
C5  & sym.\ eigentrunc., free $\lambda_i$ & $160$ & diverged & -- & -- \\
C6  & projector $Q_rQ_r^\tp$ & $160$ & $5$ & $\mathbf{66.95 \pm 0.12}$ & $\mathbf{66.79 \pm 0.14}$ \\
C7  & sym.\ $UV^\tp$, lr $10^{-3}$ & factor $160$ & $5$ & $63.64 \pm 0.24$ & $63.41 \pm 0.32$ \\
C8  & sym.\ $UV^\tp$, lr $2{\cdot}10^{-3}$ & factor $160$ & $5$ & $63.39 \pm 0.39$ & $63.26 \pm 0.39$ \\
C9  & Stiefel $QQ^\tp$, lr $10^{-3}$ & $160$ & $5$ & $66.90 \pm 0.06$ & $66.68 \pm 0.15$ \\
C10 & Stiefel $QQ^\tp$, lr $2{\cdot}10^{-3}$ & $160$ & $5$ & $66.67 \pm 0.14$ & $66.54 \pm 0.16$ \\
C11 & sym.\ $UV^\tp$, lr $10^{-3}$ & factor $80$ & $4$ & $63.25 \pm 0.20$ & $63.06 \pm 0.32$ \\
C12 & sym.\ $UV^\tp$, lr $2{\cdot}10^{-3}$ & factor $80$ & $4$ & $63.59 \pm 0.33$ & $63.45 \pm 0.31$ \\
C13 & free $QQ^\tp$ (no projection) & $160$ & $7$ & $63.42 \pm 0.38$ & $63.28 \pm 0.34$ \\
\bottomrule
\end{tabular}
\end{table}

\paragraph{Observation.}
C4, C6, C9, and C10 form the top tier, showing that bounded
rank-$160$ hidden square weights are the stable high-performing
variants.  Comparing C7/C8 with C11/C12 shows that the symmetrized $UV^\tp$
controls do not gain from the larger $\rank(A)\le320$ ceiling, and
C13 drops by roughly $3.5$ percentage points relative to C9, isolating
the effect of enforcing $Q\in\V(160,512)$ rather than merely using a
$QQ^\tp$ factorization.
The C-series therefore supports the qualitative claim that the
projector constraint is the useful finite-budget inductive bias in
this MLP.

\subsection{Synthetic Lipschitz separation experiments}\label{appsub:synth}

\paragraph{Architecture and training.}
$8$-block residual stack at width $128$, rank fraction $r/d = 0.5$
(so $r = 64$).  \emph{Both} input and output projections are
constrained to $\V(k,d)$ so the nonexpansive obstruction applies
end-to-end pointwise, unlike the CIFAR-10 sweep, whose
rectangular input/output layers are unconstrained and can yield
functions that are not $1$-Lipschitz.  \textbf{T1--T7 protocol:} Adam (lr $10^{-3}$, cosine schedule, no warmup),
batch $1024$ fresh-sampled each epoch, $2{,}000$ epochs, three seeds
$\{42, 123, 7\}$.  \textbf{Scalar gate initialization sweep and intervention:} AdamW (same learning rate and batch size),
cosine schedule with $5\%$ linear warmup, with diagnostics
(per-block scalar gate gradient norms, $e_1$-directional Lipschitz,
constant-baseline and Lip-$1$-floor reference MSEs).  The
two protocols are otherwise identical.

\paragraph{Targets and Lipschitz floors.}
Lip-$2$ linear ($y = 2 x_1$); sawtooth $k = 4$ on $[0, 1]$, Lipschitz
constant $2k = 8$; Lip-$0.94$ sinusoid.  The floor calculation is
specific to these centered/scaled one-dimensional targets.  The
$L^2$-optimal $1$-Lipschitz fit reduces, after centering, to choosing
a slope $|\alpha| \le 1$ along the target's support, giving MSE
$(1 - 1/L)^2 \, \sigma_y^2$ where $L$ is the target's Lipschitz
constant and $\sigma_y^2 = \mathrm{Var}(y)$ on the support.  This is
not a floor formula for general Lip-$L$ targets; it relies on the
targets being one-dimensional and the fit class being $1$-Lipschitz
affine along the support.  For our targets:
\emph{Lip-$2$ linear}: $\sigma_y^2 = 1/3$, floor
$(1/2)^2 \cdot 1/3 = 1/12 \approx 0.083$; \emph{sawtooth $k = 4$}
($L = 8$): $\sigma_y^2 = 1/12$, floor
$(7/8)^2 \cdot 1/12 = 49/768 \approx 0.064$.  The constant-fit
baselines are $\sigma_y^2$ themselves ($1/3$ and $1/12$).

\paragraph{Conditions and results.}

\begin{table}[h]
\caption{Synthetic Lipschitz-separation results (default scalar gate initialization
$s_0 = 0.1$).  \textbf{prod.\ ub} is
$\prod_l (1 + |s_l|) \cdot \prod_l \|A_l\| \|B_l\|$;
\textbf{max layer} is the maximum per-layer operator norm and
verifies constraint enforcement (Grassmann rows pinned at $1.0001$,
the Stiefel-projection floor).  T1/T3 confirm the nonexpansive
obstruction: prod.\ ub binds at $1.0008$, MSE plateaus at the
constant or Lip-$1$ basin.  T4 is the only condition with structural
capacity that fails to fit; the diagnostic sweep below characterizes
the failure as an initialization-induced optimization gap.}
\label{tab:synth-detail}
\centering\scriptsize
\setlength{\tabcolsep}{3pt}
\begin{tabular}{@{}clllrrrl@{}}
\toprule
ID & Middle blocks & Target & MSE (mean$\pm$std, 3 seeds) & emp.\ Lip & prod.\ ub & max layer & Verdict \\
\midrule
T1 & Grass.\ comp.\ only & Lip-$2$ linear   & $0.135 \pm 0.006$ & $0.65$ & $1.0008$ & $1.0001$ & FAIL (predicted) \\
T2 & Grass.\ resid.+$s$  & Lip-$2$ linear   & $3{\cdot}10^{-4} \pm 5{\cdot}10^{-4}$ & $1.79$ & $4.0$ & $1.0001$ & SUCCEED \\
T3 & Grass.\ comp.\ only & sawtooth $k{=}4$ & $0.083 \pm 0.002$ & $0.017$ & $1.0008$ & $1.0001$ & FAIL (predicted) \\
T4 & Grass.\ resid.+$s$  & sawtooth $k{=}4$ & $0.081 \pm 0.002$ & $0.15$ & $2.68$ & $1.0001$ & FAIL (opt.\ gap) \\
T5 & Uncon.\ comp.\ only & sawtooth $k{=}4$ & $4{\cdot}10^{-4} \pm 1{\cdot}10^{-4}$ & $1.47$ & $9596$ & $3.25$ & SUCCEED (control) \\
T6 & Grass.\ comp.\ only & Lip-$0.94$ sin   & $0.0037 \pm 0.0006$ & $0.14$ & $1.0008$ & $1.0001$ & SUCCEED (sanity) \\
T7 & Uncon.\ resid.+$s$  & sawtooth $k{=}4$ & $3{\cdot}10^{-4} \pm 1{\cdot}10^{-4}$ & $1.41$ & $42090$ & $5.85$ & SUCCEED (control) \\
\bottomrule
\end{tabular}
\end{table}

\paragraph{Optimization gap and scalar gate initialization sweep.}
T4's failure is not an expressivity issue: an unconstrained-$Q$
control with the same architecture (T7) fits the Lip-$8$ target
with MSE $3{\cdot}10^{-4}$, and a Grassmann run with tuned initialization
($s_0 = 1.0$) recovers MSE $0.007$ (table below).  The default
$s_0 = 0.1$ leaves the scalar gates around $s \approx 0.13$ throughout
training, and the model plateaus at the nearly constant solution
(MSE $\approx 1/12$).  The product of layer Lipschitz bounds needed for the Lip-$8$ target
under uniform scalar gates is $(1 + s_0)^8 = 8 \Rightarrow
s_0 \ge L^{1/8} - 1 \approx 0.297$ for $L = 8$.  The
smallest tested initialization at which all three seeds leave the nearly constant solution is $\sim 3\times$ that:

\begin{center}\small
\begin{tabular}{@{}lrrrrl@{}}
\toprule
$s_0$ & MSE (mean$\pm$std, 3 seeds) & $e_1$-Lip & $s_{\mathrm{final}}$ & prod.\ ub & Regime \\
\midrule
$0.10$ (default) & $0.0810 \pm 0.002$ & $1.29$ & $0.13$ & $2.7$ & stuck (nearly constant) \\
$0.50$           & $0.0642 \pm 0.021$ & $5.49$ & $0.71$ & $87$ & stochastic transition (1/3 escape) \\
$0.75$           & $0.0280 \pm 0.004$ & $8.96$ & $1.02$ & $273$ & escape (3/3) \\
$1.00$           & $0.0071 \pm 0.007$ & $9.54$ & $1.19$ & $528$ & full success \\
$2.00$           & $0.0141 \pm 0.023$ & $9.77$ & $1.90$ & $5062$ & high-variance overshoot \\
\bottomrule
\end{tabular}

\smallskip
\footnotesize Diagnostic columns ($e_1$-Lip, $s_{\mathrm{final}}$,
prod.\ ub) report the seed-$42$ representative value at each
$s_0$; for $s_0 \in \{0.50, 0.75, 1.00, 2.00\}$ the per-seed
diagnostic values agree within $\pm 10\%$ except for $s_0 = 0.50$
(stochastic transition: $1/3$ seeds escape) where the seed-$42$
``stuck'' regime is reported.  Full per-seed diagnostics will be
released with the public code repository.
\end{center}

The transition between $s_0 = 0.5$ and $s_0 = 0.75$ is sharp: at
$s_0 = 0.5$, only $1/3$ seeds leave the nearly constant solution; at
$s_0 = 0.75$, $3/3$ do.  Diagnostic $1$D slices along $x_1$ show that
the failed seeds output an essentially flat function (amplitude
$\approx 0.15$, single monotone bump), whereas the escaped seeds
recover $\sim 7$ of $8$ sawtooth peaks (amplitude $\approx 1.02$,
$\sim 7$ sign changes).

\paragraph{Scalar gate intervention experiment.}
In a separate $9$-seed experiment, we train T4 from $s_0 = 0.1$ for
$1{,}000$ epochs (well past the MSE-$0.08$ plateau), then multiply
all scalar gate values by a factor of $2$, $5$ or $10$, reset Adam moments for the
scalar gate parameters, and continue training for another $1{,}000$ epochs.
All $9 / 9$ runs return to MSE $\approx 0.08$ within a few hundred
epochs.  At factor $10$, scalar gates stay at $s \approx 1.18$ (only
slightly below their rescaled values), $e_1$-Lip reaches $\sim 10$
(matching the Lip-$8$ target with overshoot), \emph{yet} final MSE
returns close to the constant-fit baseline.

A factorial reset experiment
(15 runs, varying which subset of $\{$scalar gates, $A, B$, input projection,
output projection, biases$\}$ is reset together) shows that
\emph{only} the full reset (everything except the trajectory) gives
partial escape (MSE $0.069$); no single-module reset suffices.
Within the tested gate rescaling and per-module reset interventions,
escape depends on the training path in the joint
$(Q_A, Q_B, b, s, A_{\mathrm{in}}, A_{\mathrm{out}})$ parameter
space rather than on any single component.  No post-hoc gate-only repair escapes within
these tested interventions, so initializing scalar gates correctly
remains necessary for trainability at this depth and target Lipschitz.

\subsection{Direct CAFC construction at width \texorpdfstring{$d=2$}{d=2}}\label{appsub:op-construction-demo}

To verify the CAFC construction numerically, we instantiate it
explicitly for $\Gr(1,2)$ at width~$d=2$, with no training.  Each
residual block uses rank-$1$ orthogonal projectors
$A=w_i w_i^\tp$, $B=w_j w_j^\tp\in\Gr(1,2)$ in the totally-nonzero
orthonormal basis $w_2=(\cos\theta,\sin\theta)$ (all-positive),
$w_1=(-\sin\theta,\cos\theta)$ at $\theta=\pi/3$;
the inner scalar gate is fixed to $t=1$ (the CAFC route uses
only the outer scalar gate $s$); the bias is set by
Lemma~\ref{app:lem:bias-kill} so a single
coordinate of $Bx+b$ survives ReLU on a compact ball.  We
approximate the target function $f(y)$ on $y\in[0,1]$ by
feeding $x_{\rm init}=(0,y)$ through $N$ such blocks and reading
$f(0) + w_1^\tp(\mathrm{state}-x_{\rm init})$.
This diagnostic readout subtracts the initial $w_1$-coordinate, so it
isolates the sum of the fold contributions; it is not the linear
readout of the theorems.
The construction realizes the canonical $N$-piece continuous piecewise-linear
interpolant of $f$ exactly, as a sum of $N$ ReLU ridges with
breakpoints at $y_k=k/N$.  We measure the $L^1$ error against the
ground truth $f$ on an $8192$-point grid for two targets:

\begin{itemize}
\setlength{\itemsep}{1pt}\setlength{\parskip}{0pt}\setlength{\topsep}{2pt}
\item \textbf{Smooth} ($C^\infty$): two-scale
       $f(y)=0.5+0.15\sin(2\pi y)+0.10\sin(10\pi y)$ on $[0,1]$.
\item \textbf{BV staircase}: a $7$-jump piecewise-constant function
       with non-dyadic jump locations $y_j\in\{0.11, 0.23, 0.34, 0.47,
       0.58, 0.71, 0.83\}$ and mixed-sign amplitudes
       $\{+.20, -.15, +.30, -.25, +.20, -.20, +.10\}$
       (total variation $\mathrm{TV}(f)=1.40$).  The non-dyadic locations deliberately
       avoid alignment with the uniform $1/N$ grid for the $N$ used
       below.
\end{itemize}

\begin{figure}[ht]
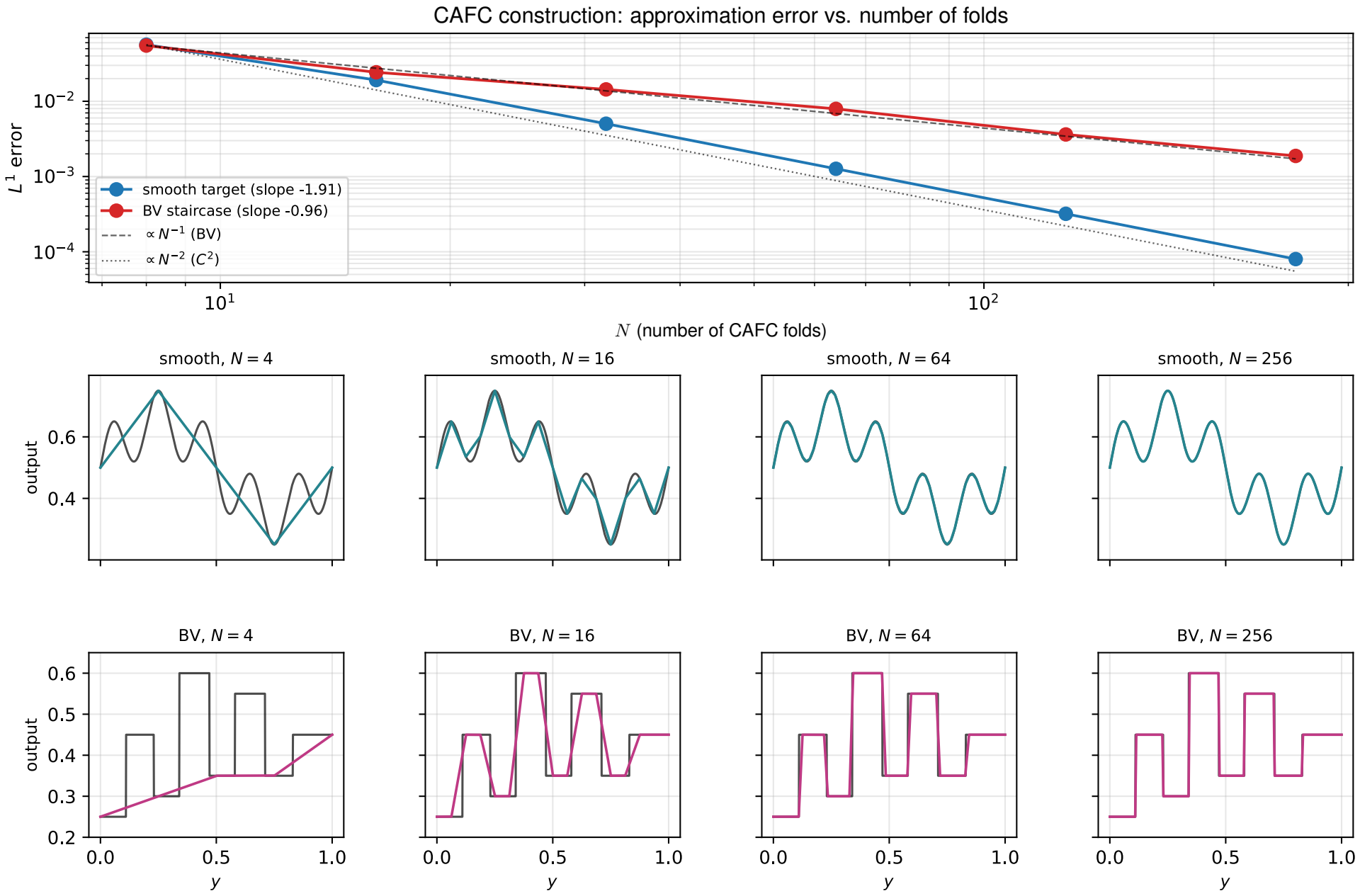

\centering
\resizebox{0.92\linewidth}{!}{%
%
}

\caption{Direct CAFC construction for $\Gr(1,2)$ at
width $d=2$ (no training, univariate read-direction slice).
\textbf{Top row:} $L^1$ error vs the number of residual blocks $N$ on a log-log scale,
with reference slopes $-1$ (BV) and $-2$ ($C^2$).  The staircase and
the smooth two-scale $\sin$ target show the univariate piecewise-linear
interpolation rates $N^{-1}$ and $N^{-2}$ (rate fit on $N\ge 8$ to
exclude Nyquist undersampling of the $5\times$ harmonic).
\textbf{Middle row:} smooth-target approximant (viridis) at
$N\in\{4,16,64,256\}$ overlaid on the target (black);
\textbf{bottom row:} BV staircase approximant (plasma) at the
same $N$ values.  Per-$N$ panels visualize the convergence:
$N=4$ undersamples both targets (smooth: $5\times$ harmonic
aliased; BV: misses most jumps), $N=16$ resolves both, and
at $N\ge 64$ the approximants overlay the target essentially exactly.}
\label{fig:op-rate}
\end{figure}

Figure~\ref{fig:op-rate} plots the empirical $L^1$ error vs the number of residual blocks
$N\in\{8,16,32,64,128,256\}$.  Linear log-log fits give slopes
$-1.915$ for the smooth target and $-0.956$ for the BV staircase
(neither exactly matches the asymptotic $-2$ / $-1$: the smooth
target's $5\times$ harmonic introduces finite-$N$ Nyquist effects below
$N\sim 16$, and non-dyadic jump locations in the BV target
introduce finite-$N$ misalignment with the grid).

The approximant panels show $N\in\{4,16,64,256\}$ (log-spaced across
this range; $N=4$ exposes the smooth-target Nyquist
undersampling); the rate fit excludes $N=4$.  The two slopes agree
with the standard rates of univariate piecewise-linear interpolation:
order $N^{-1}$ in $L^1$ for a function with finitely many jumps and
order $N^{-2}$ for a $C^2$ function.

We verify that
every $A,B$ matrix is a rank-$1$ orthogonal projector
($P=P^\tp$, $P^2=P$, $\tr P=1$), confirming that the network
uses $\Gr(1,2)$-weighted blocks throughout.

\phantomsection
\subsection{nanoGPT-scale setup}\label{appsub:nanogpt-setup}

\paragraph{Scope.}
The nanoGPT-scale tables below are small finite-scale
studies of constraint behavior at GPT-2 scale.
Per-layer constraint costs are modest, and we report
regularization observations specific to each constraint site.

\paragraph{Model.}
$d_{\mathrm{model}} = 384$, $n_{\mathrm{layer}} = 6$,
$n_{\mathrm{head}} = 2$, sequence length $512$, vocabulary
$50{,}304$ (GPT-2 byte-pair encoding tokenizer).  Standard nanoGPT initialization
($\mathcal{N}(0, 0.02)$ on $\mathrm{Linear}$/$\mathrm{Embedding}$
weights, zero biases, residual scaling $1/\sqrt{2 n_{\mathrm{layer}}}$
on $c_{\mathrm{proj}}$ and $A_O$).  Weight tying:
$\mathrm{lm\_head.weight} = \mathrm{tok\_emb.weight}$.

\paragraph{Training.}
AdamW, learning rate $6\times 10^{-4}$ peak with cosine decay to
$6\times 10^{-5}$ over $20{,}000$ iterations.  Warmup $2{,}000$
iterations, weight decay $0.1$, gradient clipping $1.0$.  Batch size
$32$, gradient accumulation $8$, effective batch $256$.  The
convergence and $UV^\tp$ control panel uses seeds $\{42,123\}$;
the low-rank panels use seeds $\{42,123,7,1234\}$.  bfloat16
forward/backward, fp32 master.

\paragraph{Polar projection.}
Constrained Stiefel factors $Q_Q^j, Q_K^j$ (and MLP $Q_n^A, Q_n^B$)
are polar-projected onto $\V(k,d)$ after each AdamW step.  The
projection uses fp$32$ SVD with TF$32$ disabled.  Observed
$\|Q^\tp Q - I\|_\infty$ stays at $6$--$10\!\cdot\!10^{-5}$ for
the nanoGPT-scale $d = 384, 386$ matrices at $k = 128, 192$ (the
fp$32$ polar floor for these shapes).  The low-rank panels use the
same projection pipeline.  The synthetic augmented-width test
(\S\ref{appsub:s1q}) uses fp$64$ polar with floor
$\sim\!10^{-7}$.

\paragraph{Scalar gate initialization.}
Following the initialization sweep in the synthetic augmented-width test
(\S\ref{appsub:s1q}), we initialize
the outer scalar gate $s_0 = 0.1$ and inner scalar gate $t_0 = 1.0$
for all manifold-weighted residual blocks replacing the MLP sublayer.  Lowering
$s_0$ from $1.0$ to $0.1$ reduces the
per-block residual update magnitude by a factor of $10$ and prevents the
large initial losses observed at large $k$ in the synthetic test
(a reduction in initial loss by a factor of $\sim\!5\!\cdot\!10^5$ at
$k = 4$).  All reported $20{,}000$-iteration
nanoGPT panels use this initialization.

\paragraph{Data.}
We preprocessed OpenWebText~\cite{GokaslanCohen2019OpenWebText} with the
standard nanoGPT data pipeline~\cite{Karpathy2022NanoGPT}.
Validation cross-entropy is reported every $500$ iterations on $100$
held-out batches; Tables~\ref{tab:provenance}
and~\ref{tab:nanogpt-lowrank} use the final $20{,}000$-iteration
evaluation.

\paragraph{Hardware and wallclock.}
We used H100 / H200 / A100 GPUs, according to scheduler availability.
$20{,}000$-iteration arrays use $12$-hour SLURM allocations; the
$10$-run $d_{\mathrm{model}}=384$ convergence panel completed in
about $9.5$ hours wallclock.  Constrained-MLP conditions add
$\sim 5\%$ wallclock overhead for the per-step polar projection
(fp32 SVD on $d\times k$ matrices, no TF32).

\subsection*{nanoGPT-scale results}

Table~\ref{tab:provenance} lists the nanoGPT-scale conditions cited
from the main text.  All rows use the setup above, and tables report
sample mean $\pm$ sample standard deviation across seeds.  ID suffixes
follow the architecture legend: \emph{q} is projected Stiefel
$QQ^\tp$, \emph{u} is free $QQ^\tp$, and \emph{lr} is free $UV^\tp$.

\begin{table}[h]
\caption{Compact $20{,}000$-iteration nanoGPT convergence/control
panel.  Validation cross-entropy is mean$\pm$sample SD across seeds
$\{42,123\}$; lower is better.  Projected Stiefel rows are at the
fp$32$ polar floor.
IDs follow the architecture legend above.}
\label{tab:provenance}
\centering
\scriptsize\setlength{\tabcolsep}{2.5pt}\renewcommand{\arraystretch}{1.1}
\begin{tabular}{@{}llrccc@{}}
\toprule
ID & Configuration & $k$ & $n$ & Val CE @$20$K & Stiefel viol \\
\midrule
B0    & dense baseline             & --  & $2$ & $3.6831\pm0.0079$ & -- \\
G1q   & Q/K Stiefel $QQ^\tp$       & 128 & $2$ & $3.7098\pm0.0024$ & $7.7\cdot10^{-5}$ \\
G1u   & Q/K free $QQ^\tp$          & 128 & $2$ & $3.6985\pm0.0034$ & -- \\
G1lr  & Q/K free $UV^\tp$          & 128 & $2$ & $3.6962\pm0.0129$ & -- \\
G6A   & block-Grassmann GELU MLP   & 128 & $2$ & $3.8377\pm0.0249$ & $6.2\cdot10^{-5}$ \\
G6Au  & free $QQ^\tp$ block-MLP    & 128 & $2$ & $3.8162\pm0.0155$ & $0.95$ (free) \\
G6Alr & free $UV^\tp$ block-MLP    & 128 & $2$ & $3.7488\pm0.0007$ & $1.14$ (free) \\
\bottomrule
\end{tabular}
\end{table}

\begin{table}[h]
\caption{Low-rank nanoGPT panels.  All rows use seeds
$\{42,123,7,1234\}$ and report final validation cross-entropy as
mean$\pm$sample SD.}
\label{tab:nanogpt-lowrank}
\centering
\scriptsize\setlength{\tabcolsep}{3pt}\renewcommand{\arraystretch}{1.1}
\begin{tabular}{@{}llrcc@{}}
\toprule
Site & Family & $k$ & $n$ & Val CE @$20$K \\
\midrule
Q/K & free $QQ^\tp$    & 64 & $4$ & $3.6992\pm0.0143$ \\
Q/K & Stiefel $QQ^\tp$ & 64 & $4$ & $3.7074\pm0.0108$ \\
Q/K & free $UV^\tp$    & 64 & $4$ & $3.7053\pm0.0142$ \\
Q/K & free $QQ^\tp$    & 32 & $4$ & $3.7143\pm0.0052$ \\
Q/K & Stiefel $QQ^\tp$ & 32 & $4$ & $3.7276\pm0.0032$ \\
Q/K & free $UV^\tp$    & 32 & $4$ & $3.7107\pm0.0202$ \\
Q/K & free $UV^\tp$    & 16 & $4$ & $3.7251\pm0.0081$ \\
MLP & Stiefel $QQ^\tp$ & 64 & $4$ & $3.8396\pm0.0072$ \\
MLP & free $QQ^\tp$    & 64 & $4$ & $3.8312\pm0.0065$ \\
MLP & free $UV^\tp$    & 64 & $4$ & $3.7992\pm0.0126$ \\
MLP & Stiefel $QQ^\tp$ & 32 & $4$ & $3.8626\pm0.0182$ \\
MLP & free $QQ^\tp$    & 32 & $4$ & $3.8605\pm0.0106$ \\
MLP & free $UV^\tp$    & 32 & $4$ & $3.8325\pm0.0115$ \\
MLP & free $UV^\tp$    & 16 & $4$ & $3.8775\pm0.0090$ \\
\bottomrule
\end{tabular}
\end{table}

\paragraph{Auxiliary controls.}
The $n=2$ convergence controls show nonzero constraint
costs, based on a small number of seeds.  The $n=4$ low-rank panels refine the comparison: at Q/K,
Stiefel $QQ^\tp$ at $k=64$ is close to the $UV^\tp$
control at the same $k$, while the MLP site benefits more from the extra freedom of
$UV^\tp$ at the same $k$.

\phantomsection
\subsection{Synthetic augmented-width test (ID: S1q)}\label{appsub:s1q}

This diagnostic calibrates the square-Grassmann residual
block used in the residual-block compositions and block-Grassmann MLP diagnostics.
The target on $[-1,1]^3$ is
\[
  \phi_{\rm smooth}(x)=\bigl(x_2\sin(2\pi x_1)+x_3,\;
  x_1\cos(\pi x_2),\;x_1x_3-\tfrac12 x_2\bigr)^\tp.
\]
Setup: $d_{\mathrm{in}}=3$, augmented width
$d=d_{\mathrm{in}}+2=5$, $16$ residual blocks,
AdamW lr $10^{-3}$, weight decay $0$, fp$64$ polar
projection, $5{,}000$ iterations, and
$A=Q_AQ_A^\tp$, $B=Q_BQ_B^\tp$ with trainable scalar gates
$s,t$.  At $k=2$, the composition of $\Gr(k,d)$-weighted residual blocks reduces MSE by $99.25\%$
over three seeds (mean final MSE $0.0998$) and keeps
$\|Q^\tp Q-I\|_\infty$ at $1.19\cdot10^{-7}$.  A scalar gate
initialization sweep identifies $(s_0,t_0)=(0.1,1.0)$ as the stable
nanoGPT default: it gives mean final MSE $0.0183$ over three seeds and
reduces the large initial loss at large $k$ by a factor of
$\sim5\cdot10^5$.

\section{Additional limitations}\label{app:extensions}

Theorems~\ref{thm:ripr} and~\ref{thm:op} give density in $L^p(K)$,
with respect to Lebesgue measure on each compact $K\subseteq \mathbb{R}^d$,
for scalar-output ReLU residual networks with scalar gates and
a terminal linear readout.

\subsection*{Activation regime for the block-Grassmann MLP}

The construction of a single Grassmann residual block in
\S\ref{app:g6a-proof} is stated for ReLU, while the empirical
block-Grassmann GELU implementation (ID: G6A) uses GELU activation.  The theorem does not cover the GELU setting, so we report those
empirical results as comparison studies rather than constructions
covered by the theorem.  A scaling observation
suggests a controlled approximation when sufficiently large scalar-gate magnitudes are allowed: with $\sigma_\alpha(z) =
\mathrm{GELU}(\alpha z)/\alpha$, standard asymptotics give
$\sigma_\alpha(z) \to \ReLU(z)$ as $\alpha\to\infty$ uniformly on compact
intervals.  In a block-Grassmann branch, simulating a ReLU residual block $x \mapsto x +
s\cdot P_A\cdot\ReLU(t\cdot P_B x + b)$ by setting $t' = \alpha t$,
$b' = \alpha b$, $s' = s/\alpha$ yields
\[
  s'\cdot P_A\cdot\mathrm{GELU}(t'\cdot P_B x + b')
  \to s\cdot P_A\cdot\ReLU(t\cdot P_B x + b)
\]
uniformly on compact input sets as $\alpha\to\infty$. Wherever the
ReLU residual update is zero, the GELU block therefore approaches the identity.

\subsection{Augmented-width sketch at width \texorpdfstring{$d_1+2$}{d1+2}}\label{app:state-map}

The augmented-width route would lift
$x\in K\subseteq \mathbb{R}^{d_1}$ to a residual state in
$\mathbb{R}^{d}$ with $d=d_1+2$, use one scratch register for an active scalar code
and one frozen scratch register for storage between phases, and read
 the first $d_1$ coordinates without a terminal unconstrained readout.
The intended program is: build a finite-grid scalar code, reset the
active scratch coordinate between phases via same-register two-hinge
 identities, and decode functions of the frozen code into visible output
coordinates.  A theorem for this route would require reset
identities for each manifold and an $L^p$ bookkeeping argument, which are not part of
the present results.

\subsection{Constrained-\texorpdfstring{$Q/K$}{Q/K} attention note}\label{app:attn-note}

This paper contains no constrained-attention universality theorem.  The
finite-softmax route of Kajitsuka--Sato~\cite{KajitsukaSato2024}
should extend to manifolds in Table~\ref{tab:main} that provide a
matrix \(A_*\in\cM\) and a unit vector \(e\in\R^d\) with \(A_*^\tp e\ne0\), but the
composition with an $\cM$-weighted MLP theorem and the permutation-equivariant
target assumptions are not part of the present results.

\subsection{Realizing a Grassmann residual block}\label{app:g6a-proof}

The ReLU analogue of the block-Grassmann MLP (ID: G6A) used in
the nanoGPT comparison, obtained by replacing GELU with ReLU, can realize a
single square-Grassmann residual block: set all but one branch
gate to zero, use the active branch's read projector
$P_B=Q_BQ_B^\tp$, choose its dense write matrix equal to a projector
$P_A=Q_AQ_A^\tp$, and keep the active branch's $s,t,b$.  The layer then
equals $x\mapsto x+sP_A\ReLU(tP_Bx+b)$.

\subsection{Generalization-gap heuristic via manifold covering numbers}\label{appsub:rademacher}

Universality results are necessarily existential. We briefly studied the
optimization side in \S\ref{ssec:synth}. Quantitative theory for
optimization and generalization remains future work.

As a heuristic capacity calculation, compare operator-norm
\emph{covering numbers} of the constrained matrix class.  For compact
manifolds, and for bounded pieces of noncompact manifolds after imposing
an operator-norm radius, a smooth dimension-counting cover gives
$\log \mathcal{N}(\cM, \delta) = O\bigl(\dim(\cM) \log(1 / \delta)\bigr)$,
where $\dim(\cM)$ is the dimension of $\cM$ as a smooth submanifold
of $\mathbb{R}^{d \times d}$ (or $\mathbb{R}^{d \times k}$ for
Stiefel weights with $k<d$).  If a generalization bound depends on such
layerwise covers, this suggests a capacity reduction of order
$\sqrt{\dim(\cM) / d^2}$ relative to the unconstrained spectral-norm
ball at matched operator norm.  For $\Gr(160, 512)$ the reduction
is $\sqrt{56{,}320 / 262{,}144} \approx 0.46$.

\subsection*{Further limitations}

Several refinements remain outside the present theorem statements:
exact-width vector-output universality using only manifold-weighted blocks; CAFC and scalar gate minimality for $\SOGr(d)$; quantitative theory
for the optimization gap in \S\ref{ssec:synth}; tight head-count
bounds for constrained attention; a manifold-compatible lift from
$L^p$ to \(C(K)\) density in the style of
Liu et al.~\cite{LiuHuSongLiu2025}; extensions to noncompact domains; a matched-norm version of the
covering-number heuristic in \S\ref{appsub:rademacher}; and a finite-depth
GELU analogue of the ReLU construction in \S\ref{app:g6a-proof}.

\paragraph{Empirical study.}
Our empirical studies comprise synthetic
  Lipschitz-separation, an $8$-layer width-$512$ CIFAR-10 C-series
  sweep with condition-dependent seed count $n\le7$, and nanoGPT at
  $d_{\mathrm{model}}=384$, $6$ layers, with seed counts $n=2$ for
  convergence controls and $n=4$ for low-rank panels
  (Appendix~\ref{app:expt}). Further experiments with larger models trained
  on more diverse datasets and with more compute are needed to determine
  whether our empirical findings continue to hold. These experiments are also expected to help us understand the differential advantages of each matrix-manifold used in the specific tasks and datasets.

\section{Unit-bounded gate residual universality}
\label{app:unit-bounded-multiplier}

\providecommand{\N}{\mathbb{N}}
\providecommand{\cB}{\mathcal{B}}
\providecommand{\cF}{\mathcal{F}}
\providecommand{\TV}{\mathrm{TV}}
\providecommand{\supp}{\mathrm{supp}}
\providecommand{\dist}{\mathrm{dist}}
\providecommand{\op}{\mathsf{op}}

In this appendix, we record which residual universality constructions remain valid
after imposing \(s_\ell,t_\ell\in[-1,1]\) on every residual block.  We use a
subdivision argument for CAFC folds: we treat manifolds satisfying the CAFC condition
fold by fold and manifolds admitting macro-CAFC folds by subdividing the transvections in
the macro program.  It does not give a unit-bounded version of every RIPR
construction, since current same-coordinate RIPR realizations may require coefficients
larger than one.

\subsection{Preliminaries}

For square matrix families \(\cM\subseteq \R^{d\times d}\), the residual
blocks considered here are
\begin{equation}
  g_{A,B,b,s,t}(x)=x+s\,A\,\ReLU(t\,Bx+b),
  \qquad A,B\in\cM,\quad b\in\R^d,
  \label{eq:bg-block}
\end{equation}
with coordinatewise \(\ReLU\).  For \(\V(k,d)\) and \(\St(k,d)\) with \(k<d\), the read side is \(B^\tp x\) and \(b\in\R^k\), as in
the main text.  For constructions using only the outer scalar gate, \(t=1\).

\begin{definition}[unit-bounded gate block class]
The unit-bounded gate block family associated with \(\cM\) is
\[
  \cB^{\le 1}_{\cM}
  \coloneqq 
	  \{\,g_{A,B,b,s,t}:A,B\in\cM,\ b\in\R^d,\ s,t\in[-1,1]\,\}.
\]
For \(\V(k,d)\) and \(\St(k,d)\) with \(k<d\) this notation means the analogous set of
blocks \(x\mapsto x+s\,A\,\ReLU(t\,B^\tp x+b)\) with \(b\in\R^k\).
A unit-bounded gate ResNet of depth \(\ell\) is a composition
\[
  G(x)=e_1^\tp(g_{\ell-1}\circ\cdots\circ g_1)(x),
  \qquad
  g_m\in\cB^{\le1}_{\cM},
\]
acting on the input \(x\in\R^d\) itself, with the fixed linear readout
\(e_1^\tp\), as in the CAFC universality theorems.
Biases are not bounded.
\end{definition}

\subsection{Subdivision with unit-bounded scalar gates for cross-axis folds}

The proof uses additivity along an unchanged read coordinate.

\begin{definition}[cross-axis residual fold]
Let \(u,v\in\R^d\) satisfy \(v^\tp u=0\).  For \(c,\beta\in\R\), define
\[
  \mathcal F_{u,v,c,\beta}(x)
  \coloneqq 
  x+c\,u\,\ReLU(v^\tp x+\beta).
\]
The direction \(v\) is the read axis and \(u\) is the write axis.
\end{definition}

\begin{lemma}[exact subdivision of a cross-axis fold]
\label{lem:ca-subdivision}
Let \(v^\tp u=0\), \(c\in\R\), and \(m\in\N\).  Then
\[
  \mathcal F_{u,v,c/m,\beta}^{\,m}=\mathcal F_{u,v,c,\beta}.
\]
Consequently every cross-axis fold can be realized as a composition of
\(\lceil |c|\rceil\) cross-axis folds whose scalar amplitudes have absolute
value at most one.
\end{lemma}

\begin{proof}
For any \(x\),
\[
  v^\tp \mathcal F_{u,v,c/m,\beta}(x)
  =
  v^\tp x+\frac{c}{m}v^\tp u\,\ReLU(v^\tp x+\beta)
  =
  v^\tp x .
\]
The scalar \(\ReLU(v^\tp x+\beta)\) is therefore identical at every copy of
the subdivided fold.  After \(r\) copies the state is
\[
  x+r\,\frac{c}{m}u\,\ReLU(v^\tp x+\beta),
\]
and the case \(r=m\) is the claimed fold.
\end{proof}

The coefficient \(c\) need not equal the outer scalar gate in a CAFC block.
For a fixed manifold witness, the block has the form
\[
  x\mapsto x+s\,\gamma\,u\,\ReLU(\eta\,v^\tp x+b)
\]
with sufficiently negative inactive biases, where \(\gamma\ne0\) is the nonzero coefficient
provided by the witness and \(\eta\in\{+1,-1\}\) is absorbed into the
choice of read direction and bias.  A desired fold coefficient \(c\) is
implemented by \(s=c/\gamma\).  With unit-bounded scalar gates, choose
\begin{equation}
  m=\max\{1,\lceil |c/\gamma|\rceil\},\qquad s'=c/(m\gamma).
  \label{eq:gain-split}
\end{equation}
Then \(|s'|\le1\), and Lemma~\ref{lem:ca-subdivision} shows that the
\(m\)-block composition is the original fold.  If a construction has several
witness gains, the depth bound uses the smallest nonzero gain selected by
the proof.

\subsection{Unit-bounded gate adaptation of CAFC fold programs}

The paper's CAFC construction (\S\ref{sec:op}) produces finite cross-axis
fold programs with $\mathcal{B}'_{\cM}$ satisfying the CAFC-fold condition.  Imposing
the unit bound changes depth: replace each fold with its subdivision with
unit-bounded scalar gates.

\begin{definition}[fold program size]
Consider a finite fold program
\[
  P=\mathcal F_N\circ\cdots\circ \mathcal F_1,\qquad
  \mathcal F_r(x)=x+c_r u_r\ReLU(v_r^\tp x+\beta_r),
\]
where \(v_r^\tp u_r=0\) for every \(r\).  Given nonzero manifold gains
\(\gamma_r\), define the unit-bounded gate subdivision block count
\begin{equation}
  N_{\rm bg}(P;\gamma)
  \coloneqq 
  \sum_{r=1}^N \max\{1,\lceil |c_r/\gamma_r|\rceil\}.
  \label{eq:bg-depth-program}
\end{equation}
\end{definition}

\begin{lemma}[unit-bounded gate adaptation of CAFC fold programs]
\label{lem:bg-lj}
Let \(P\) be a finite cross-axis fold program on a compact set, and
assume that every fold of \(P\) is realizable by a CAFC block over \(\cM\)
with nonzero gain \(\gamma_r\).  Then \(P\) is realized exactly by a
unit-bounded gate \(\cM\)-weighted program with \(N_{\rm bg}(P;\gamma)\) residual blocks.
\end{lemma}

\begin{proof}
Let \(X_r\) be the compact set of states on which \(\mathcal F_r\) acts, and let
\(C_r\) be the convex hull of \(X_r\cup \mathcal F_r(X_r)\), a compact set that
depends only on \(X_r\) and the ideal fold.  Choose the CAFC block that
realizes \(\mathcal F_r\) on \(C_r\); its outer scalar is \(s=c_r/\gamma_r\).
The block is affine in its outer scalar, so replacing \(s\) by
\(s/m\), with \(m=\max\{1,\lceil|c_r/\gamma_r|\rceil\}\) as in
\eqref{eq:gain-split}, gives a block that equals
\(\mathcal F_{u_r,v_r,c_r/m,\beta_r}\) on \(C_r\), with the same matrices and
biases.  For \(x\in X_r\), the successive states
\(\mathcal F_{u_r,v_r,c_r/m,\beta_r}^{\,j}(x)=x+\tfrac{j}{m}\bigl(\mathcal F_r(x)-x\bigr)\),
\(0\le j\le m\), are convex combinations of \(x\) and \(\mathcal F_r(x)\) because
\(v_r^\tp u_r=0\), so they lie in \(C_r\).  Hence the \(m\) copies of
the rescaled block realize \(\mathcal F_r\) on \(X_r\) by
Lemma~\ref{lem:ca-subdivision}.  Composing the replacements in the same
order gives the same program \(P\).  Every outer scalar in the
replacement has absolute value at most one, and the CAFC constructions
use \(t=1\) after the read-sign convention has been fixed.  Hence all
scalar gates are bounded by one.
\end{proof}

\subsection{Macro-CAFC subdivision}

For \(\SOGr(d)\) and \(\GrSp\), macro-CAFC replaces each ideal fold
by a finite program of coordinate transvections
\[
  T_{pq}(a)x=x+a\,x_q e_p,\qquad p\ne q,
\]
and canonical cross-axis folds.  The transvection template has two internal
scalars
\[
  s_1=\frac{a\beta_2}{\beta_2-\beta_1},
  \qquad
  s_2=-\frac{a\beta_1}{\beta_2-\beta_1},
  \qquad
  \beta_1,\beta_2>\sup |x_q|.
\]
Thus the unit-bounded replacement must control both the transvection
coefficient and these internal scalars.

\begin{lemma}[bounded transvection subdivision]
\label{lem:transvection-subdivision}
Let \(p\ne q\).  For every \(a\in\R\) and \(m\in\N\),
\[
  T_{pq}(a/m)^m=T_{pq}(a).
\]
Thus a nonzero transvection of coefficient \(a\) is a composition of
\[
  m_{\rm tr}(a)\coloneqq \lfloor |a|\rfloor+1
\]
transvections of coefficient \(a/m_{\rm tr}(a)\), whose absolute value is
strictly smaller than one.
\end{lemma}

\begin{proof}
The source coordinate is unchanged:
\((T_{pq}(a/m)x)_q=x_q\).  After \(r\) copies the \(p\)-coordinate is
\(x_p+r(a/m)x_q\), while every coordinate used as a source remains the
same for this transvection.  Taking \(r=m\) gives \(T_{pq}(a)\).
\end{proof}

\begin{lemma}[bounded two-block transvection]
\label{lem:bg-two-block-transvection}
Let \(p\ne q\), \(a\in\R\), and let \(X\subseteq \R^d\) be compact.  Assume that
the manifold family supplies a two-block transvection template: for each coefficient
\(a'\), with sufficiently negative inactive biases, two residual blocks with \(t=1\) and
\[
  s_1=\frac{a'\beta_2}{\beta_2-\beta_1},
  \qquad
  s_2=-\frac{a'\beta_1}{\beta_2-\beta_1}
\]
realize \(T_{pq}(a')\) on the chosen compact input set whenever
\(\beta_1,\beta_2>\sup |x_q|\).  Then \(T_{pq}(a)\) is realized on \(X\) by a
unit-bounded gate program.  If \(a\ne0\), the program uses
\[
  2m_{\rm tr}(a)=2(\lfloor |a|\rfloor+1)
\]
residual blocks; if \(a=0\), no block is needed.
\end{lemma}

\begin{proof}
The case \(a=0\) is the identity.  Assume \(a\ne0\), put
\[
  m=m_{\rm tr}(a),\qquad a'=a/m,
\]
so \(|a'|<1\).  Let \(M=\sup_{x\in X}|x_q|\) and choose
\[
  \beta_1=M+1,\qquad
  \beta_2=\beta_1+\delta,
  \qquad
  \delta>\frac{|a'|\beta_1}{1-|a'|}.
\]
Then \(\beta_1,\beta_2>M\), and
\[
  |s_2|=\frac{|a'|\beta_1}{\delta}<1,
  \qquad
  |s_1|=\frac{|a'|(\beta_1+\delta)}{\delta}
       =|a'|+\frac{|a'|\beta_1}{\delta}<1.
\]

It remains to choose the inactive-row biases on the correct compact set.  Define
the partial transvection states and the first-block intermediate states by
\[
  X_r\coloneqq T_{pq}(ra')X,\qquad
  Y_r\coloneqq \{\,x+s_1(x_q+\beta_1)e_p:x\in X_r\,\},
  \qquad r=0,\ldots,m-1.
\]
The enlarged set
\[
  X^+\coloneqq \bigcup_{r=0}^{m-1}(X_r\cup Y_r)
\]
is a finite union of compact sets, hence compact.  Every state in \(X^+\) has
the same \(q\)-coordinate as the state in \(X\) from which it is generated, because all intermediate
updates write only coordinate \(p\ne q\).  Thus \(|z_q|\le M\) on \(X^+\), so
the active preactivations \(z_q+\beta_j\) are strictly positive for
\(j=1,2\).  Choose all inactive biases sufficiently negative using \(X^+\).  The two-block
template then realizes \(T_{pq}(a')\) on each \(X_r\), maps \(X_r\) to
\(X_{r+1}\), and has unit-bounded scalar gates.  Composing over
\(r=0,\ldots,m-1\) gives
\[
  T_{pq}(a')^m=T_{pq}(a)
\]
by Lemma~\ref{lem:transvection-subdivision}.
\end{proof}

\begin{lemma}[unit-bounded gate macro-CAFC replacement]
\label{lem:bg-macro-ca}
Suppose a macro-CAFC construction over \(\cM\) replaces every ideal
cross-axis fold used by the CAFC proof by a finite program consisting of:
\begin{enumerate}[label=(\roman*), leftmargin=2.2em]
\item coordinate transvections \(T_{p_\rho q_\rho}(a_\rho)\), each realized by
  the two-block template of Lemma~\ref{lem:bg-two-block-transvection}; and
\item canonical one-block cross-axis folds with actual outer scalars
  \(\theta_\kappa\), read/write directions still orthogonal, and \(t=1\).
\end{enumerate}
Then the same ideal CAFC fold is realized on the same compact set by a
unit-bounded gate \(\cM\)-weighted program.  One valid bound on the number of residual blocks for this fixed
macro realization is
\begin{equation}
  N_{\rm macro}^{\le1}
  \le
  \sum_{\rho:a_\rho\ne0}2\bigl(\lfloor |a_\rho|\rfloor+1\bigr)
  +
  \sum_\kappa \max\{1,\lceil|\theta_\kappa|\rceil\}.
  \label{eq:bg-macro-depth}
\end{equation}
\end{lemma}

\begin{proof}
Proceed through the finite macro program in order; each current input set is
compact because it is the continuous image of the original compact set.
Transvections are handled by Lemma~\ref{lem:bg-two-block-transvection} on that
current compact set.  For a canonical cross-axis fold with outer scalar
\(\theta_\kappa\), split
\[
  m_\kappa=\max\{1,\lceil|\theta_\kappa|\rceil\},\qquad
  \theta_\kappa'=\theta_\kappa/m_\kappa .
\]
Since the read coordinate is unchanged by the write update, we can apply Lemma~\ref{lem:ca-subdivision}
to realize the original canonical fold exactly after choosing inactive biases on
the finite union of partial-fold trajectories.  Each replacement is exact on
the current compact set, so induction over the macro program gives the same
ideal fold.  Summing the transvection and canonical-fold costs gives
\eqref{eq:bg-macro-depth}.
\end{proof}

\subsection*{Limits of subdivision for RIPR realizations}

The subdivision identities above do not cover all RIPR
realizations, including those for fixed-spectrum symmetric orbits and the approximate
RIPR witnesses for \(\PGr(k,d)\) and \(\GrSp\).  Current coefficients such
as \(t=a/\lambda\), \(s=\gamma/\lambda\), and, for P4,
\(s=2/(\lambda_1-\lambda_2)\) can exceed one. For P3,
\(R\mapsto R+\gamma\ReLU(aR+\beta)\) changes the coordinate later copies would
read.  A unit-bounded treatment of these realizations would require a different
approximation argument.  In Theorems~\ref{thm:bg-ca}--\ref{thm:bg-macro}, \(\PGr(k,d)\) is
covered by CAFC and \(\GrSp\) by macro-CAFC.

\subsection{Main unit-bounded gate theorems}

\subsection*{Theorem A: Manifolds satisfying the CAFC condition}

Throughout this appendix \(d\ge2\), since the CAFC construction requires
it.  For \(1\le p<\infty\), a compact set \(K\), a scalar target
\(f\in L^p(K)\) and \(\varepsilon>0\), let
\[
  P_{\rm CAFC}(K,f,\varepsilon)
  =
  \{(c_r,u_r,v_r,\beta_r,\gamma_r)\}_{r=1}^{N_{\rm CAFC}}
\]
be the finite ideal sequence of folds supplied by the proof of
Theorem~\ref{app:thm:op} for these data, after all approximation
parameters, including the transition width, have been chosen.  Here
\[
  x\mapsto x+c_r u_r\ReLU(v_r^\tp x+\beta_r),
  \qquad v_r^\tp u_r=0,
\]
is the \(r\)-th ideal fold, and \(\gamma_r\ne0\) is the corresponding
nonzero manifold witness gain.  Define
\begin{equation}
  N_{\rm CAFC}^{\le1}(K,f,\varepsilon)
  \coloneqq 
  \sum_{r=1}^{N_{\rm CAFC}}
  \max\{1,\lceil |c_r/\gamma_r|\rceil\}.
  \label{eq:bg-ca-depth}
\end{equation}

The manifolds satisfying the CAFC condition covered here, all with residual dimension
\(d\ge2\), are \(\V(k,d)\) and \(\St(k,d)\) with \(1\le k\le d\),
\(\Gr(k,d)\) and \(\Ca(k,d)\) with \(0<k<d\), \(\LGr(2n)\), and
\(\PGr(k,d)\) with \(0<k<d\).

\begin{theorem}[CAFC unit-bounded gate universality]
\label{thm:bg-ca}
For every manifold family \(\cM\) listed above, every
\(p\in[1,\infty)\), every compact \(K\subseteq \R^d\), every
\(f\in L^p(K)\), and every \(\varepsilon>0\), there is a scalar-output
unit-bounded gate \(\cM\)-weighted ResNet \(G\) with
fixed terminal readout \(x\mapsto e_1^\tp x\) and at most
\(N_{\rm CAFC}^{\le1}(K,f,\varepsilon)\) residual blocks such that
\[
  \|G-f\|_{L^p(K)}\le\varepsilon .
\]
\end{theorem}

\begin{proof}
Use the finite sequence of folds selected by the proof of
Theorem~\ref{app:thm:op} for \((p,K,f,\varepsilon)\).  Each listed
manifold admits a CAFC fold
realization with nonzero gain \(\gamma_r\ne 0\) and \(t=1\) on every
compact set: \(\V(k,d)\), \(\LGr\), and \(\PGr(k,d)\) are
verified in the sections for each manifold in Appendix~\ref{app:per-manifold}, and \(\Gr(k,d)\) in Theorem~\ref{thm:d2-gatefree};
\(\St(k,d)\) inherits by absorption, and \(\Ca(k,d)\) via the inclusion
\(\Gr(k,d)\subseteq \Ca(k,d)\).  Replace the \(r\)-th fold by the exact
unit-bounded gate subdivision from Lemma~\ref{lem:bg-lj}: the
replacement is exact on the states where it is applied, introduces no
additional approximation error, and has the block count as
in~\eqref{eq:bg-ca-depth}.  The final readout is the one used in the
proof of Theorem~\ref{app:thm:op}, so the \(L^p(K)\) error is the one
obtained there.
\end{proof}

\subsection*{Theorem B: Manifolds admitting macro-CAFC folds}

For manifolds admitting macro-CAFC folds, first fix the finite sequence of folds selected by
the proof of Theorem~\ref{app:thm:op} for \((p,K,f,\varepsilon)\).  Then fix,
for each ideal fold in that sequence, the macro realization of
Theorems~\ref{app:thm:diii-macro-op} and~\ref{app:thm:grsp-macro-op}: a finite list of transvections with coefficients
\(\{a_\rho\}\), plus the canonical cross-axis fold blocks with actual outer
scalars \(\{\theta_\kappa\}\).  Define
\begin{equation}
  N_{\rm macro}^{\le1}(K,f,\varepsilon)
  \coloneqq 
  \sum_{\rho:a_\rho\ne0}2\bigl(\lfloor |a_\rho|\rfloor+1\bigr)
  +
  \sum_\kappa \max\{1,\lceil|\theta_\kappa|\rceil\}.
  \label{eq:bg-macro-depth-global}
\end{equation}
The coefficients \(\{a_\rho\}\) and \(\{\theta_\kappa\}\) depend on the chosen
macro decompositions.  The active transvection biases are chosen on the current compact input set;
inactive biases are then chosen on the resulting enlarged compact sets.

\begin{theorem}[macro-CAFC unit-bounded gate universality]
\label{thm:bg-macro}
For \(\SOGr(d)\) with \(d=2n\ge4\), and for
\(\GrSp(2k,\R^{2n})\) with \(n\ge2\) and \(1\le k\le n-1\), the scalar-output
unit-bounded gate manifold-weighted ResNet class is dense in \(L^p(K)\) for every
\(p\in[1,\infty)\) and every compact \(K\).  More precisely, for every
\(f\in L^p(K)\) and \(\varepsilon>0\), the macro-CAFC route gives a
unit-bounded gate ResNet \(G\) with at most
\(N_{\rm macro}^{\le1}(K,f,\varepsilon)\) residual blocks with
\[
  \|G-f\|_{L^p(K)}\le\varepsilon .
\]
\end{theorem}

\begin{proof}
Use the paper's CAFC approximant and replace each ideal CAFC fold by
the macro realization from Appendix~\ref{app:per-manifold}: a finite
transvection program plus canonical cross-axis fold blocks (using only
outer scalar gates and $t=1$).  Lemma~\ref{lem:bg-macro-ca}
subdivides every transvection and canonical fold into an exact
unit-bounded gate program on the compact sets of states reached during subdivision,
with inactive biases chosen on those enlarged sets so each
subdivided operation is exact on the states where it is applied.  The
ideal fold program and the final readout are unchanged, so the final
\(L^p(K)\) error is the one obtained in the proof of
Theorem~\ref{app:thm:op}.
Summing the route-specific costs gives~\eqref{eq:bg-macro-depth-global}.
\end{proof}

\section{Future work}\label{app:future}

On the theory side, one omission is that we do not yet have a generalization error analysis for the manifold-weighted neural networks in this article. Our universality results could conceivably be extended in several directions --- to vector outputs, to GELU-activation, to universality in $C(K)$, and to noncompact domains.

On the practice side, we evidently need analogs of SGD or Adam that work in conjunction with manifold optimization for manifold-weighted neural networks. Such algorithms would facilitate experiments with larger models trained on more diverse datasets. These experiments are necessary to determine whether our initial empirical findings are robust.


{\small
\begin{thebibliography}{40}
\providecommand{\natexlab}[1]{#1}
\providecommand{\url}[1]{\texttt{#1}}
\expandafter\ifx\csname urlstyle\endcsname\relax
  \providecommand{\doi}[1]{doi: #1}\else
  \providecommand{\doi}{doi: \begingroup \urlstyle{rm}\Url}\fi

\bibitem[Edelman et~al.(1998)Edelman, Arias, and Smith]{EdelmanAriasSmith1998}
Alan Edelman, Tom{\'a}s~A. Arias, and Steven~T. Smith.
\newblock The geometry of algorithms with orthogonality constraints.
\newblock \emph{SIAM Journal on Matrix Analysis and Applications}, 20\penalty0
  (2):\penalty0 303--353, 1998.
\newblock \doi{10.1137/S0895479895290954}.
\newblock URL \url{https://doi.org/10.1137/S0895479895290954}.

\bibitem[Absil et~al.(2008)Absil, Mahony, and Sepulchre]{AMS2008}
Pierre-Antoine Absil, Robert Mahony, and Rodolphe Sepulchre.
\newblock \emph{Optimization Algorithms on Matrix Manifolds}.
\newblock Princeton University Press, 2008.

\bibitem[Wang et~al.(2026)Wang, Lim, and Ye]{manrep}
Rongbiao~Thomas Wang, Lek-Heng Lim, and Ke~Ye.
\newblock Linear representations of manifolds.
\newblock \emph{arXiv:2605.14013}, 2026.

\bibitem[Krizhevsky(2009)]{Krizhevsky2009CIFAR}
Alex Krizhevsky.
\newblock Learning multiple layers of features from tiny images.
\newblock Technical report, University of Toronto, 2009.
\newblock URL
  \url{https://www.cs.toronto.edu/~kriz/learning-features-2009-TR.pdf}.

\bibitem[Karpathy(2022)]{Karpathy2022NanoGPT}
Andrej Karpathy.
\newblock {nanoGPT}.
\newblock GitHub repository, 2022.
\newblock URL \url{https://github.com/karpathy/nanoGPT}.

\bibitem[Bansal et~al.(2018)Bansal, Chen, and Wang]{BansalChenWang2018}
Nitin Bansal, Xiaohan Chen, and Zhangyang Wang.
\newblock Can we gain more from orthogonality regularizations in training deep
  cnns?
\newblock In \emph{NeurIPS}, 2018.

\bibitem[Huang et~al.(2018)Huang, Liu, Lang, Yu, Wang, and
  Li]{HuangEtAl2018OWN}
Lei Huang, Xianglong Liu, Bo~Lang, Adams~Wei Yu, Yongliang Wang, and Bo~Li.
\newblock Orthogonal weight normalization: Solution to optimization over
  multiple dependent {S}tiefel manifolds in deep neural networks.
\newblock In \emph{AAAI}, 2018.

\bibitem[Saxe et~al.(2014)Saxe, McClelland, and
  Ganguli]{SaxeMcClellandGanguli2014}
Andrew~M. Saxe, James~L. McClelland, and Surya Ganguli.
\newblock Exact solutions to the nonlinear dynamics of learning in deep linear
  neural networks.
\newblock In \emph{ICLR}, 2014.

\bibitem[Trockman and Kolter(2021)]{TrockmanKolter2021}
Asher Trockman and J.~Zico Kolter.
\newblock Orthogonalizing convolutional layers with the {C}ayley transform.
\newblock In \emph{ICLR}, 2021.

\bibitem[Lezcano-Casado and
  Mart\'inez-Rubio(2019)]{LezcanoCasadoMartinezRubio2019}
Mario Lezcano-Casado and David Mart\'inez-Rubio.
\newblock Cheap orthogonal constraints in neural networks: A simple
  parametrization of the orthogonal and unitary group.
\newblock In \emph{ICML}, 2019.

\bibitem[Bernstein and Newhouse(2024)]{Bernstein2024Muon}
Jeremy Bernstein and Laker Newhouse.
\newblock {Modular Duality in Deep Learning}.
\newblock \emph{arXiv preprint arXiv:2410.21265}, 2024.

\bibitem[Amsel et~al.(2025)Amsel, Persson, Musco, and Gower]{Polar2026}
Noah Amsel, David Persson, Christopher Musco, and Robert~M. Gower.
\newblock {The Polar Express: Optimal Matrix Sign Methods and Their Application
  to the {Muon} Algorithm}.
\newblock \emph{arXiv preprint arXiv:2505.16932}, 2025.

\bibitem[Arjovsky et~al.(2016)Arjovsky, Shah, and
  Bengio]{ArjovskyShahBengio2016}
Martin Arjovsky, Amar Shah, and Yoshua Bengio.
\newblock Unitary evolution recurrent neural networks.
\newblock In \emph{ICML}, 2016.

\bibitem[Wisdom et~al.(2016)Wisdom, Powers, Hershey, Le~Roux, and
  Atlas]{WisdomEtAl2016}
Scott Wisdom, Thomas Powers, John~R. Hershey, Jonathan Le~Roux, and Les Atlas.
\newblock Full-capacity unitary recurrent neural networks.
\newblock In \emph{NeurIPS}, 2016.

\bibitem[Vorontsov et~al.(2017)Vorontsov, Trabelsi, Kadoury, and
  Pal]{Vorontsov2017}
Eugene Vorontsov, Chiheb Trabelsi, Samuel Kadoury, and Christopher Pal.
\newblock On orthogonality and learning recurrent networks with long term
  dependencies.
\newblock \emph{Proceedings of the International Conference on Machine
  Learning}, 2017.
\newblock arXiv:1702.00071.

\bibitem[Li et~al.(2025)Li, Sajadmanesh, Li, and Lyu]{StelLA2025}
Zhizhong Li, Sina Sajadmanesh, Jingtao Li, and Lingjuan Lyu.
\newblock {{StelLA}: Subspace Learning in Low-rank Adaptation using {Stiefel}
  Manifold}.
\newblock \emph{arXiv preprint arXiv:2510.01938}, 2025.

\bibitem[Cybenko(1989)]{Cybenko1989}
George Cybenko.
\newblock Approximation by superpositions of a sigmoidal function.
\newblock \emph{Mathematics of Control, Signals and Systems}, 2\penalty0
  (4):\penalty0 303--314, 1989.

\bibitem[Hornik et~al.(1989)Hornik, Stinchcombe, and White]{Hornik1989}
Kurt Hornik, Maxwell Stinchcombe, and Halbert White.
\newblock Multilayer feedforward networks are universal approximators.
\newblock \emph{Neural Networks}, 2\penalty0 (5):\penalty0 359--366, 1989.

\bibitem[Leshno et~al.(1993)Leshno, Lin, Pinkus, and Schocken]{Leshno1993}
Moshe Leshno, Vladimir~Ya. Lin, Allan Pinkus, and Shimon Schocken.
\newblock Multilayer feedforward networks with a nonpolynomial activation
  function can approximate any function.
\newblock \emph{Neural Networks}, 6\penalty0 (6):\penalty0 861--867, 1993.

\bibitem[Lin and Jegelka(2018)]{LinJegelka2018}
Hongzhou Lin and Stefanie Jegelka.
\newblock {ResNet} with one-neuron hidden layers is a universal approximator.
\newblock \emph{Advances in Neural Information Processing Systems}, 31, 2018.
\newblock arXiv:1806.10909.

\bibitem[Murari et~al.(2025)Murari, Furuya, and
  Sch{\"o}nlieb]{MurariFuruyaSchonlieb2025}
Davide Murari, Takashi Furuya, and Carola-Bibiane Sch{\"o}nlieb.
\newblock {Approximation Theory for {1-Lipschitz} {ResNets}}.
\newblock \emph{arXiv preprint arXiv:2505.12003}, 2025.

\bibitem[LeCun et~al.(1998)LeCun, Bottou, Bengio, and Haffner]{LeCunEtAl1998}
Yann LeCun, L{\'e}on Bottou, Yoshua Bengio, and Patrick Haffner.
\newblock Gradient-based learning applied to document recognition.
\newblock \emph{Proceedings of the IEEE}, 86\penalty0 (11):\penalty0
  2278--2324, 1998.
\newblock URL \url{https://bottou.org/papers/lecun-98h}.

\bibitem[Cohen and Welling(2016)]{Welling}
Taco Cohen and Max Welling.
\newblock Group equivariant convolutional networks.
\newblock In \emph{Proceedings of the International Conference on Machine
  Learning}, pages 2990--2999, 2016.

\bibitem[Kondor and Trivedi(2018)]{Risi1}
Risi Kondor and Shubhendu Trivedi.
\newblock On the generalization of equivariance and convolution in neural
  networks to the action of compact groups.
\newblock \emph{Proceedings of the International Conference on Machine
  Learning}, 2018.
\newblock arXiv:1802.03690.

\bibitem[Anil et~al.(2019)Anil, Lucas, and Grosse]{Anil2019}
Cem Anil, James Lucas, and Roger Grosse.
\newblock Sorting out {Lipschitz} function approximation.
\newblock \emph{Proceedings of the International Conference on Machine
  Learning}, 2019.
\newblock arXiv:1811.05381.

\bibitem[Lai et~al.(2026)Lai, Lim, and Ye]{LaiLimYe2026Curvatures}
Zehua Lai, Lek-Heng Lim, and Ke~Ye.
\newblock Simple matrix expressions for the curvatures of {Grassmannian}.
\newblock \emph{Foundations of Computational Mathematics}, 26:\penalty0
  2053--2089, 2026.
\newblock \doi{10.1007/s10208-025-09723-9}.

\bibitem[Lai et~al.(2020)Lai, Lim, and Ye]{LaiLimYe2020Simpler}
Zehua Lai, Lek-Heng Lim, and Ke~Ye.
\newblock Simpler {Grassmannian} optimization, 2020.
\newblock URL \url{https://arxiv.org/abs/2009.13502}.

\bibitem[Lim and Ye(2024)]{LimYe2024Models}
Lek-Heng Lim and Ke~Ye.
\newblock Simple matrix models for the flag, {Grassmann}, and {Stiefel}
  manifolds, 2024.
\newblock URL \url{https://arxiv.org/abs/2407.13482}.

\bibitem[Vandereycken et~al.(2013)Vandereycken, Absil, and
  Vandewalle]{VandereyckenAbsilVandewalle2013}
Bart Vandereycken, P.-A. Absil, and Stefan Vandewalle.
\newblock A {R}iemannian geometry with complete geodesics for the set of
  positive semidefinite matrices of fixed rank.
\newblock \emph{IMA Journal of Numerical Analysis}, 33\penalty0 (2):\penalty0
  481--514, 2013.
\newblock \doi{10.1093/imanum/drs006}.

\bibitem[Bachlechner et~al.(2021)Bachlechner, Majumder, Mao, Cottrell, and
  McAuley]{ReZero2021}
Thomas Bachlechner, Bodhisattwa~Prasad Majumder, Huanru~Henry Mao, Garrison~W.
  Cottrell, and Julian McAuley.
\newblock {ReZero} is all you need: Fast convergence at large depth.
\newblock \emph{Proceedings of the Conference on Uncertainty in Artificial
  Intelligence}, 2021.
\newblock arXiv:2003.04887.

\bibitem[Srivastava et~al.(2015)Srivastava, Greff, and
  Schmidhuber]{Highway2015}
Rupesh~Kumar Srivastava, Klaus Greff, and J{\"u}rgen Schmidhuber.
\newblock Training very deep networks.
\newblock In \emph{NeurIPS}, 2015.

\bibitem[Burer and Monteiro(2003)]{BurerMonteiro2003}
Samuel Burer and Renato D.~C. Monteiro.
\newblock A nonlinear programming algorithm for solving semidefinite programs
  via low-rank factorization.
\newblock \emph{Mathematical Programming}, 95\penalty0 (2):\penalty0 329--357,
  2003.

\bibitem[Journ{\'e}e et~al.(2010)Journ{\'e}e, Bach, Absil, and
  Sepulchre]{JourneeBachAbsilSepulchre2010}
Michel Journ{\'e}e, Francis Bach, Pierre-Antoine Absil, and Rodolphe Sepulchre.
\newblock Low-rank optimization on the cone of positive semidefinite matrices.
\newblock \emph{SIAM Journal on Optimization}, 20\penalty0 (5):\penalty0
  2327--2351, 2010.

\bibitem[Vandereycken et~al.(2009)Vandereycken, Absil, and
  Vandewalle]{VandereyckenAbsilVandewalle2009}
Bart Vandereycken, Pierre-Antoine Absil, and Stefan Vandewalle.
\newblock Embedded geometry of the set of symmetric positive semidefinite
  matrices of fixed rank.
\newblock \emph{Proceedings of the IEEE Workshop on Statistical Signal
  Processing}, pages 389--392, 2009.

\bibitem[Massart and Absil(2020)]{MassartAbsil2020}
Estelle Massart and Pierre-Antoine Absil.
\newblock Quotient geometry with simple geodesics for the manifold of
  fixed-rank positive-semidefinite matrices.
\newblock \emph{SIAM Journal on Matrix Analysis and Applications}, 41\penalty0
  (1):\penalty0 171--198, 2020.

\bibitem[Radford et~al.(2019)Radford, Wu, Child, Luan, Amodei, and
  Sutskever]{Radford2019GPT2}
Alec Radford, Jeff Wu, Rewon Child, David Luan, Dario Amodei, and Ilya
  Sutskever.
\newblock Language models are unsupervised multitask learners.
\newblock \emph{OpenAI technical report}, 2019.
\newblock URL
  \url{https://cdn.openai.com/better-language-models/language_models_are_unsupervised_multitask_learners.pdf}.

\bibitem[Gokaslan and Cohen(2019)]{GokaslanCohen2019OpenWebText}
Aaron Gokaslan and Vanya Cohen.
\newblock {OpenWebText Corpus}.
\newblock \url{https://skylion007.github.io/OpenWebTextCorpus/}, 2019.

\bibitem[Folland(1999)]{Folland1999}
Gerald~B. Folland.
\newblock \emph{Real Analysis: Modern Techniques and Their Applications}.
\newblock Wiley, 2nd edition, 1999.

\bibitem[Kajitsuka and Sato(2024)]{KajitsukaSato2024}
Tokio Kajitsuka and Issei Sato.
\newblock Are transformers with one layer self-attention using low-rank weight
  matrices universal approximators?
\newblock \emph{arXiv preprint arXiv:2307.14023}, 2024.

\bibitem[Liu et~al.(2025)Liu, Hu, Song, and Liu]{LiuHuSongLiu2025}
Hude Liu, Jerry Yao-Chieh Hu, Zhao Song, and Han Liu.
\newblock {Attention Mechanism, Max-Affine Partition, and Universal
  Approximation}.
\newblock \emph{arXiv preprint arXiv:2504.19901}, 2025.

\end{thebibliography}
}
\end{document}